%% file: manuscript.tex
\documentclass[final,5p,times,twocolumn]{elsarticle}
\usepackage{array,booktabs,amsmath,amssymb,amsthm,graphicx,url}
\usepackage[T1]{fontenc}
\usepackage[utf8]{inputenc}
\newtheorem{proposition}{Proposition}
\pdfpagewidth=\paperwidth \pdfpageheight=\paperheight
\usepackage{etoolbox}\AtBeginEnvironment{table}{\setlength{\belowcaptionskip}{5pt}}\AtBeginEnvironment{table*}{\setlength{\belowcaptionskip}{5pt}}
\journal{Robotics and Autonomous Systems}
\begin{document}
\begin{frontmatter}
\title{When does a drive-off reveal a loss of traversability? A simulation study of wheeled robots}
\author[1]{Mohamed Gallai}
\ead{mgallai@binghamton.edu}
\author[1]{Anwar Elhadad\corref{cor1}}
\ead{aelhada1@binghamton.edu}
\cortext[cor1]{Corresponding author.}
\affiliation[1]{organization={Department of Electrical and Computer Engineering, Binghamton University}, addressline={4400 Vestal Parkway East}, city={Binghamton}, state={NY}, postcode={13902}, country={USA}}
\begin{abstract}
A wheeled robot's published specifications do not change when a motor weakens, a tyre loses grip or a payload is added, but the terrain it can cross does. A drive-off from rest can reveal the change. We study in simulation how hard the robot must start. A short theory shows that a lowered torque limit leaves no trace in a start that stays below it, and that a start that reaches the limit identifies one robot-wide number, the net drive force per weight. It yields a design rule: the datasheet alone gives the critical acceleration that reveals a chosen loss. In a frozen test on 240 new robots, the floor had enough grip for 166. On these, one start at this rule found 97\% of losses of half the drive force or more, with 7\% false alarms; one fixed start for all robots found 72\%. On three sets of 30 unseen robots with new terrain, an ordinary step to 0.5~m/s ranked a robot's conditions at 0.884, 0.895 and 0.890 (chance 0.5), against 0.662, 0.646 and 0.678 for a gentle ramp. Time to speed alone did about as well as a learned model, and a second physics engine replicated the result. In another frozen test, robots decided whether to repeat a route they had crossed when healthy; reading a step start lowered mission cost by 10\% against specifications. Timing one hard start is thus a simple check of what a robot can still do.

\end{abstract}
\end{frontmatter}
\section{Introduction}
A field robot reaches a 20$^\circ$ ramp that it climbed last week. Its map, its planner and its datasheet are unchanged. Its motor drivers have since started to limit their current. Should the robot take the ramp, or the longer way around? The answer depends on the robot as it is today, and nothing in its published specifications has moved.

Traversability is a property of the terrain and the robot together~\cite{papadakis,borges}. Capability-aware methods such as CAT~\cite{cat} bring robot properties into the prediction, usually as a fixed description of the vehicle. That description does not change when a motor weakens, a tyre loses grip or a payload is added, although drive faults are common in the field~\cite{carlson}.

Two questions must be kept apart. The first is which of two obstacles is easier; the map answers it, and the answer hardly depends on the state of the motors. The second is in which state the robot can still take a given obstacle. We call the first \emph{terrain ranking} and the second \emph{condition ranking}. This article is about the second, on which the datasheet is silent.

\begin{figure*}[t]
\centering
\includegraphics[width=\textwidth]{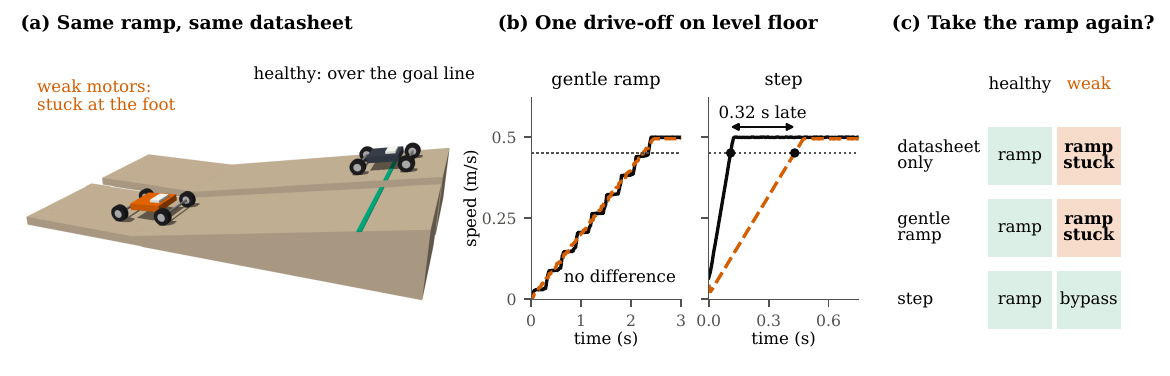}
\caption{\textbf{A hard start shows what a gentle one hides.} One robot of the known-route test (Section~\ref{sec:route}). (a) With healthy motors the robot climbs the ramp; with 36\% of its drive torque left it gets stuck. The picture is drawn from the recorded poses of the two runs, 7.2~s after the start. (b) Recorded body speed of single drive-offs, healthy (solid) and weak (dashed). The dotted line marks 90\% of the target speed. (c) The choice between this ramp and a longer bypass when the robot returns, by source of information. Both ways are passable for the healthy robot and only the bypass for the weak one. The example was picked by a fixed rule among the four-wheel ramp cases that the step start decides correctly. The supplementary video shows the same robot.}\label{fig:overview}
\end{figure*}

A drive-off from rest is a cheap measurement of the present condition. Every wheeled robot performs one, and many already log the signals it needs, motor current and speed. But a limit that is never approached leaves no trace in those signals. This is the old principle of persistent excitation~\cite{narendra}, known from vehicle mass and grade estimation~\cite{vahidi}, tyre-grip estimation~\cite{albinsson} and, recently, torque ceilings of legged robots~\cite{sgcpg}. For example, take an 81~kg robot from our tests that has lost half of its drive force. A gentle start of 0.2~m/s$^2$ stays far below what its weakened motors can still deliver, so the robot looks healthy. The loss shows only when it starts harder than about 1.4~m/s$^2$. We therefore ask a simple question: how hard must a robot drive off to notice that it has become weaker, and what is this knowledge worth (Fig.~\ref{fig:overview})?

We study this in simulation, for wheeled robots of 4--100~kg on ramps, steps, gaps and rough ground. The contributions are:
\begin{enumerate}
\item \textbf{A theory of what a drive-off reveals} (Sections~\ref{sec:theory} and~\ref{sec:mech}). It states when a lowered torque limit is invisible, which single quantity a limit-reaching start identifies, and when floor grip hides a loss. Logged motor limits confirm each statement.
\item \textbf{A rule that sets the start from the datasheet} (Section~\ref{sec:rule}). It gives the acceleration a robot needs to reveal a chosen loss. Two frozen tests, on 60 and 240 new robots, check it as a scale and as an alarm with known error rates.
\item \textbf{Evidence that the reading is worth having} (Sections~\ref{sec:curve}--\ref{sec:route}). After an ordinary step start, one number, the time to speed, ranks the conditions of a robot about as well as a learned model and far better than any reading of a gentle start. The result holds in a second physics engine, and it lowers the cost of missions in which a robot must decide whether to repeat a known route.
\end{enumerate}
The study builds on 16 earlier tests whose decision rules were frozen in advance. All results are listed in full in the supplementary material.

\section{Related work}\label{sec:related}
\textbf{Traversability.} Geometric planners score elevation maps~\cite{fankhauser,wermelinger}, which vision models can also predict~\cite{terrainnet}. For unmanned ground vehicles, recent work in this journal addresses traversability in forests from the viewpoint of mechanical effort~\cite{carvalho} and off-road traversability from locomotion experiments and earth observation data~\cite{eder}. Learned methods supervise terrain costs with the robot's own experience~\cite{castro,wayfast,sterling,wellhausen,scate,footprints}, online during deployment~\cite{wvn}, or with traction uncertainty~\cite{cai,evora,vstrong,roadrunner} and tail risk~\cite{step}. They learn how one robot, or a fixed fleet, behaves. Self-supervised navigation~\cite{badgr}, online adaptation~\cite{wvn,lotd} and kinodynamic learners~\cite{cahsor,datar} can absorb a changed robot, but only after it has driven, and often failed, on the terrain in question. Rover slip is predicted from appearance~\cite{angelova} and terramechanics~\cite{ishigami}, and slip estimation has been conditioned on a given mass~\cite{nishishita}.

\textbf{Robot-aware traversability.} CAT~\cite{cat} conditions an image-based map on a vector of robot capabilities. DGT-Map~\cite{dgtmap} predicts directional maps for several vehicles from images and from the difference between commanded and realised motion. TravSUITE~\cite{travsuite} reports no robot-condition input. These methods distinguish vehicles; none of them, to our knowledge, treats a change of condition within one vehicle.

\textbf{Estimating the robot.} QOED~\cite{qoed} chooses exploratory motions that are informative about physical parameters and demonstrates them in simulation and on hardware, including a Jackal with a broken axle. Li et al.~\cite{li} predict per-joint parameters of quadrupeds from about 0.4~s of locomotion. A patent estimates vehicle mass while moving off~\cite{launchmass}. RMA~\cite{rma} and related work~\cite{yu,lee,miki} adapt locomotion online, meta-learning adapts dynamics models~\cite{nagabandi}, trial and error recovers from damage~\cite{cully}, and learned inverse kinodynamics adapts a wheeled robot from inertial history~\cite{ikd}. Fu et al.~\cite{fu} pass proprioception to a planner as a reactive speed limit. Legged robots learn to move so that friction becomes observable and pass the estimate to a planner~\cite{margolis}. Wheel and motor signals also sense terrain~\cite{brooks,ojeda,iagnemma,ward,larocque}. Drive faults of wheeled robots are detected from banks of models~\cite{verma,goel}, residuals that separate slip from motor faults~\cite{sahin} or a network that monitors the drives in motion~\cite{aneun}, and motor diagnostics detect demagnetisation from current and back-EMF~\cite{faiz}. These detectors work with the motion they are given; we ask which motion makes the fault visible.

\textbf{Limits and excitation.} Low tyre forces carry too little information to determine peak grip~\cite{albinsson,acosta}, and active fault diagnosis designs inputs that make faults visible~\cite{campbell,heirung}. Our design rule serves the same purpose for one fault family that matters in the field, in closed form and from datasheet values. The closest statement to our first result is by Kosta and Roy~\cite{sgcpg}: for a quadruped joint, a lowered torque ceiling looks healthy until the command reaches it, while a scaled gain has no such dead band. We do not claim that observation. We formalise it for a wheeled drive-off, add what a limit-reaching start identifies and what floor grip hides, and measure the consequences for terrain decisions. Table~\ref{tab:related} places the closest methods side by side.

\begin{table}[t]
\centering\footnotesize\setlength{\tabcolsep}{3pt}
\caption{\textbf{What the closest methods do with the state of the robot}, as reported in the cited papers. ``Change'': a changed condition of the same robot is handled. ``Motion'': the paper studies which motion makes a property visible. ``Partly'': Wild Visual Navigation absorbs a change after driving the terrain; SG-CPG notes the dead band.}\label{tab:related}
\begin{tabular}{@{}lllll@{}}
\toprule
Method & Robot information & Change & Motion & Tested \\
\midrule
CAT~\cite{cat} & Capability vector & No & No & Real \\
DGT-Map~\cite{dgtmap} & Vehicle, realised motion & No & No & Sim. \\
Wild Vis.\ Nav.~\cite{wvn} & Driving experience & Partly & No & Real \\
QOED~\cite{qoed} & Physical parameters & Yes & Yes & Both \\
Active sensing~\cite{margolis} & Friction felt & No & Yes & Both \\
SG-CPG~\cite{sgcpg} & Actuator state & Yes & Partly & Both \\
\textbf{This work} & \textbf{Specs, one drive-off} & \textbf{Yes} & \textbf{Yes} & \textbf{Sim.} \\
\bottomrule
\end{tabular}
\end{table}

\section{What a drive-off can and cannot show}\label{sec:theory}
\subsection{Model}
A robot of weight $W=Mg$, payload included, has driven wheels $j=1,\dots,n$ of radius $r$. The controller requests torque $u_j$ and the drive delivers
\begin{equation}
\tau_j=\operatorname{sat}(u_j,L_j),\qquad i_j=\tau_j/k_j ,
\end{equation}
where $\operatorname{sat}(u,L)=\max(-L,\min(u,L))$, $L_j$ is the torque limit in force, $k_j$ the torque per amp and $i_j$ the phase current. A \emph{ceiling fault} lowers $L_j$ and leaves $k_j$ unchanged, as a reduced driver current limit or thermal derating does. A \emph{gain fault} scales $k_j$ by $g_j<1$; with the current limit fixed, $L_j$ falls to $g_jL_j$ as well, as with weakened magnets. With $\ell_j$ the resisting torque of wheel $j$, we write
\begin{equation}
\lambda=\frac{\sum_j L_j}{rW},\qquad \rho=\frac{\sum_j \ell_j}{rW},\qquad \lambda_\text{net}=\lambda-\rho
\end{equation}
for drive force, loss and net drive force per unit weight, and $\varepsilon$ for the ratio of the wheels' rotational inertia, referred to the rim, to the robot's mass.

\subsection{When a loss stays invisible}
\begin{proposition}[Dead band]\label{prop:dead}
Let two robots differ only in their limits, $L'_j\le L_j$, and start from the same state with the same command and ground. Let the controller act on measured motion only, without access to the limits, and let the closed loop have a unique solution. If the requests of the first robot satisfy $|u_j(t)|\le L'_j$ for all $j$ and all $t\le T$, then speeds, torques and currents of the two robots are identical on $[0,T]$. Any score computed from independent readings with the same noise law then ranks the two conditions with probability one half.
\end{proposition}
\begin{proof}
Along the first robot's trajectory $\operatorname{sat}(u_j,L_j)=u_j=\operatorname{sat}(u_j,L'_j)$, so this trajectory also satisfies the equations of the second robot. By uniqueness it is the trajectory of the second robot. The two scores are then independent draws from one distribution, so either is the larger with equal probability, with ties counted half.
\end{proof}
A gain fault has no such dead band. While no limit is reached, the motion is unchanged by the same argument and $i'_j=i_j/g_j$: the current is higher at any nonzero torque. A reported current, limit or temperature may thus reveal a fault that the motion hides.

\subsection{A design rule for the start}
Consider a loss that is shared by all wheels. For a command ramp of acceleration $a$, and ignoring transients of the speed loop, the drive force needed is about $\rho+(1+\varepsilon)a/g$ per unit weight. The lower limit therefore stays hidden below
\begin{equation}\label{eq:astar}
a^\ast=\frac{g\,\lambda'_\text{net}}{1+\varepsilon},
\end{equation}
which depends on the weakened robot. It becomes a design rule once the question is turned around: to reveal that a drive keeps only a share $k$ of its force, the start must exceed
\begin{equation}\label{eq:rule}
a^\ast(k)=g\,(k\lambda_\text{pk}-\rho_\text{nom}),\qquad \rho_\text{nom}=0.109\,\lambda_\text{rated},
\end{equation}
where $\lambda_\text{pk}$ and $\lambda_\text{rated}$ are the peak and rated drive force per weight on the datasheet. The factor 0.109 is the median share of rated force that the development robots lose to rolling and motor friction, and $\varepsilon$ is neglected.

The rule has two useful consequences. First, it says when a floor is unsuitable: if $a^\ast(k)/g$ exceeds the grip of the floor, the loss cannot be read from the robot's acceleration there. Second, it leaves room for a start that a healthy robot can still follow. In this model, and with enough grip, a healthy drive follows any ramp below $a^\ast(1)$. For $k\le2/3$, a start at $1.5\,a^\ast(k)$ lies below that value. The time a healthy robot needs is then set by the command and is known in advance, while a robot that has lost the share $1-k$ falls behind. The datasheet thus gives both the start and the time to compare with. Section~\ref{sec:rule} tests this on new robots.

\subsection{What a hard start identifies}
\begin{proposition}[What a limit-reaching start identifies]\label{prop:ident}
On a level floor, if all driven wheels are at their limits and roll without gross slip, the acceleration satisfies $(1+\varepsilon)a/g=\lambda_\text{net}$. On a rigid grade $\theta$ with sufficient grip and the same losses, the drive can hold the robot at constant speed if and only if $\lambda_\text{net}\ge\sin\theta$.
\end{proposition}
\begin{proof}
Newton's law along the floor gives $(1+\varepsilon)Ma=\sum_j(L_j-\ell_j)/r=W\lambda_\text{net}$. On the grade, constant speed requires $\lambda W\ge W\sin\theta+\rho W$, which is the condition.
\end{proof}
If the rolling part $\rho_\text{r}$ of the losses falls with the normal load on the grade, the condition relaxes to $\lambda_\text{net}+\rho_\text{r}(1-\cos\theta)\ge\sin\theta$, and $\lambda_\text{net}\ge\sin\theta$ remains sufficient.

The link between level acceleration and climbable grade is itself standard: test procedures for electric road vehicles compute the grade as $\arcsin(a/g)$ from a measured acceleration~\cite{j1666,etatp002}. What matters here is its consequence for a robot whose condition changes. Mass, torque limits and losses enter only through $\lambda_\text{net}$. For drive-limited slopes, one number measured on the floor thus orders the conditions of a robot, and it does so without reference to the patch. This predicts that time to speed alone, or a correction that never sees the terrain, should rank conditions as well as a larger model. Section~\ref{sec:curve} tests this prediction.

\begin{proposition}[Grip mask]\label{prop:grip}
Let the start floor have friction $\mu_0$ and let wheel loads and torques be shared evenly. The body acceleration is at most $\mu_0g$. If $\lambda_\text{net}/(1+\varepsilon)$ and $\lambda'_\text{net}/(1+\varepsilon)$ both exceed $\mu_0$, this bound is the same for both robots and neither drive is what limits the acceleration. On a rigid ramp with friction $\mu\le\mu_0$, such a loss does not change whether the ramp can be held quasi-statically.
\end{proposition}
\begin{proof}
The ground transmits at most $\mu_0W$, which gives the bound. On the ramp it transmits at most $\mu W\cos\theta\le\mu_0W$. Both drives can supply this force and their losses, so the outcome is set by $\mu$ and $\theta$ alone.
\end{proof}
Wheel spin, current and the first instants of the motion may still differ between the two robots; the proposition concerns the acceleration of the body.
A loss masked by grip is therefore harmless on ramps that grip no better than the floor. It can matter on ground that grips better, and on steps, where wheel loads are uneven.

\subsection{Scope}
The results assume rigid ground, equal initial states and limits that are constant during the start. They say nothing about limits that appear later, such as heating on a long climb, and they do not cover soft soil. Proposition~\ref{prop:dead} is exact; Propositions~\ref{prop:ident} and~\ref{prop:grip} are quasi-static.

\section{Simulation, starts and predictors}\label{sec:methods}
\subsection{Robots, conditions and terrain}
\begin{figure*}[t]
\centering
\includegraphics[width=0.96\textwidth]{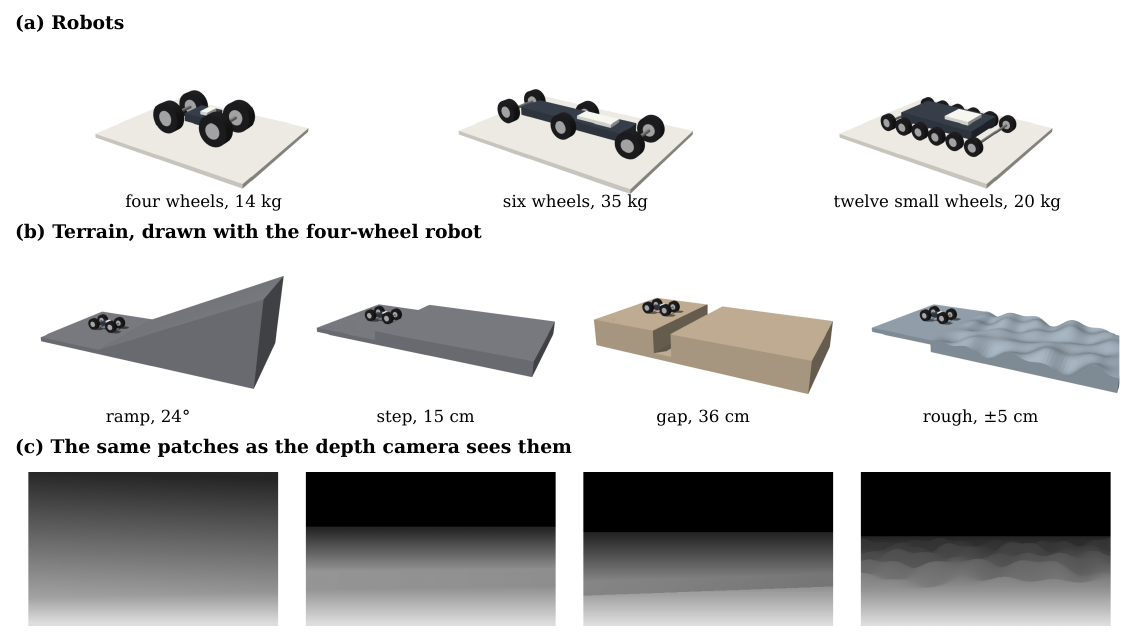}
\caption{\textbf{Robots and terrain.} Examples from the constant-limit test, drawn from their simulated dimensions. (a) One robot of each family. (b) Four of the 60 patches. (c) The simulated depth views from which the terrain numbers are computed; brighter is closer, black is out of range. Wheels are drawn as discs; the simulated contact shape is a sphere of the same radius.}\label{fig:terrain}
\end{figure*}

Robots are simulated in Isaac Sim and Isaac Lab~\cite{orbit} at 120~Hz with rigid Coulomb contact and velocity-controlled wheels whose torque is limited as described in Section~\ref{sec:theory}. Each test uses 30 new robots in equal numbers of three families (four wheels, six wheels and twelve small wheels), with wheel radius 4--35~cm, mass 4--100~kg and drive force of 0.15--2.0 times weight, in the spirit of domain randomisation~\cite{tobin}. Figure~\ref{fig:terrain} shows one robot of each family. Models are fitted on 25 other robots from a narrower range, so some test robots lie outside the fitting range. Every wheel has a hidden resisting torque: rolling resistance with a coefficient of 0.01--0.05 and motor friction of 2--10\% of rated torque.

Table~\ref{tab:conditions} lists the conditions. Ceiling and gain faults are drawn from the same ranges of severity, so they differ mainly in what the current shows. Three sets of robots and terrain carry most of the results. The \emph{constant-limit test} has fixed torque limits. The \emph{physical-motor test} adds a torque--speed curve, battery sag with load, motor heating and load-dependent resistance on soft ground. The \emph{datasheet-error test} uses the same physics and in addition gives every robot a true mass, rated torque and free speed that differ from the published values by 10--20\%.

\begin{table}[t]
\centering\footnotesize
\caption{Conditions. Factors multiply the healthy value. All tests include healthy robots.}\label{tab:conditions}
\begin{tabular}{@{}lll@{}}
\toprule
Fault & Where & Severity \\
\midrule
Lower torque limit & All wheels & Factor 0.3--0.7 \\
\quad(ceiling fault) & One side & Factor 0.1--0.5 \\
\addlinespace[2pt]
Lower torque per amp & All wheels & Factor 0.3--0.7 \\
\quad(gain fault) & One side & Factor 0.1--0.5 \\
 & One wheel & Factor 0.1--0.5 \\
\addlinespace[2pt]
Dead drive & One wheel or axle & No torque \\
Worn tyres & All wheels & Friction halved \\
Payload & Body & $+0.5$--$1.5$ body masses \\
Small faults$^{a}$ & All wheels or body & 5--20\% \\
\bottomrule
\end{tabular}

\smallskip\raggedright $^{a}$ Ceiling, gain or payload; datasheet-error test only.
\end{table}

Each test has 60 new patches: 2 flat, 22 ramps (3--40$^\circ$), 20 steps (1.5--35~cm), 6 gaps (5--70~cm), 8 rough and 2 vegetated, with friction from 0.15 to 0.9 (Fig.~\ref{fig:terrain}). A patch is rendered from three approach views, depth receives range-dependent noise, and a 5~cm elevation map~\cite{fankhauser} yields five numbers: slope, step height, drop, gap width and roughness. They describe shape only; no predictor is told the friction of a patch. A robot drives straight at 0.5~m/s from 0.6~m before the obstacle. It \emph{passes} if all wheels clear the goal line within 20~s without tipping, falling or drifting more than 1.3~m sideways.

\subsection{Starts and sensors}
A start is recorded once per robot and condition on level dirt with friction 0.6. The matched comparison uses starts to the \emph{same} final speed of 0.5~m/s: an unrestricted step (the stepped drive-off) and ramps of 0.2, 0.5, 1.0 and 2.0~m/s$^2$, as an acceleration-limited controller produces. We call the 0.2~m/s$^2$ ramp the \emph{gentle} and the 2.0~m/s$^2$ ramp the \emph{fast} ramp. A step to 1.0~m/s (the hard start) is kept apart, because it changes final speed as well as acceleration.

Readings pass through a sensor model that is the only part of the code allowed to use the simulator's true torque. Per wheel, it divides delivered torque by the true torque per amp to obtain phase current \emph{before} any averaging, then adds a 10\% scale error and an offset of 2\% of rated current. Wheel speed has a scale error of 0.5\%, body speed 2\% and 0.01~m/s of white noise, and distances 2\%. Everything is sampled at 100~Hz. Deleting the true torque and gain from the traces after this stage changed none of 142 checked feature vectors.

All starts are summarised over the same 3~s window. A start that does not reach 90\% of its target is given a time of 3~s and a flag. The features are time to speed, mean acceleration, the flag, phase-current statistics during the rise and at steady speed, mean slip, drift and distance. Peak slip did not converge with the simulation time step and is left out of the main model. Ten independent noise draws are made per start and are treated as nested within the robot.

\subsection{Predictors}\label{sec:predictors}
Table~\ref{tab:models} defines the predictors. All learned models share one architecture, one split and one training schedule: the terrain numbers pass through a small network, are joined with specifications and start features, and a second network returns a logit. Binary cross-entropy, AdamW and early stopping on held-out robots and patches are used, with five seeds. Logits are averaged over the three approach views. The model is never told the condition.

\begin{table}[t]
\centering\footnotesize\setlength{\tabcolsep}{4pt}
\caption{What each predictor reads. Terrain: five shape numbers. Specs: published specifications. Status: what driver and battery report at rest.}\label{tab:models}
\begin{tabular}{@{}lcccccc@{}}
\toprule
 & & & \multicolumn{3}{c}{Drive-off} & \\
\cmidrule(lr){4-6}
Predictor & Terrain & Specs & Time & Current & Motion$^{a}$ & Status \\
\midrule
Specifications & \checkmark & \checkmark & & & & \\
Telemetry$^{b}$ & \checkmark & \checkmark & & & & \checkmark \\
\addlinespace[2pt]
Timing alone$^{c}$ & & & \checkmark & & & \\
Patch-free$^{d}$ & \checkmark & \checkmark & \checkmark & & & \\
Learned timing & \checkmark & \checkmark & \checkmark & & & \\
\quad with current & \checkmark & \checkmark & \checkmark & \checkmark & & \\
Full model & \checkmark & \checkmark & \checkmark & \checkmark & \checkmark & \\
Identified physics$^{e}$ & \checkmark & \checkmark & \checkmark & \checkmark & \checkmark & \\
\bottomrule
\end{tabular}

\smallskip\raggedright $^{a}$ Slip, drift and distance. $^{b}$ Also tested together with a start. $^{c}$ Minus the time to speed; nothing is trained. $^{d}$ The specification score plus a correction from the time to speed that never sees the patch. $^{e}$ Drive force, dead wheels and grip from explicit equations, then quasi-static checks with eight fitted numbers.
\end{table}

The patch-free predictor tests Proposition~\ref{prop:ident}. It is fitted on logits of the specification model for robots that model was not trained on, and its stopping point is chosen on held-out training robots. By construction it cannot change the order of patches for a robot in a given condition.

\begin{table*}[t]
\centering\footnotesize
\caption{The tests. No robot or patch of a reported test is used for its fitting, early stopping or thresholds. Codes in parentheses are those of the supplementary material, which also shows the split in detail.}\label{tab:sets}
\begin{tabular}{@{}llllll@{}}
\toprule
Test & Robots & Cases & What it adds & Evidence & Section \\
\midrule
Constant-limit (R8) & 30 & 60 patches, 10 conditions & Fixed torque limits & Retrospective & \ref{sec:mech}, \ref{sec:curve}, \ref{sec:decisions} \\
Physical-motor (R20) & 30 & 60 patches, 12 conditions & Motor curve, battery sag, heat, soft ground & Retrospective & \ref{sec:mech}, \ref{sec:curve}, \ref{sec:decisions} \\
Datasheet-error (R21) & 30 & 60 patches, 18 conditions & The same, wrong datasheets, small faults & Retrospective & \ref{sec:mech}, \ref{sec:curve}, \ref{sec:decisions} \\
\addlinespace[3pt]
Start rule, scale & 60 & 4 accelerations & Datasheet value against recognition & New frozen & \ref{sec:rule} \\
Start rule, alarm & 240 & 3 healthy days, 6 losses & One start against a chosen loss & New frozen & \ref{sec:rule} \\
\addlinespace[3pt]
Sixteen earlier tests & new in each & 51 decisions & Motors, contact, controllers, sensors, faults & Earlier frozen & \ref{sec:robust} \\
Second engine & 20 of R21 & 40 patches, 6 conditions & MuJoCo with its own drive, contact and sensor & New frozen & \ref{sec:robust} \\
\addlinespace[3pt]
Known routes & 48 & 80 layouts, 7 conditions & Repeat a route or take the bypass & New frozen & \ref{sec:route} \\
Unknown routes & 48 & 42 layouts & The same choice without a first crossing & New frozen & \ref{sec:route} \\
\bottomrule
\end{tabular}
\end{table*}

\subsection{Four uses of a score}\label{sec:metrics}
A traversability score can be asked for different things. The first two are the questions of the introduction.
\begin{enumerate}
\item \emph{Ranking conditions.} Over every robot and patch, the share of pairs of conditions, one passing and one failing, in which the passing one scores higher (ties count half). It asks: in which state can this robot take this patch? Specifications do not change with condition and score exactly 0.5.
\item \emph{Ranking terrain.} The AUROC over patches within one robot and condition, averaged over robot--condition units. It asks: which patch is easier for this robot now?
\item \emph{Decisions.} False-go rate (failing patches accepted), false-stop rate (passing patches refused) and Brier score. The threshold of each model is set at a 20\% false-stop rate on 24 calibration robots and 30 calibration patches that are used neither for fitting nor in the test sets, separately for each training seed and noise draw, and is then left unchanged.
\item \emph{Choices.} Failures when the best-scored of several options is taken, compared with perfect knowledge.
\end{enumerate}

\begin{figure*}[t]
\centering
\includegraphics[width=0.95\textwidth]{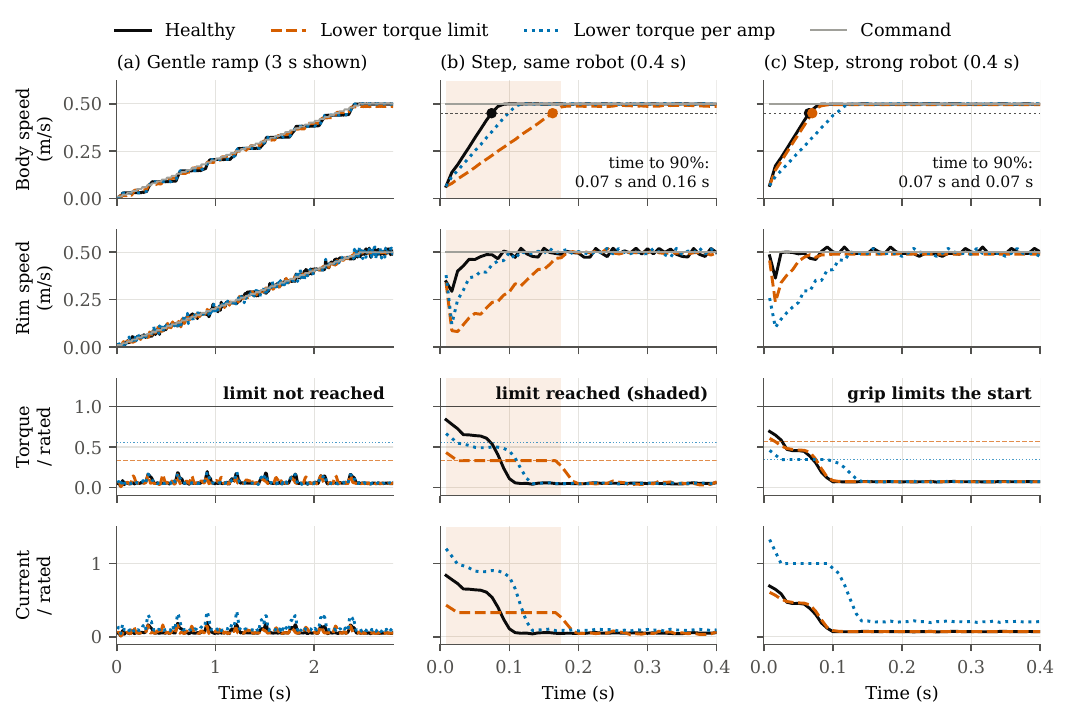}
\caption{\textbf{A lower torque limit shows only when the drive reaches it.} Recorded starts: healthy, with a lower torque limit and with less torque per amp. The gentle ramp is shown for 3~s, the steps for 0.4~s. Thin lines in the third row are the torque limits; current is phase current. (a) Gentle ramp: torque stays far below every limit, speeds coincide, and only the current of the gain fault stands out. (b) Step start of the same robot: the weak motors sit at their limit in the shaded interval, and the robot reaches 90\% of its target speed (dots) late. (c) A stronger robot whose reduced limit is still above the grip of the floor: the loss stays almost hidden even in a step. Each robot is the one whose slowdown is closest to the median of its group.}\label{fig:traces}
\end{figure*}

\subsection{Statistics}
Differences are paired. Intervals are 95\% percentile intervals from 2000 resamples~\cite{efron} (400 for terrain ranking and choices, 1000 for the AUROC of the start rule, 4000 for the other results of the start tests and for the route tests, where layouts take the place of patches) in which robots and patches are resampled independently; training seeds and noise draws are averaged within each robot. An interval that contains zero is reported as uncertain, not as equality.

\section{Tests and their status}\label{sec:design}
Table~\ref{tab:sets} lists the tests. They give three kinds of evidence. \emph{Earlier frozen tests} had written rules, predictions and margins, fixed by checksums before the test runs, and were evaluated once. \emph{Retrospective} analyses re-use three of these sets under one protocol, to compare starts and predictors after the main effect was known. \emph{New frozen tests} had code, primary comparisons and thresholds fixed before any test run.

\section{Results}\label{sec:results}
\begin{figure}[t]
\centering
\includegraphics[width=\columnwidth]{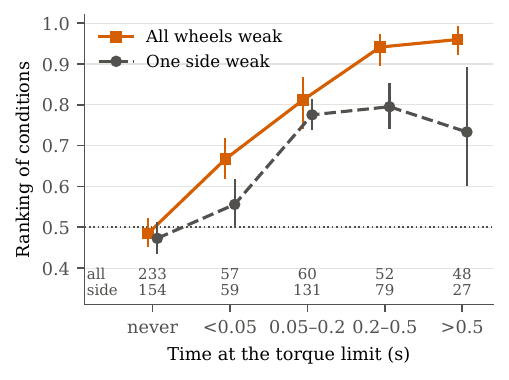}
\caption{\textbf{The longer at the limit, the clearer the loss.} Ranking of healthy over weakened robots by timing alone, against the time the affected wheels spent at their torque limit. Three test sets and five starts; bars are 95\% intervals over robots. The number of starts is given above the axis.}\label{fig:limit}
\end{figure}

\begin{figure*}[t]
\centering
\includegraphics[width=\textwidth]{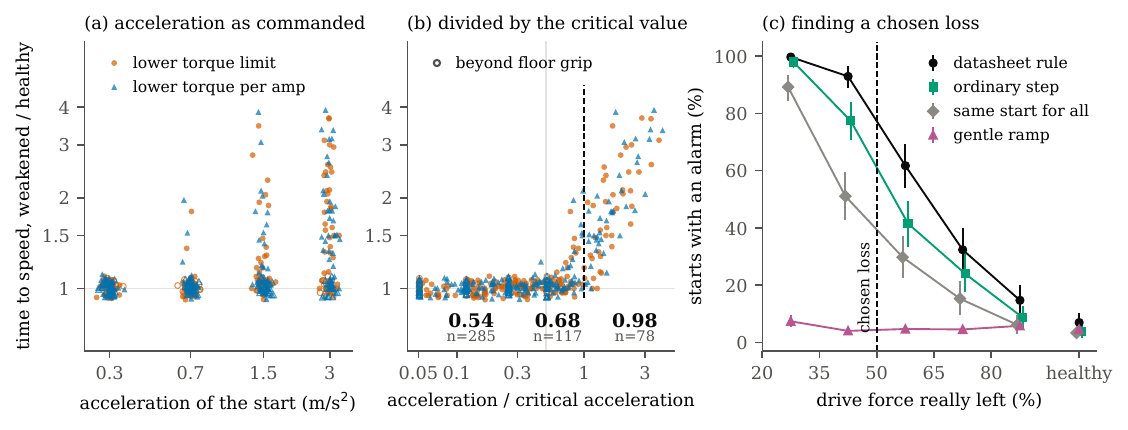}
\caption{\textbf{The datasheet tells how hard to start.} (a, b) First test, 60 new robots, 30--70\% of the drive force left: time to speed of the weakened robot over that of the same robot when healthy, against the acceleration of the start and against the same divided by the critical value of Eq.~(\ref{eq:rule}). Bold numbers: probability that the weakened start is the slower one, below half, between and above the critical value (chance 0.5), with $n$ starts. Open symbols: losses beyond the grip of the floor. (c) Second test, 240 new robots, those whose datasheet allows the test: share of single starts that raise an alarm when the loss to be found is half of the drive force and nothing but the datasheet is known. Bars are 95\% intervals over robots.}\label{fig:rule}
\end{figure*}
\subsection{When does a drive-off reveal a torque loss?}\label{sec:mech}

\textbf{A loss shows once the drive reaches its limit.} Figure~\ref{fig:traces} shows the mechanism, and Fig.~\ref{fig:limit} tests it on all three sets and all five starts, with the active limit logged on every wheel. Robots with weak motors that never reached their limit were ranked against healthy ones at 0.485 (0.451 to 0.522), pure chance, as Proposition~\ref{prop:dead} predicts. Beyond 0.5~s at the limit the ranking was 0.960 (0.922 to 0.994). The gentle ramp brought 21\% of these robots to their limit, the fast ramp 61\% and the step 87\%.

\textbf{A limit-reaching start measures the net drive force.} In the constant-limit test, the acceleration of 92 torque-limited steps ordered robots and conditions almost exactly as their true net drive force per weight (rank correlation 0.995). The ratio of the two was 0.925 in the median; the wheels' inertia alone predicts $1/1.08=0.926$ (Proposition~\ref{prop:ident}).

\textbf{Grip hides a loss that ramps do not mind.} In four of the 30 robots the weakened drive still exceeded the floor's grip. Their weak starts took 1.12 times as long as their healthy ones, against 2.07 for the others. As Proposition~\ref{prop:grip} predicts, the hidden loss changed only 1 of 60 outcomes on ramps that grip no better than the floor.

\subsection{Can the datasheet tell how hard to start?}\label{sec:rule}

The best acceleration differs between robots, and Eq.~(\ref{eq:rule}) gives one per robot. We tested it twice on new robots with hidden datasheet errors, first as a scale and then as an alarm an engineer could use.

\begin{figure}[t]
\centering
\includegraphics[width=\columnwidth]{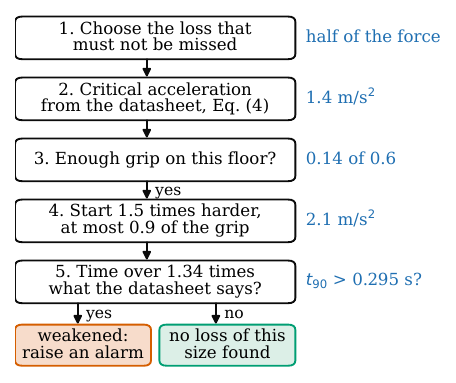}
\caption{\textbf{The rule in five steps.} Right: the numbers for the 81~kg robot of Table~\ref{tab:example}; $t_{90}$ is the time to 0.45~m/s, 90\% of the final speed. If the answer to step~3 is no, the start needs a floor with more grip.}\label{fig:steps}
\end{figure}

\textbf{As a scale.} Sixty robots made ramps of four accelerations with 30--70\% of their drive force left. Above the critical acceleration, a weakened start was slower than a healthy one with probability 0.980 (0.958 to 0.997), as predicted. Below half of it the order was close to chance, at 0.541 (0.478 to 0.603; the frozen margin of 0.60 was narrowly missed). The scaled acceleration predicted recognition better than the acceleration itself (AUROC 0.787 against 0.685; Fig.~\ref{fig:rule}a,~b). From 1.5 times the critical value on, all 41 weakened starts were recognised, and this factor was taken into the second test.

\begin{figure*}[t]
\centering
\includegraphics[width=0.96\textwidth]{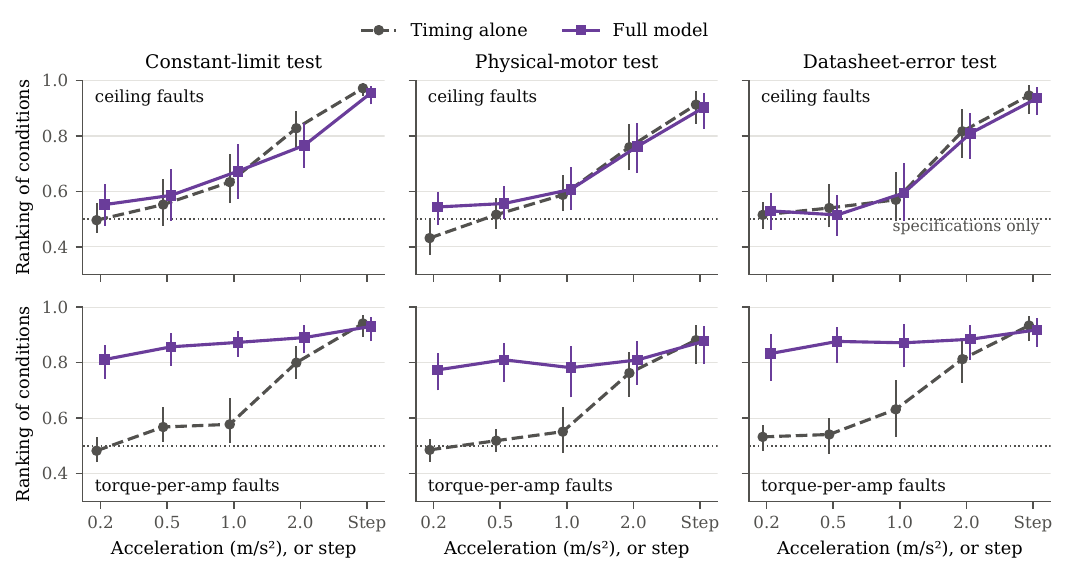}
\caption{\textbf{Harder starts rank conditions better.} Condition ranking against the acceleration of a start to 0.5~m/s, for three test sets with their own robots and terrain. Top: ceiling faults, which a gentle start does not show. Bottom: torque-per-amp faults, which the full model reads from the current. Bars are 95\% intervals over robots and patches.}\label{fig:curve}
\end{figure*}

\textbf{As an alarm for a chosen loss.} Here the loss that must not be missed is chosen in advance: half of the drive force. The datasheet then gives one ramp per robot, $1.5\,a^\ast(0.5)$, capped at 0.9 of the floor's grip (the cap applied to 55 of the 166 robots below). The expected time is 0.45~m/s over this acceleration, or over $a^\ast(1)$ or the floor's grip if one of these is lower, plus half a sample (5~ms). An alarm is raised if a single start takes more than 1.34 times the expected time. This factor gave 5\% false alarms on the 119 of 180 development robots with enough grip and holds for this start read at 100~Hz; other starts and sampling rates have their own. The 240 new robots were tested healthy on three days and with six losses of 5--80\%, with day-to-day changes of mass and rolling losses that the method is not told.

\emph{One start was enough.} On 166 of the 240 robots the datasheet says that the floor has enough grip for this test. There the rule found 97\% (95\% to 98\%) of the losses of half or more, with nothing but the datasheet (Fig.~\ref{fig:rule}c). An ordinary step found 88\%, the same 3.8~m/s$^2$ for every robot 72\%, and the gentle ramp 6\%. Over all 240 robots, with every miss counted, the rule found 76\%. It led the fixed start by 26 points (22 to 30) and the step by 11 points (9 to 14).

\emph{False alarms} were raised by 6.9\% of healthy starts (3.9 to 10.3\%; we had predicted an upper end below 10\%). At an equal rate of 5\% for all starts the rule still led, with 96\% against 90\% for the step and 74\% for the fixed start (exploratory). In MuJoCo the rule found 96\% (93\% to 98\%).

\emph{With a stored healthy start} the datasheet is needed less. Any start that is hard enough then serves: the rule and the ordinary step both found more than 99\% of these losses on the testable robots, and over all robots the step was the better of the two (91\% against 85\%). The rule therefore matters most on the first day with a robot, or whenever no healthy record exists. Losses smaller than the chosen one are found less often, as intended: 55\% of losses of 30--50\%.

\begin{table}[t]
\centering\footnotesize
\caption{The rule applied to three of the 60 robots, at the 10th, 50th and 75th percentile of peak drive force per weight. The last columns give $a^\ast$ in m/s$^2$ when 70\%, 50\% and 30\% of the drive force is left. ``$>$ grip'': $a^\ast/g$ exceeds the grip of the floor (0.6), so the loss cannot be read from the acceleration there.}\label{tab:example}
\setlength{\tabcolsep}{4pt}\begin{tabular}{@{}rrrrrrrr@{}}
\toprule
Mass & Wheels, & \multicolumn{2}{c}{Torque (Nm)} & $\lambda_\text{pk}$ & \multicolumn{3}{c}{$a^\ast$ for force left} \\
\cmidrule(lr){3-4}\cmidrule(l){6-8}
(kg) & radius (m) & rated & peak & & 70\% & 50\% & 30\% \\
\midrule
81.3 & 4, 0.206 & 7.9 & 13.4 & 0.33 & 2.0 & 1.4 & 0.8 \\
26.4 & 12, 0.043 & 0.35 & 0.68 & 0.72 & 4.6 & 3.2 & 1.7 \\
5.8 & 6, 0.058 & 0.47 & 0.75 & 1.37 & $>$ grip & 5.8 & 3.1 \\
\bottomrule
\end{tabular}
\end{table}

\textbf{A worked example.} Figure~\ref{fig:steps} follows the first robot of Table~\ref{tab:example} through the rule. Its peak drive force per weight is $\lambda_\text{pk}=4\times13.4/(0.206\times81.3\times9.81)=0.33$ and its nominal loss is $0.109\times0.19=0.021$. To notice that half the force is gone, the start must exceed $9.81\,(0.5\times0.33-0.021)\approx1.4$~m/s$^2$. The test start is 1.5 times harder, 2.1~m/s$^2$, and is below the cap. A healthy robot then needs $0.45/2.09+0.005=0.22$~s to 0.45~m/s, and the alarm is raised above $1.34\times0.22=0.295$~s. A gentle 0.2~m/s$^2$ start lies below the critical value of all robots, even for a loss of 70\%.

\subsection{How much does a hard start help to rank conditions?}\label{sec:curve}

\begin{table}[t]
\centering\footnotesize\setlength{\tabcolsep}{4pt}
\caption{Condition ranking over all conditions of each test, for starts to the same final speed. Specifications alone score 0.500. The supplementary material has all predictors, starts and intervals.}\label{tab:main}
\begin{tabular}{@{}llrrr@{}}
\toprule
 & & Constant & Physical & Datasheet \\
Predictor & Start & limit & motor & error \\
\midrule
Timing alone & Gentle ramp & 0.523 & 0.518 & 0.526 \\
 & Fast ramp & 0.774 & 0.738 & 0.767 \\
 & \textbf{Step} & \textbf{0.882} & \textbf{0.889} & \textbf{0.893} \\
\addlinespace[3pt]
Full model & Gentle ramp & 0.662 & 0.646 & 0.678 \\
 & Fast ramp & 0.789 & 0.796 & 0.823 \\
 & \textbf{Step} & \textbf{0.884} & \textbf{0.895} & \textbf{0.890} \\
\bottomrule
\end{tabular}
\end{table}

\textbf{The harder the start, the better the ranking.} With final speed, sensors and window held equal, the step ranked conditions better than every ramp in all three tests (Fig.~\ref{fig:curve}, Table~\ref{tab:main}). In the datasheet-error test its lead was $+0.212$ ($+0.162$ to $+0.268$) over the gentle ramp and $+0.067$ ($+0.040$ to $+0.092$) over the fast one. The step does not need to be extreme: a step to 1.0~m/s was no better than one to 0.5~m/s.

\textbf{The two fault families behave as the theory says.} For ceiling faults, ramps up to 0.5~m/s$^2$ stayed close to chance (0.51--0.59), and only a hard start helped. Torque-per-amp faults could already be read from the current of the gentlest ramp (0.833 in the datasheet-error test), where timing alone could not (0.532).

\textbf{One number is enough.} After a step, timing alone, without training or terrain input, ranked conditions about as well as the full model; the difference was $-0.002$ ($-0.022$ to $+0.016$) in the datasheet-error test and similar in the others. A correction that never sees the patch and an explicit identification of the drive did equally well. This is what Proposition~\ref{prop:ident} predicts: the information is in the measurement, not in the learner. The learned model adds a score that can be compared across robots and patches.

\textbf{Telemetry is a complement.} What the driver and battery report at rest covers ceiling faults well (0.891), but not grip, payload or torque per amp. Over all conditions the step led it by $+0.291$ ($+0.250$ to $+0.327$).

\textbf{The reading also helps an image-based map.} We rebuilt the CAT architecture~\cite{cat} from its paper and adapted it to our labels, with substitutes for some components (supplementary material). Adding the readings of a hard start raised its condition ranking from 0.498 to 0.861 ($+0.364$, $+0.318$ to $+0.409$). The benefit is thus not tied to our small terrain model. This is not an evaluation of CAT itself, which was designed to distinguish vehicles and not conditions.

\subsection{Does the result hold in other simulations?}\label{sec:robust}
\textbf{Sixteen earlier frozen tests.} These compared a start to 1.0~m/s with the gentle ramp, each on new robots and terrain. The lead held with torque--speed motors ($+0.227$), battery sag, heating and soft ground ($+0.282$), datasheet errors ($+0.249$), sprung cylinder wheels ($+0.241$), a delayed 60~Hz speed loop ($+0.186$), compliant contact ($+0.280$), sliding friction ($+0.241$) and slow, noisy driver-like sensing ($+0.242$). The sensor need not be fast: with body speed reported at only 6.5~Hz, the rate of the wheel data on a common field robot~\cite{larocque}, timing alone after a step still ranked conditions at 0.82--0.83. The start is best taken on level ground of known surface, where the ranking was 0.850 against 0.747 on unknown, sloped or slippery ground. The supplementary material lists all 51 frozen decisions with their outcomes, among them the limits of the reading: faults of 5--20\% and failed cooling were not resolved by one short start.

\begin{figure*}[t]
\centering
\includegraphics[width=0.96\textwidth]{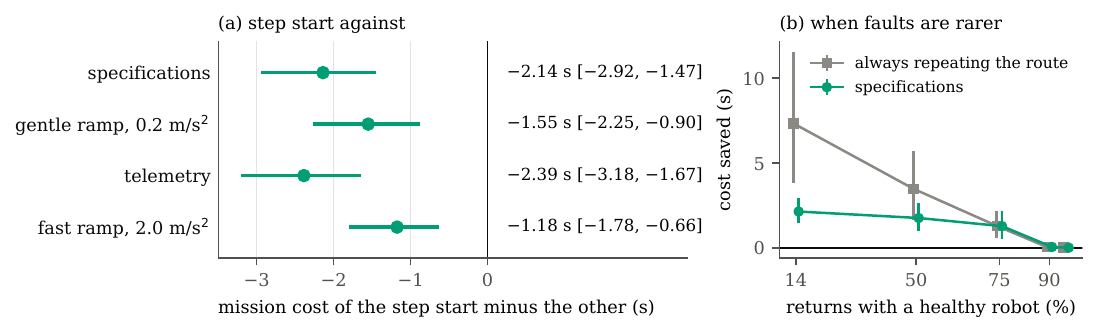}
\caption{\textbf{A step start lowers mission cost on known routes.} 48 robots, seven conditions. (a) Mission cost after a step start minus the cost with other sources of information, with 95\% intervals over robots and layouts; negative values favour the step. (b) Cost saved by the step start when other shares of the returns are healthy, every method re-tuned for that share (exploratory).}\label{fig:route}
\end{figure*}

\textbf{A second physics engine.} We rebuilt the mechanism in MuJoCo~\cite{todorov}. The two engines share the descriptions of robots, faults and terrain, the definition of a successful crossing and the assumption of rigid Coulomb contact. The new code has its own drive (a PI speed loop acting on current, winding resistance, back-EMF and a 24~V supply), its own contact settings and its own sensor. The test covers 20 four- and six-wheel robots, 40 patches and six conditions: 4800 crossings, each paired with its Isaac label. The engines agreed on 98.4\% of crossings. Where a weak drive changed the outcome in either engine, it did so in both for 47 of 59 robot--patch pairs.

The primary comparison replicated. For healthy against weak robots, with timing alone, the step led the gentle ramp by $+0.511$ ($+0.400$ to $+0.613$) in MuJoCo and by $+0.377$ ($+0.233$ to $+0.482$) in Isaac on the same robots and patches. Models fitted only on Isaac data also transferred: applied unchanged, they ranked MuJoCo outcomes over all six conditions at 0.925 after a step and 0.653 after the gentle ramp.

\subsection{Does it improve decisions on single obstacles?}\label{sec:decisions}
\begin{table}[t]
\centering\footnotesize\setlength{\tabcolsep}{4pt}
\caption{Decisions in the datasheet-error test. Thresholds were fixed on calibration robots. Failures are for the best-scored of three random patches, faulted robots. The supplementary material has all tests, predictors and intervals.}\label{tab:uses}
\begin{tabular}{@{}lrrr@{}}
\toprule
 & Specs & Gentle ramp & Step \\
\midrule
Terrain ranking (AUROC) & 0.944 & 0.951 & 0.953 \\ \addlinespace[3pt]
Healthy, false go (\%) & 12.3 & 13.9 & 15.1 \\
Healthy, false stop (\%) & 19.0 & 15.1 & 12.6 \\
Faulted, false go (\%) & 14.4 & 14.6 & 11.5 \\
Faulted, false stop (\%) & 15.7 & 13.4 & 14.6 \\
\addlinespace[3pt]Failures per 100 choices & 20.4 & 19.8 & 19.4 \\
\bottomrule
\end{tabular}
\end{table}

\textbf{The order of the terrain comes from the map.} Specifications and terrain already order the patches of one robot well (AUROC 0.944), and a start changes this little (Table~\ref{tab:uses}). A drive-off does not tell a robot which of two patches is easier. It tells it how far down the common order it can still go.

\textbf{Go or no-go.} With the thresholds of each predictor fixed in advance on calibration robots, the step start made faulted robots attempt fewer obstacles they could not cross: false-go decisions fell from 14.4\% to 11.5\% in the datasheet-error test, with no more false stops. The gentle ramp left them unchanged. Healthy robots, in turn, became bolder: they stopped needlessly less often, at the price of a few more false-go decisions. In the other two tests the gain came as fewer false stops, with no resolved change in false-go decisions.

\textbf{Choosing among obstacles.} When a robot can choose the best of several patches, the easiest one is usually the same for a healthy and a faulted robot, and the reading adds little. It matters when the question is whether to go at all, which we examine next.

\subsection{When does the reading lower mission cost?}\label{sec:route}
The introduction asked whether a robot should take a ramp it climbed last week. This test puts that question to 48 new robots on 80 new layouts, each with a short crossing over a ramp, step, gap or rough ground and a bypass that is 3--8~m longer. A route is \emph{known} to a robot if it crossed both branches in time when healthy, which gave 1629 robot--route pairs. The robot then returns, healthy or with one of six faults, and takes the short crossing if its score exceeds a threshold, else the bypass. The outcome is mission cost: the travel time if the chosen branch is crossed in time, and five times the nominal bypass time otherwise. Every predictor, specifications included, received its threshold in the same way from earlier robots.

\textbf{A drive-off lowered the cost of the mission.} Reading a step start cut the mean cost from 21.2~s with specifications to 19.1~s, a tenth of the cost and about a quarter of the gap to perfect knowledge (13.2~s). Both primary comparisons, against specifications and against the gentle ramp, were shown (Fig.~\ref{fig:route}a). Robots repeated 73\% of the crossable routes instead of 52\% and still attempted fewer of the impassable ones (12\% against 14\%). The mean cost fell in each of the seven conditions. The start was recorded separately and stands for the robot's normal departure, so no extra time is charged. A start made only for the reading would still pay if it took less than the 2.1~s saved.

\textbf{The step also beat the alternatives.} It led telemetry and the fast ramp, where we had predicted no resolvable difference. Timing with specifications did as well as all readings together. The gain held when a failure cost twice or twenty times the bypass time.

\textbf{When the reading pays.} In this test six of seven returns are with a fault. We therefore re-tuned every method for other shares and re-weighted the test (Fig.~\ref{fig:route}b). With half of the returns healthy, the step saved 1.8~s against specifications and 3.5~s against always repeating the route; with three quarters healthy it still saved 1.3~s against both. When nine in ten returns are healthy, all methods are equal at the standard price, and the reading pays where a failure is expensive: at twenty times the bypass time it saved 2.3~s.

\textbf{Unknown obstacles need grip as well.} An earlier frozen test asked for more: the same choice between branches the robot had never driven. There the predicted benefit was not shown ($+1.87$ ($-0.53$ to $+4.46$)~s); a later exploratory analysis traces the cost to ramps too slippery for any drive, whose friction the predictors were not told. The known-route test was designed after that result. The reading tells whether the robot has changed, not whether an unknown surface will hold; the two answers belong together.

\section{Discussion}
\textbf{What a drive-off is good for.} The start measures the robot, not the terrain. One number, the net drive force per weight, orders the conditions of a robot, and the order of the patches comes from the map. This division is useful in practice. The reading can be taken once, on a level floor of known surface, before the first obstacle, and passed to whatever terrain model is in use, as an input or as a robot-wide correction. A large network is not required for it. Its value shows when a robot returns to a route it knows: it then used more of the routes it could still cross and attempted fewer of those it could not.

\textbf{How to start.} Equation~(\ref{eq:rule}) turns the datasheet into a start command: choose the smallest loss that matters, start at 1.5 times its critical acceleration, and compare the time with the one the command implies. For losses of half the drive force or more, on a floor with enough grip, this found 97\% of cases without any earlier record of the robot. Once a healthy start has been stored, an ordinary step command to 0.5~m/s does as well, because for many robots it already exceeds the critical value. A start command limited to a gentle acceleration, common in practice to protect payload and mechanics, stays below the critical value by design. A robot that must keep such a limit can still read torque per amp and payload from current, and can take ceilings from the driver's telemetry where that is available.

\textbf{When to trust the reading.} The reading is informative about a ceiling if the start reached one. This can often be seen in the drive's own signals, as a current near its peak while the wheel speed lags its command. A start that shows neither is no proof of a healthy drive. A simple flag of this kind found 57--60\% of the starts that had reached a limit, with 3--4\% false alarms (supplementary material), so it serves as a warning.

\subsection*{Limitations}
All results are from simulation, with sensor and motor models of our own; two engines agree with each other, which is not the same as agreement with a real robot. Faults are idealised as constant factors, and the design rule covers losses shared by all wheels; soft ground is modelled as added resistance without sinkage, and terrain numbers come from three views of an isolated obstacle without friction or localisation error. The start does not resolve losses of 5--20\%, does not correct datasheet errors of healthy robots, needs a floor whose grip exceeds the critical value, and cannot anticipate limits that appear only under sustained load. Averaged over all terrain its effect on decisions is modest, because condition changes the outcome of about one robot--patch pair in five. The benefit for route decisions was shown for routes the robot had crossed before; on unknown obstacles it was not, and an estimate of grip is needed there. The robots have a low centre of mass, so a sudden start did not tip them (at most 7.4$^\circ$ of pitch in the physical-motor test); tall robots may need a gentler one. The comparison of predictors re-uses test sets whose main result was known.

\section{Conclusion}
A drive-off can tell a wheeled robot how much of its drive it still has, and the datasheet says how hard the drive-off must be. Below a critical acceleration, a drive with a lowered torque limit moves like a healthy one and no learner can recover the difference. Above it, the weakness is plain: a single number, the time to speed, orders the conditions of the robot about as well as a learned model does. On new robots, a start chosen from the datasheet found 97\% of losses of half the drive force or more, wherever the floor had enough grip. An ordinary step to 0.5~m/s usually passes the critical value as well. It ranked conditions at 0.88--0.90 on three sets of unseen robots, against 0.65--0.68 for a gentle ramp, with the same result in a second physics engine. Robots that used this reading to decide whether to repeat a known route saved a tenth of the mission cost. The practical rule is simple. Start hard enough to reach the limit that may have changed, and read the time.

\section*{CRediT authorship contribution statement}
\textbf{Mohamed Gallai:} Conceptualization, Methodology, Software, Validation, Formal analysis, Investigation, Data curation, Visualization, Writing -- original draft. \textbf{Anwar Elhadad:} Supervision, Resources, Review \& editing.

\section*{Declaration of competing interest}
The authors declare that they have no known competing financial interests or personal relationships that could have appeared to influence the work reported in this paper.

\section*{Funding}
This research did not receive any specific grant from funding agencies in the public, commercial, or not-for-profit sectors.

\section*{Data availability}
Code, frozen rules, simulated labels, recorded starts, evaluation logs and the raw traces behind Section~\ref{sec:mech} are available on Zenodo at \url{https://doi.org/10.5281/zenodo.25741945}.

\section*{Declaration of generative AI and AI-assisted technologies in the manuscript preparation process}
The authors used AI tools to assist with manuscript preparation and research-related tasks. All content was reviewed by the authors, who take full responsibility for the final work.

\bibliographystyle{elsarticle-num}
\bibliography{refs}
\end{document}

\maketitle
This document has two parts. Part~A supports the analyses that are new in the article. Part~B records the earlier tests, their rules, results and all 51 frozen decisions. In Part~B, \emph{within-robot ranking} is the ranking of conditions of the article, the \emph{hard start} is the step to 1.0~m/s and the \emph{drive-off} the step to 0.5~m/s; test names give the code (R6--R21) used in both documents.
\part*{Part A. New analyses}
\section{Index of the analyses}
Table~\ref{tab:sindex} lists what each part of the article rests on. The checksums fix the content of the protocol files; the dates in them are our own record.
\begin{table}[H]\centering\footnotesize\setlength{\tabcolsep}{4pt}
\caption{Protocol index. F: earlier frozen test; R: retrospective; N: new test with a frozen protocol; E: exploratory.}\label{tab:sindex}
\begin{tabular}{@{}p{3.4cm}lp{3.6cm}p{4.2cm}p{3.6cm}@{}}\toprule
Analysis (article) & Type & Robots and cases & Primary outcome & Protocol or code \\ \midrule
Earlier acceleration tests (6.4) & F & 16 tests, new robots in each & 51 frozen decisions & Part B, \texttt{rules/} \\
Predictors, windows, uses (6.1, 6.3, 6.5) & R & R8, R20, R21: 30 robots and 60 patches each & Ranking of conditions & \texttt{ras/eval\_ras.py} \\
Start rule, scale (6.2) & N & 60 robots & Probability that the weakened start is slower & \texttt{ras3/FROZEN\_RULE.md} \\
Start rule, alarm (6.2) & N & 240 robots, 10 starts each & Detection and false alarms & \texttt{ras4/FROZEN\_RULE2.md} \\
MuJoCo (6.4) & N & 20 robots of R21, 40 patches & Step minus 0.2~m/s$^2$, timing alone & \texttt{ras/FROZEN\_MUJOCO.md} \\
Unknown routes (6.6) & N & 48 robots, 30+12 layouts & Mission cost against specifications & \texttt{ras/FROZEN\_ROUTE.md} \\
Known routes (6.6) & N & 48 robots, 80 layouts & Mission cost against specifications and gentle start & \texttt{ras2/FROZEN\_ROUTE2.md} \\
Healthy share, slow sensors, time step & E & Data of the tests above & Descriptive & \texttt{prior\_curve.py}, \texttt{slow\_replay.py}, \texttt{mj\_dt2.py} \\
\bottomrule\end{tabular}\end{table}

\section{Test sets and earlier protocol}
Three sets from the earlier frozen tests are re-used: R8 (constant limits, 10 conditions, 18,000 labels), R20 (physical motor, 12 conditions, 21,600 labels) and R21 (R20 with datasheet errors and small faults, 18 conditions, 32,400 labels). Each has 30 robots and 60 patches of its own. The labels and frozen simulation code are unchanged. The starts were run again only to record wheel-level signals; all 9 repeated start files that could be compared with the archived files were identical to them byte for byte.

\begin{figure}[H]\centering\includegraphics[width=0.6\textwidth]{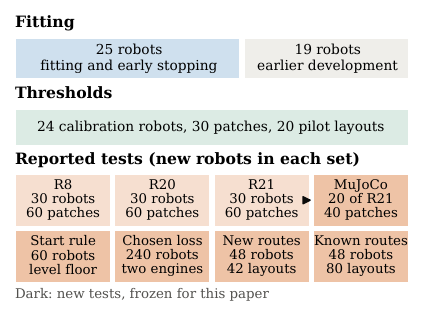}
\caption{Which robots are used for what. No robot or patch of a reported test is used for its fitting, early stopping or thresholds. MuJoCo re-uses robots and patches of R21. The thresholds for the known routes also use the earlier test on unknown routes, and those for the chosen loss 180 further development robots.}\label{fig:ssplit}\end{figure}

\section{Predictors and training}
The article names the predictors in words. \emph{Specifications} is also called Spec here, \emph{timing alone} uses the time to speed without training, \emph{learned timing} is a trained model given that time, and \emph{full} adds current, slip, drift and distance.

Inputs are standardised with the fitting split only. The terrain branch and the joint branch are the networks of the earlier tests (Section~\ref{sec:models}); an absent sensor is set to zero, so that all predictors have the same size. Fitting uses 25 robots and the 162 development patches; epochs are chosen on up to six held-out robots with extreme radius, strength or mass and 22 held-out patches. All predictors of a set are trained in one run, five seeds each, 150 epochs. Test and calibration labels are not read during training.

\textbf{Patch-free correction.} Let $s_0$ be the logit of the specification model and $t$ the measured time to 90\% of target. The expected time $t_0$ follows from the published drive force, capped by the floor's friction, less a median loss of 10.9\%, or from the ramp if that is slower. The corrected logit is $s_0+c(\log t/t_0,\log\hat\lambda)$, where $\hat\lambda$ is the published drive force per weight and $c$ is a linear term plus 16 $\tanh$ units, started at zero. It is fitted on logits $s_0$ from models that had not seen the robot (five folds), and its stopping step is chosen on held-out folds.

\textbf{Change after a first look.} A first version of this correction used the time without its expected value and stopped almost at once, which made it weak. We noticed this after a first scoring of R21 and replaced it by the version above, which makes the competitor stronger. Both versions are in the code. All results on R8, R20 and R21 in the article are labelled retrospective for this and similar reasons.

\section{Complete score tables}
Table~\ref{tab:sfull} gives the ranking of conditions for every predictor and start, and Table~\ref{tab:sint} the main differences with intervals.
After the 2.0~m/s$^2$ ramp in R21, held-out robots rejected the patch-free correction for four of five seeds, which explains its low value there beside that of timing alone.
\begin{table}[H]\centering\footnotesize\setlength{\tabcolsep}{4pt}
\caption{Ranking of conditions, all conditions, 3~s window. Ramps in m/s$^2$ to 0.5~m/s; steps to 0.5 and 1.0~m/s.}\label{tab:sfull}
\begin{tabular}{llrrrrrr}\toprule
Predictor & Set & 0.2 & 0.5 & 1.0 & 2.0 & Step 0.5 & Step 1.0 \\ \midrule
Timing alone & R8 & 0.523 & 0.584 & 0.604 & 0.774 & 0.882 & 0.883 \\
 & R20 & 0.518 & 0.537 & 0.580 & 0.738 & 0.889 & 0.875 \\
 & R21 & 0.526 & 0.555 & 0.596 & 0.767 & 0.893 & 0.888 \\
\addlinespace[2pt]
Patch-free & R8 & 0.513 & 0.584 & 0.600 & 0.774 & 0.882 & 0.883 \\
 & R20 & 0.500 & 0.512 & 0.562 & 0.737 & 0.889 & 0.875 \\
 & R21 & 0.500 & 0.500 & 0.500 & 0.553 & 0.893 & 0.888 \\
\addlinespace[2pt]
Patch-free, all readings & R8 & 0.611 & 0.627 & 0.722 & 0.772 & 0.875 & 0.884 \\
 & R20 & 0.527 & 0.606 & 0.654 & 0.764 & 0.862 & 0.860 \\
 & R21 & 0.500 & 0.500 & 0.585 & 0.609 & 0.653 & 0.639 \\
\addlinespace[2pt]
Learned timing & R8 & 0.509 & 0.577 & 0.600 & 0.769 & 0.874 & 0.875 \\
 & R20 & 0.514 & 0.531 & 0.569 & 0.734 & 0.881 & 0.867 \\
 & R21 & 0.503 & 0.539 & 0.586 & 0.766 & 0.888 & 0.883 \\
\addlinespace[2pt]
Learned timing + current & R8 & 0.651 & 0.676 & 0.739 & 0.804 & 0.884 & 0.881 \\
 & R20 & 0.667 & 0.687 & 0.715 & 0.807 & 0.897 & 0.883 \\
 & R21 & 0.683 & 0.697 & 0.734 & 0.824 & 0.888 & 0.883 \\
\addlinespace[2pt]
Full & R8 & 0.662 & 0.683 & 0.741 & 0.789 & 0.884 & 0.883 \\
 & R20 & 0.646 & 0.687 & 0.712 & 0.796 & 0.895 & 0.883 \\
 & R21 & 0.678 & 0.703 & 0.734 & 0.823 & 0.890 & 0.877 \\
\addlinespace[2pt]
Full + peak slip & R8 & 0.643 & 0.688 & 0.741 & 0.785 & 0.884 & 0.886 \\
 & R20 & 0.641 & 0.679 & 0.709 & 0.795 & 0.893 & 0.878 \\
 & R21 & 0.676 & 0.693 & 0.735 & 0.820 & 0.882 & 0.878 \\
\addlinespace[2pt]
Identified & R8 & 0.555 & 0.633 & 0.687 & 0.690 & 0.886 & 0.885 \\
 & R20 & 0.591 & 0.616 & 0.643 & 0.646 & 0.885 & 0.875 \\
 & R21 & 0.571 & 0.634 & 0.649 & 0.646 & 0.883 & 0.882 \\
\addlinespace[2pt]
Telemetry, no start & R8 & \multicolumn{6}{c}{0.566} \\
 & R20 & \multicolumn{6}{c}{0.653} \\
 & R21 & \multicolumn{6}{c}{0.599} \\
Telemetry + start & R8 & -- & -- & -- & 0.815 & 0.889 & -- \\
 & R20 & -- & -- & -- & 0.819 & 0.896 & -- \\
 & R21 & -- & -- & -- & 0.833 & 0.893 & -- \\
\bottomrule\end{tabular}\end{table}

\begin{table}[H]\centering\footnotesize\setlength{\tabcolsep}{4pt}
\caption{Ranking of conditions, healthy, weak all, weak side, 3~s window. Ramps in m/s$^2$ to 0.5~m/s; steps to 0.5 and 1.0~m/s.}\label{tab:sfullceiling}
\begin{tabular}{llrrrrrr}\toprule
Predictor & Set & 0.2 & 0.5 & 1.0 & 2.0 & Step 0.5 & Step 1.0 \\ \midrule
Timing alone & R8 & 0.496 & 0.553 & 0.634 & 0.828 & 0.972 & 0.971 \\
 & R20 & 0.432 & 0.516 & 0.588 & 0.760 & 0.913 & 0.910 \\
 & R21 & 0.515 & 0.540 & 0.570 & 0.817 & 0.946 & 0.954 \\
\addlinespace[2pt]
Patch-free & R8 & 0.534 & 0.553 & 0.631 & 0.828 & 0.972 & 0.971 \\
 & R20 & 0.509 & 0.517 & 0.571 & 0.757 & 0.913 & 0.909 \\
 & R21 & 0.500 & 0.500 & 0.500 & 0.563 & 0.946 & 0.954 \\
\addlinespace[2pt]
Patch-free, all readings & R8 & 0.524 & 0.577 & 0.626 & 0.778 & 0.969 & 0.967 \\
 & R20 & 0.493 & 0.532 & 0.552 & 0.696 & 0.855 & 0.859 \\
 & R21 & 0.500 & 0.500 & 0.514 & 0.582 & 0.678 & 0.646 \\
\addlinespace[2pt]
Learned timing & R8 & 0.516 & 0.549 & 0.628 & 0.821 & 0.962 & 0.964 \\
 & R20 & 0.577 & 0.534 & 0.578 & 0.757 & 0.902 & 0.894 \\
 & R21 & 0.484 & 0.518 & 0.564 & 0.813 & 0.940 & 0.947 \\
\addlinespace[2pt]
Learned timing + current & R8 & 0.495 & 0.504 & 0.630 & 0.812 & 0.962 & 0.961 \\
 & R20 & 0.557 & 0.545 & 0.591 & 0.767 & 0.906 & 0.892 \\
 & R21 & 0.483 & 0.497 & 0.545 & 0.814 & 0.917 & 0.930 \\
\addlinespace[2pt]
Full & R8 & 0.553 & 0.586 & 0.673 & 0.766 & 0.955 & 0.953 \\
 & R20 & 0.544 & 0.557 & 0.607 & 0.762 & 0.903 & 0.874 \\
 & R21 & 0.530 & 0.515 & 0.595 & 0.810 & 0.936 & 0.913 \\
\addlinespace[2pt]
Full + peak slip & R8 & 0.499 & 0.573 & 0.669 & 0.754 & 0.960 & 0.959 \\
 & R20 & 0.556 & 0.558 & 0.606 & 0.755 & 0.901 & 0.862 \\
 & R21 & 0.546 & 0.522 & 0.591 & 0.799 & 0.928 & 0.917 \\
\addlinespace[2pt]
Identified & R8 & 0.462 & 0.538 & 0.527 & 0.511 & 0.971 & 0.972 \\
 & R20 & 0.553 & 0.515 & 0.500 & 0.505 & 0.894 & 0.896 \\
 & R21 & 0.511 & 0.531 & 0.487 & 0.431 & 0.921 & 0.934 \\
\addlinespace[2pt]
Telemetry, no start & R8 & \multicolumn{6}{c}{0.838} \\
 & R20 & \multicolumn{6}{c}{0.730} \\
 & R21 & \multicolumn{6}{c}{0.891} \\
Telemetry + start & R8 & -- & -- & -- & 0.942 & 0.965 & -- \\
 & R20 & -- & -- & -- & 0.857 & 0.907 & -- \\
 & R21 & -- & -- & -- & 0.919 & 0.938 & -- \\
\bottomrule\end{tabular}\end{table}

\begin{table}[H]\centering\footnotesize\setlength{\tabcolsep}{4pt}
\caption{Ranking of conditions, healthy and torque-per-amp faults, 3~s window. Ramps in m/s$^2$ to 0.5~m/s; steps to 0.5 and 1.0~m/s.}\label{tab:sfullgain}
\begin{tabular}{llrrrrrr}\toprule
Predictor & Set & 0.2 & 0.5 & 1.0 & 2.0 & Step 0.5 & Step 1.0 \\ \midrule
Timing alone & R8 & 0.482 & 0.568 & 0.577 & 0.800 & 0.941 & 0.932 \\
 & R20 & 0.485 & 0.518 & 0.551 & 0.762 & 0.881 & 0.875 \\
 & R21 & 0.532 & 0.541 & 0.631 & 0.812 & 0.934 & 0.931 \\
\addlinespace[2pt]
Patch-free & R8 & 0.524 & 0.567 & 0.576 & 0.800 & 0.941 & 0.932 \\
 & R20 & 0.507 & 0.510 & 0.542 & 0.762 & 0.881 & 0.876 \\
 & R21 & 0.500 & 0.500 & 0.500 & 0.562 & 0.934 & 0.931 \\
\addlinespace[2pt]
Patch-free, all readings & R8 & 0.732 & 0.743 & 0.888 & 0.885 & 0.918 & 0.924 \\
 & R20 & 0.551 & 0.642 & 0.741 & 0.790 & 0.839 & 0.832 \\
 & R21 & 0.500 & 0.500 & 0.625 & 0.628 & 0.660 & 0.654 \\
\addlinespace[2pt]
Learned timing & R8 & 0.526 & 0.563 & 0.574 & 0.798 & 0.934 & 0.926 \\
 & R20 & 0.533 & 0.523 & 0.546 & 0.753 & 0.871 & 0.861 \\
 & R21 & 0.495 & 0.528 & 0.630 & 0.809 & 0.927 & 0.926 \\
\addlinespace[2pt]
Learned timing + current & R8 & 0.844 & 0.861 & 0.898 & 0.899 & 0.931 & 0.927 \\
 & R20 & 0.789 & 0.796 & 0.795 & 0.826 & 0.877 & 0.882 \\
 & R21 & 0.844 & 0.877 & 0.883 & 0.897 & 0.921 & 0.924 \\
\addlinespace[2pt]
Full & R8 & 0.811 & 0.857 & 0.873 & 0.890 & 0.930 & 0.931 \\
 & R20 & 0.774 & 0.810 & 0.782 & 0.809 & 0.877 & 0.887 \\
 & R21 & 0.833 & 0.876 & 0.871 & 0.884 & 0.918 & 0.915 \\
\addlinespace[2pt]
Full + peak slip & R8 & 0.800 & 0.827 & 0.885 & 0.871 & 0.931 & 0.927 \\
 & R20 & 0.749 & 0.813 & 0.771 & 0.808 & 0.882 & 0.885 \\
 & R21 & 0.824 & 0.860 & 0.880 & 0.881 & 0.901 & 0.915 \\
\addlinespace[2pt]
Identified & R8 & 0.628 & 0.724 & 0.896 & 0.925 & 0.937 & 0.930 \\
 & R20 & 0.757 & 0.792 & 0.812 & 0.844 & 0.846 & 0.858 \\
 & R21 & 0.808 & 0.904 & 0.917 & 0.927 & 0.909 & 0.909 \\
\addlinespace[2pt]
Telemetry, no start & R8 & \multicolumn{6}{c}{0.528} \\
 & R20 & \multicolumn{6}{c}{0.485} \\
 & R21 & \multicolumn{6}{c}{0.534} \\
Telemetry + start & R8 & -- & -- & -- & 0.908 & 0.930 & -- \\
 & R20 & -- & -- & -- & 0.825 & 0.873 & -- \\
 & R21 & -- & -- & -- & 0.905 & 0.922 & -- \\
\bottomrule\end{tabular}\end{table}

\begin{table}[H]\centering\footnotesize\setlength{\tabcolsep}{4pt}
\caption{Differences in the ranking of conditions, all conditions, with 95\% intervals over robots and patches.}\label{tab:sint}
\begin{tabular}{lrrr}\toprule
Comparison & R8 & R20 & R21 \\ \midrule
Full, step $-$ 0.2 & $+0.222$ [$+0.175$, $+0.272$] & $+0.249$ [$+0.210$, $+0.289$] & $+0.212$ [$+0.162$, $+0.268$] \\
Full, step $-$ 0.5 & $+0.201$ [$+0.150$, $+0.250$] & $+0.209$ [$+0.165$, $+0.249$] & $+0.188$ [$+0.143$, $+0.236$] \\
Full, step $-$ 1.0 & $+0.143$ [$+0.094$, $+0.189$] & $+0.183$ [$+0.139$, $+0.231$] & $+0.156$ [$+0.112$, $+0.195$] \\
Full, step $-$ 2.0 & $+0.095$ [$+0.062$, $+0.126$] & $+0.100$ [$+0.071$, $+0.127$] & $+0.067$ [$+0.040$, $+0.092$] \\
Timing alone, step $-$ 2.0 & $+0.108$ [$+0.069$, $+0.147$] & $+0.151$ [$+0.113$, $+0.186$] & $+0.125$ [$+0.085$, $+0.166$] \\
Step 1.0 $-$ step 0.5, full & $-0.001$ [$-0.008$, $+0.006$] & $-0.012$ [$-0.025$, $-0.000$] & $-0.013$ [$-0.026$, $-0.003$] \\
Full $-$ timing alone, step & $+0.002$ [$-0.018$, $+0.019$] & $+0.007$ [$-0.016$, $+0.027$] & $-0.002$ [$-0.022$, $+0.016$] \\
Learned timing: with $-$ without current, step & $+0.010$ [$-0.002$, $+0.022$] & $+0.015$ [$-0.000$, $+0.031$] & $+0.000$ [$-0.016$, $+0.016$] \\
Learned timing: with $-$ without current, 0.2 & $+0.143$ [$+0.102$, $+0.186$] & $+0.153$ [$+0.106$, $+0.198$] & $+0.180$ [$+0.140$, $+0.216$] \\
Full + peak slip $-$ full, step & $-0.001$ [$-0.007$, $+0.007$] & $-0.002$ [$-0.008$, $+0.003$] & $-0.008$ [$-0.022$, $+0.002$] \\
With healthy reference $-$ without, step & $-0.002$ [$-0.008$, $+0.005$] & $+0.000$ [$-0.007$, $+0.007$] & $+0.006$ [$-0.000$, $+0.015$] \\
Full $-$ identified, step & $-0.001$ [$-0.020$, $+0.015$] & $+0.010$ [$-0.013$, $+0.028$] & $+0.007$ [$-0.015$, $+0.032$] \\
Full, step $-$ telemetry & $+0.318$ [$+0.266$, $+0.363$] & $+0.242$ [$+0.201$, $+0.279$] & $+0.291$ [$+0.250$, $+0.327$] \\
Telemetry + step $-$ full, step & $+0.005$ [$-0.006$, $+0.017$] & $+0.001$ [$-0.016$, $+0.012$] & $+0.002$ [$-0.009$, $+0.013$] \\
Telemetry: step $-$ 2.0 & $+0.074$ [$+0.035$, $+0.112$] & $+0.076$ [$+0.048$, $+0.107$] & $+0.060$ [$+0.030$, $+0.092$] \\
\bottomrule\end{tabular}\end{table}

\begin{table}[H]\centering\footnotesize\setlength{\tabcolsep}{4pt}
\caption{Differences in the ranking of conditions, ceiling faults, with 95\% intervals over robots and patches.}\label{tab:sintceiling}
\begin{tabular}{lrrr}\toprule
Comparison & R8 & R20 & R21 \\ \midrule
Full, step $-$ 0.2 & $+0.402$ [$+0.323$, $+0.483$] & $+0.359$ [$+0.280$, $+0.436$] & $+0.406$ [$+0.323$, $+0.483$] \\
Full, step $-$ 0.5 & $+0.369$ [$+0.263$, $+0.467$] & $+0.346$ [$+0.271$, $+0.414$] & $+0.421$ [$+0.332$, $+0.507$] \\
Full, step $-$ 1.0 & $+0.282$ [$+0.175$, $+0.391$] & $+0.296$ [$+0.205$, $+0.380$] & $+0.341$ [$+0.227$, $+0.444$] \\
Full, step $-$ 2.0 & $+0.189$ [$+0.105$, $+0.276$] & $+0.141$ [$+0.078$, $+0.211$] & $+0.126$ [$+0.061$, $+0.199$] \\
Timing alone, step $-$ 2.0 & $+0.144$ [$+0.080$, $+0.210$] & $+0.153$ [$+0.092$, $+0.221$] & $+0.129$ [$+0.063$, $+0.206$] \\
Step 1.0 $-$ step 0.5, full & $-0.002$ [$-0.019$, $+0.011$] & $-0.029$ [$-0.085$, $+0.003$] & $-0.023$ [$-0.062$, $+0.010$] \\
Full $-$ timing alone, step & $-0.017$ [$-0.049$, $-0.002$] & $-0.010$ [$-0.046$, $+0.011$] & $-0.010$ [$-0.046$, $+0.022$] \\
Learned timing: with $-$ without current, step & $+0.000$ [$-0.010$, $+0.016$] & $+0.004$ [$-0.013$, $+0.023$] & $-0.023$ [$-0.060$, $+0.001$] \\
Learned timing: with $-$ without current, 0.2 & $-0.021$ [$-0.072$, $+0.023$] & $-0.020$ [$-0.061$, $+0.031$] & $-0.002$ [$-0.044$, $+0.041$] \\
Full + peak slip $-$ full, step & $+0.005$ [$-0.005$, $+0.025$] & $-0.002$ [$-0.012$, $+0.008$] & $-0.008$ [$-0.025$, $+0.006$] \\
With healthy reference $-$ without, step & $+0.004$ [$-0.006$, $+0.020$] & $-0.000$ [$-0.010$, $+0.014$] & $-0.001$ [$-0.013$, $+0.013$] \\
Full $-$ identified, step & $-0.016$ [$-0.048$, $-0.001$] & $+0.009$ [$-0.033$, $+0.045$] & $+0.015$ [$-0.034$, $+0.066$] \\
Full, step $-$ telemetry & $+0.117$ [$+0.067$, $+0.179$] & $+0.173$ [$+0.060$, $+0.297$] & $+0.045$ [$-0.000$, $+0.107$] \\
Telemetry + step $-$ full, step & $+0.010$ [$+0.001$, $+0.024$] & $+0.004$ [$-0.033$, $+0.036$] & $+0.002$ [$-0.022$, $+0.025$] \\
Telemetry: step $-$ 2.0 & $+0.024$ [$+0.005$, $+0.046$] & $+0.050$ [$+0.004$, $+0.105$] & $+0.020$ [$-0.007$, $+0.051$] \\
\bottomrule\end{tabular}\end{table}

\section{Further comparisons of starts and predictors}
These paragraphs give the numbers behind Section~6.3 of the article for all three sets.

\textbf{Fault families.} For ceiling faults the step led the 2.0~m/s$^2$ ramp by $+0.189$ ($+0.105$ to $+0.276$), $+0.141$ ($+0.078$ to $+0.211$) and $+0.126$ ($+0.061$ to $+0.199$) (R8, R20, R21).

\textbf{A harder step.} The step to 1.0~m/s scored $-0.001$ ($-0.008$ to $+0.006$), $-0.012$ ($-0.025$ to $0.000$) and $-0.013$ ($-0.026$ to $-0.003$) relative to the step to 0.5~m/s. In the eleven earlier tests that included both, the 95\% interval of the difference stayed within $\pm0.04$. The small faults of R21 (5--20\%) were not resolved by any start: the step led the 0.2~m/s$^2$ ramp by $+0.054$ ($-0.033$ to $+0.134$).

\textbf{Timing alone.} The difference in ranking, full minus timing alone, was $+0.002$ ($-0.018$ to $+0.019$), $+0.007$ ($-0.016$ to $+0.027$) and $-0.002$ ($-0.022$ to $+0.016$).

\textbf{Current matters when the start is gentle.} Adding current to time raised the ranking at 0.2~m/s$^2$ by $+0.143$ ($+0.102$ to $+0.186$), $+0.153$ ($+0.106$ to $+0.198$) and $+0.180$ ($+0.140$ to $+0.216$) in R8, R20 and R21. It helped with faults that raise the current: for torque-per-amp faults the increase in R21 was $+0.349$ ($+0.264$ to $+0.422$), for ceiling faults $-0.002$ ($-0.044$ to $+0.041$). After a step, current added little (R21: $0.000$ ($-0.016$ to $+0.016$)).

\textbf{Explicit identification does the same job.} After the step, the difference between the full model and the identified-physics predictor was $+0.007$ ($-0.015$ to $+0.032$) in R21. Identification showed the same loss at gentle starts, with a ranking of 0.511 on ceiling faults at 0.2~m/s$^2$. The limit lies in the signal and not in the learner.

\textbf{Telemetry is a complement.} What a driver and battery system report at rest covers ceiling faults well (0.891 in R21, 0.730 in R20). Against it, the step's advantage on ceiling faults was $+0.045$ ($0.000$ to $+0.107$) in R21 and $+0.173$ ($+0.060$ to $+0.297$) in R20. Over all conditions the step led telemetry by $+0.291$ ($+0.250$ to $+0.327$) in R21, because telemetry does not see grip, payload or torque per amp. Where telemetry exists, a 2.0~m/s$^2$ ramp still loses $+0.060$ ($+0.030$ to $+0.092$) against the step.

\textbf{Windows.} With windows of 1.5~s and 5~s the step's lead over the 2.0~m/s$^2$ ramp in R21 was $+0.070$ ($+0.039$ to $+0.098$) and $+0.067$ ($+0.036$ to $+0.095$). The result does not come from the length of the recording.

\textbf{Time at the limit.} Weak-side robots followed the same course up to 0.5~s, from 0.473 (0.435 to 0.512) without contact with the limit to 0.795 (0.741 to 0.854) at 0.2--0.5~s. Beyond that few cases remain and the interval is wide.

\textbf{Reached-limit flag.} A flag that marks a start as limit-reaching from current and lagging wheel speed was tuned on development robots. It found 57\% and 60\% of the starts that had reached a limit in R20 and R21, with false alarms in 4\% and 3\% of the others. After a step, falling back on specifications whenever the flag was off traded fewer false-go decisions for more false stops in R20 and improved neither rate in R21, so we offer the flag as a warning and not as a decision rule.

\section{Terrain order, decisions and choices in all tests}
\textbf{Terrain order hardly changes.} Specifications and terrain already order the patches of one robot well (0.944 in R21), and the start changed this by $+0.0152$ ($+0.0033$ to $+0.0299$), $+0.0062$ ($-0.0044$ to $+0.0213$) and $+0.0085$ ($-0.0054$ to $+0.0268$) (R8, R20, R21).

\textbf{Go/no-go decisions.} Each predictor received one threshold, set on calibration robots for a false-stop rate of 0.20, and was then applied unchanged to the test robots (Tables~\ref{tab:suses} and~\ref{tab:sdec}). Over all conditions the full model after a step improved on specifications in one of the two error rates in each set, though not in the same one. False-go decisions changed by $+0.001$ ($-0.015$ to $+0.017$), $-0.010$ ($-0.035$ to $+0.014$) and $-0.026$ ($-0.052$ to $-0.005$), and false stops by $-0.067$ ($-0.111$ to $-0.031$), $-0.030$ ($-0.056$ to $-0.007$) and $-0.014$ ($-0.055$ to $+0.028$) (R8, R20, R21). The Brier score improved in R8 ($-0.023$ ($-0.037$ to $-0.011$)) and R21 ($-0.019$ ($-0.035$ to $-0.004$)) and was unresolved in R20 ($-0.010$ ($-0.022$ to $+0.004$)).

The start also shifts the balance for healthy robots. It removed needless stops in every set ($-0.207$ ($-0.286$ to $-0.135$), $-0.102$ ($-0.149$ to $-0.061$) and $-0.064$ ($-0.118$ to $-0.015$)) at the price of more false-go decisions ($+0.061$ ($+0.027$ to $+0.104$), $+0.048$ ($+0.020$ to $+0.083$) and $+0.027$ ($-0.004$ to $+0.062$), the last unresolved). A robot that learns it is strong becomes bolder. Between the step and the 2.0~m/s$^2$ ramp, false-go decisions differed in R8 only ($-0.018$ ($-0.028$ to $-0.009$)). These averages cover all terrain, and most robot--patch pairs do not depend on condition. The value of the reading lies in the pairs that do.

\textbf{Choices.} When the best-scored of three random patches is taken, faulted robots failed 32.4 times per 100 choices with the start against 33.6 with specifications in R8 (difference $-1.21$ ($-2.41$ to $-0.29$)), and 19.4 against 20.4 in R21 ($-1.00$ ($-3.02$ to $+0.28$)). Perfect knowledge would give 28.5 and 15.9. The best patch is usually the same for a healthy and a faulted robot.
\begin{table}[H]\centering\footnotesize\setlength{\tabcolsep}{4pt}
\caption{The other uses of the score in all three tests, stepped start unless stated. Terrain ranking is the AUROC over patches within one robot and condition. Error rates in per cent; thresholds were fixed on calibration robots for a false-stop rate of 20\%. Failures per 100 choices are for the best-scored of three random patches, faulted robots.}\label{tab:suses}
\begin{tabular}{lrrrrrrr}\toprule
& Terrain & \multicolumn{2}{c}{Healthy} & \multicolumn{2}{c}{Faulted} & Brier & Failures \\ Predictor & ranking & false go & false stop & false go & false stop & (all) & per 100 \\ \midrule
\multicolumn{8}{@{}l}{\emph{Constant limit (R8)}} \\
Specifications & 0.934 & 5.5 & 37.5 & 8.5 & 25.8 & 0.117 & 33.6 \\
Patch-free & 0.934 & 7.8 & 26.1 & 8.3 & 24.0 & 0.108 & 33.6 \\
Learned timing & 0.943 & 11.1 & 20.3 & 8.2 & 22.9 & 0.101 & 32.9 \\
Full & 0.949 & 11.6 & 16.8 & 8.1 & 21.1 & 0.095 & 32.4 \\
\addlinespace[2pt]
\multicolumn{8}{@{}l}{\emph{Physical motor (R20)}} \\
Specifications & 0.934 & 10.2 & 24.8 & 14.1 & 19.1 & 0.119 & 32.4 \\
Patch-free & 0.934 & 12.2 & 19.6 & 12.4 & 19.2 & 0.110 & 32.4 \\
Learned timing & 0.939 & 13.1 & 17.7 & 11.9 & 17.7 & 0.106 & 31.8 \\
Full & 0.940 & 15.1 & 14.6 & 12.6 & 16.9 & 0.109 & 32.0 \\
\addlinespace[2pt]
\multicolumn{8}{@{}l}{\emph{Datasheet error (R21)}} \\
Specifications & 0.944 & 12.3 & 19.0 & 14.4 & 15.7 & 0.113 & 20.4 \\
Patch-free & 0.944 & 17.7 & 11.5 & 15.8 & 12.2 & 0.106 & 20.4 \\
Learned timing & 0.953 & 15.8 & 11.2 & 12.8 & 12.3 & 0.093 & 19.5 \\
Full & 0.953 & 15.1 & 12.6 & 11.5 & 14.6 & 0.094 & 19.4 \\
Full, 2.0 ramp & 0.947 & 12.4 & 15.9 & 11.4 & 15.2 & 0.101 & 19.8 \\
Full, 0.2 ramp & 0.951 & 13.9 & 15.1 & 14.6 & 13.4 & 0.105 & 19.8 \\
Telemetry + step & 0.953 & 16.7 & 10.0 & 13.0 & 11.6 & 0.092 & 19.5 \\
\addlinespace[2pt]
\bottomrule\end{tabular}\end{table}

\begin{table}[H]\centering\footnotesize\setlength{\tabcolsep}{4pt}
\caption{Full model after a step minus specifications, with 95\% intervals over robots and patches. Rates in percentage points.}\label{tab:sdec}
\begin{tabular}{lrrr}\toprule
Measure & R8 & R20 & R21 \\ \midrule
All, false go & $+0.1$ [$-1.5$, $+1.7$] & $-1.0$ [$-3.5$, $+1.4$] & $-2.6$ [$-5.2$, $-0.5$] \\
All, false stop & $-6.7$ [$-11.1$, $-3.1$] & $-3.0$ [$-5.6$, $-0.7$] & $-1.4$ [$-5.5$, $+2.8$] \\
Healthy, false go & $+6.1$ [$+2.7$, $+10.4$] & $+4.8$ [$+2.0$, $+8.3$] & $+2.7$ [$-0.4$, $+6.2$] \\
Healthy, false stop & $-20.7$ [$-28.6$, $-13.5$] & $-10.2$ [$-14.9$, $-6.1$] & $-6.4$ [$-11.8$, $-1.5$] \\
Faulted, false go & $-0.4$ [$-2.1$, $+1.0$] & $-1.5$ [$-4.1$, $+1.0$] & $-2.9$ [$-5.5$, $-0.8$] \\
Faulted, false stop & $-4.7$ [$-8.7$, $-1.5$] & $-2.2$ [$-4.7$, $-0.0$] & $-1.1$ [$-5.1$, $+3.1$] \\
All, false go, step $-$ 2.0 ramp & $-1.8$ [$-2.8$, $-0.9$] & $-0.0$ [$-1.4$, $+1.5$] & $+0.3$ [$-0.8$, $+1.4$] \\
Brier score ($\times100$) & $-2.26$ [$-3.70$, $-1.10$] & $-1.00$ [$-2.22$, $+0.36$] & $-1.86$ [$-3.50$, $-0.35$] \\
Terrain ranking ($\times100$) & $+1.52$ [$+0.33$, $+2.99$] & $+0.62$ [$-0.44$, $+2.13$] & $+0.85$ [$-0.54$, $+2.68$] \\
Failures per 100 choices, faulted & $-1.21$ [$-2.41$, $-0.29$] & $-0.34$ [$-1.43$, $+0.75$] & $-1.00$ [$-3.02$, $+0.28$] \\
\bottomrule\end{tabular}\end{table}

\section{Logged limits}
A wheel counts as at its limit when its 25~ms mean torque is at least 95\% of the limit then in force. Table~\ref{tab:sbind} gives the values behind Fig.~4 of the article. For weak-all robots whose limit was never reached, the largest speed difference from the healthy start had a median of 0.015~m/s over the starts, which is contact noise.
\begin{table}[H]\centering\footnotesize\setlength{\tabcolsep}{4pt}
\caption{Ranking of healthy over weakened robots by the time the affected wheels were at their limit in the first 3~s. Starts: robot--start pairs; cases: robot--patch--start cases in which the two conditions differ.}\label{tab:sbind}
\begin{tabular}{llrrrrr}\toprule
Condition & Time (s) & Starts & Cases & Timing alone & Full & Median speed gap (m/s) \\ \midrule
Weak all & never & 233 & 974 & 0.485 [0.451, 0.522] & 0.527 [0.480, 0.572] & 0.015 \\
 & $<$0.05 & 57 & 305 & 0.667 [0.618, 0.718] & 0.625 [0.550, 0.697] & 0.025 \\
 & 0.05--0.2 & 60 & 479 & 0.811 [0.741, 0.867] & 0.819 [0.749, 0.867] & 0.041 \\
 & 0.2--0.5 & 52 & 321 & 0.941 [0.894, 0.974] & 0.909 [0.844, 0.952] & 0.163 \\
 & $>$0.5 & 48 & 306 & 0.960 [0.922, 0.994] & 0.925 [0.887, 0.963] & 0.285 \\
Weak side & never & 154 & 581 & 0.473 [0.435, 0.512] & 0.517 [0.454, 0.575] & 0.013 \\
 & $<$0.05 & 59 & 274 & 0.556 [0.497, 0.619] & 0.494 [0.420, 0.569] & 0.018 \\
 & 0.05--0.2 & 131 & 730 & 0.775 [0.738, 0.813] & 0.779 [0.737, 0.821] & 0.031 \\
 & 0.2--0.5 & 79 & 437 & 0.795 [0.741, 0.854] & 0.824 [0.759, 0.883] & 0.056 \\
 & $>$0.5 & 27 & 133 & 0.733 [0.602, 0.893] & 0.763 [0.625, 0.872] & 0.117 \\
\bottomrule\end{tabular}\end{table}

\section{Per-condition results of the original scoring (R8)}
\begin{table}[H]\centering\footnotesize
\caption{Each condition against healthy, ranking of conditions by start in R8, original scoring, means of five seeds. ``Hard'' is the step to 1.0~m/s, ``Drive-off'' the step to 0.5~m/s; ``Cases'' counts robot--patch pairs whose outcome the condition changes.}\label{tab:sfaults}
\begin{tabular}{lrrrrr}
\toprule
Condition & 0.2 & 2.0 & Hard & Drive-off & Cases \\
\midrule
Payload & 0.898 & 0.947 & 0.966 & 0.977 & 219 \\
Gain all & 0.903 & 0.965 & 0.965 & 0.983 & 220 \\
Gain side & 0.892 & 0.950 & 0.957 & 0.967 & 207 \\
Gain wheel & 0.638 & 0.767 & 0.864 & 0.881 & 84 \\
Weak all & 0.441 & 0.751 & 0.960 & 0.978 & 218 \\
Weak side & 0.579 & 0.815 & 0.968 & 0.978 & 197 \\
Dead wheel & 0.606 & 0.922 & 0.923 & 0.933 & 171 \\
Dead axle & 0.829 & 0.978 & 0.989 & 0.994 & 280 \\
Halved friction & 0.470 & 0.868 & 0.921 & 0.917 & 209 \\
\bottomrule
\end{tabular}\end{table}

\section{Simpler and model-based baselines (original scoring)}
\begin{table}[H]\centering\footnotesize
\caption{Simpler baselines: ranking of conditions / pooled AUROC on the losses (L), unseen-fault (U) and cylinder-wheel (P) tests, computed after those tests.}\label{tab:sbase}
\begin{tabular}{lccc}
\toprule
Method & L & U & P \\
\midrule
Thresholds, fixed & .500/.726 & .500/.793 & .500/.783 \\
Thresholds, robot-scaled & .500/.780 & .500/.834 & .500/.833 \\
Specifications (learned) & .500/.932 & .500/.895 & .500/.912 \\
0.2~m/s$^2$ (learned) & .610/.943 & .588/.906 & .674/.933 \\
Physics, hard start, 0 fitted & .839/.695 & .820/.750 & .832/.746 \\
Physics, hard start, 8 fitted & .883/.792 & .856/.846 & .872/.849 \\
Identified, 0.2~m/s$^2$, 8 fitted & .581/.745 & .520/.815 & .598/.823 \\
Identified, hard start, 8 fitted & .885/.792 & .856/.847 & .876/.849 \\
Hard start (learned) & .879/.954 & .855/.921 & .916/.941 \\
\bottomrule
\end{tabular}\end{table}

\section{Adaptation of CAT}
The adaptation was built from the CAT paper, and its comparison was frozen before a new test set existed (30 robots, 60 patches, 10 conditions). It keeps the frozen RGB and depth encoders, CLIPSeg on ten terrain classes weighted by a capability vector from a vision--language model, four SPADE blocks, a pixel InfoNCE loss at $\tau=0.07$ and the optimiser settings. It differs from the original in these points: DINOv2 replaces the gated DINOv3; a prototype is predicted from robot information for unseen robots; a lane output serves our pass/fail labels; Qwen3-VL-8B writes the capability vector (6.06M trainable parameters). The images are simulator renders of mostly geometric terrain, which favours elevation-based input. The results in Table~\ref{tab:scat} therefore show that a start reading adds to an image-based pipeline; they do not measure the performance of CAT.
\begin{table}[H]\centering\footnotesize
\caption{Adaptation of CAT against the terrain-number model on its own test set: AUROC on healthy robots; ranking of conditions on all ten conditions.}\label{tab:scat}
\begin{tabular}{lrr}
\toprule
Method & AUROC & Ranking \\
\midrule
Capability vector only & 0.840 & 0.486 \\
CAT rebuild + specifications & 0.883 & 0.498 \\
CAT rebuild + specifications + hard start & 0.890 & 0.861 \\
Specifications + 2.5D & 0.921 & 0.500 \\
Specifications + 2.5D + mean colour & 0.926 & 0.499 \\
Specifications + 2.5D + hard start & 0.940 & 0.882 \\
\bottomrule
\end{tabular}\end{table}

\section{MuJoCo protocol}
The rules below were frozen before any test robot was run (\texttt{FROZEN\_MUJOCO.md}).
\begin{itemize}
\item \emph{Drive.} Per wheel, a PI speed loop acts on current (bandwidth 4~Hz on the reflected robot mass, anti-windup, 1~kHz, one update of delay). The current command is clipped at the driver's limit, followed by a 1~ms current lag and a supply limit $i\le(V-K_t\omega)/R$ with $V=24$~V. Torque is $K_ti$ less rolling and gear loss. A ceiling fault lowers the driver limit; a gain fault lowers $K_t$.
\item \emph{Engineering checks} on development robots: torque-limited acceleration within 0.5\% of theory; ramps 10\% below and above the smaller of torque and grip limit passed and failed as expected in 19 of 20 cases. The first speed loop (8~Hz, 200~Hz update) oscillated on unloaded wheels and was changed before any test robot was run.
\item \emph{Primary comparison.} Ranking of healthy over weak all, step minus 0.2~m/s$^2$ ramp, timing alone, MuJoCo starts against MuJoCo outcomes; replicated if the 95\% interval lies above zero.
\item \emph{Secondary.} The same with the full model fitted on Isaac data; torque-per-amp faults; agreement of outcomes; transfer of thresholds; half the time step on 5\% of crossings.
\end{itemize}
\textbf{Half the time step.} The frozen 5\% sample (240 crossings) fell on two patches only, because its stride matched the order of the patches. We therefore repeated the check with 20 random robot--condition pairs on each of the 40 patches: 799 of 800 outcomes were unchanged. In addition we ran both states of every robot--patch pair in which reduced torque limit or torque per amp had changed the MuJoCo outcome: all 182 outcomes, and with them all 110 fault effects, were unchanged. Time to speed changed by a factor of 0.978--1.038 over 80 starts.

\textbf{Cases that a fault decides.} Overall agreement is dominated by crossings that no fault changes. Among the 800 robot--patch pairs per fault, the outcome differed from that of the healthy robot in MuJoCo / Isaac / both in 50 / 56 / 47 pairs for weak all (13 robots), 60 / 62 / 54 for gain all, 43 / 43 / 34 for weak side, 51 / 56 / 44 for payload and 81 / 83 / 67 for worn tyres.

\textbf{Further results.} The engines agreed on 99.6\% of ramp and 97.2\% of step crossings. The current of a gentle ramp again revealed reduced torque per amp: the full model led time alone by $+0.454$ ($+0.346$ to $+0.597$) at 0.2~m/s$^2$. The transferred full model after a step led that after the gentle ramp by $+0.272$ ($+0.173$ to $+0.376$). Decisions carried over with a shift. With thresholds set on Isaac calibration robots, the full model after a step had a false-go rate of 0.029 in MuJoCo, against 0.120 for specifications and 0.130 after the gentle ramp. Its false-stop rate rose to 0.177, against 0.098 on the same robots in Isaac, so a threshold should be checked again on the target platform.

\textbf{What the engines share.} Robot and fault descriptions, including the hidden resisting torque, the terrain numbers given to the transferred predictors, the summary of a start into features, and rigid Coulomb contact.
\begin{table}[H]\centering\footnotesize\setlength{\tabcolsep}{4pt}
\caption{Ranking of conditions in the two engines, same robots and patches. Each engine's starts are scored against its own outcomes. The first row is the frozen primary comparison.}\label{tab:smj}
\begin{tabular}{llrr}\toprule
Conditions & Comparison & MuJoCo & Isaac \\ \midrule
Healthy, weak all & Timing alone, step $-$ 0.2 & $+0.511$ [$+0.400$, $+0.613$] & $+0.377$ [$+0.233$, $+0.482$] \\
 & Full, step $-$ 0.2 & $+0.476$ [$+0.386$, $+0.540$] & $+0.380$ [$+0.197$, $+0.544$] \\
 & Full, step $-$ 2.0 & $+0.202$ [$+0.040$, $+0.387$] & $+0.061$ [$-0.040$, $+0.177$] \\
 & 0.2: full $-$ timing alone & $+0.039$ [$-0.044$, $+0.143$] & $+0.005$ [$-0.186$, $+0.169$] \\
Healthy, gain all & Timing alone, step $-$ 0.2 & $+0.451$ [$+0.335$, $+0.594$] & $+0.383$ [$+0.306$, $+0.463$] \\
 & Full, step $-$ 0.2 & $+0.001$ [$-0.015$, $+0.016$] & $+0.014$ [$-0.005$, $+0.062$] \\
 & Full, step $-$ 2.0 & $+0.039$ [$+0.000$, $+0.128$] & $+0.030$ [$+0.003$, $+0.079$] \\
 & 0.2: full $-$ timing alone & $+0.454$ [$+0.346$, $+0.597$] & $+0.377$ [$+0.297$, $+0.455$] \\
All six conditions & Timing alone, step $-$ 0.2 & $+0.437$ [$+0.352$, $+0.515$] & $+0.408$ [$+0.329$, $+0.475$] \\
 & Full, step $-$ 0.2 & $+0.272$ [$+0.173$, $+0.376$] & $+0.281$ [$+0.175$, $+0.394$] \\
 & Full, step $-$ 2.0 & $+0.214$ [$+0.110$, $+0.320$] & $+0.135$ [$+0.062$, $+0.227$] \\
 & 0.2: full $-$ timing alone & $+0.154$ [$+0.049$, $+0.244$] & $+0.120$ [$+0.022$, $+0.221$] \\
\bottomrule\end{tabular}\end{table}

\section{Slower speed sensors}
Controllers of field robots report wheel or body speed at rates from 100~Hz down to a few hertz; a Husky A200, for example, gives wheel data at 6.5~Hz~(LaRocque et al., IROS 2024). We averaged the noisy speed of the recorded starts over each reporting interval, reported it at the lower rate with a random phase and interpolated the crossing of 0.45~m/s between reports (Table~\ref{tab:srate}). The step kept its lead at every rate in every set.
\begin{table}[H]\centering\footnotesize\setlength{\tabcolsep}{4pt}
\caption{Timing-alone ranking of all conditions when the body speed is averaged over each reporting interval and reported at a lower rate.}\label{tab:srate}
\begin{tabular}{llrrrrr}\toprule
Set & Start & 100~Hz & 50~Hz & 20~Hz & 10~Hz & 6.5~Hz \\ \midrule
R8 & Step & 0.884 & 0.883 & 0.881 & 0.853 & 0.816 \\
 & 2.0 & 0.801 & 0.774 & 0.742 & 0.705 & 0.670 \\
 & 0.2 & 0.546 & 0.539 & 0.519 & 0.517 & 0.522 \\
 & Step $-$ 0.2 & $+0.338$ & $+0.344$ & $+0.362$ & $+0.336$ & $+0.294$ \\ \addlinespace[2pt]
R20 & Step & 0.895 & 0.893 & 0.887 & 0.863 & 0.828 \\
 & 2.0 & 0.789 & 0.757 & 0.722 & 0.692 & 0.663 \\
 & 0.2 & 0.561 & 0.541 & 0.506 & 0.506 & 0.520 \\
 & Step $-$ 0.2 & $+0.333$ & $+0.352$ & $+0.381$ & $+0.357$ & $+0.308$ \\ \addlinespace[2pt]
R21 & Step & 0.899 & 0.896 & 0.889 & 0.862 & 0.828 \\
 & 2.0 & 0.809 & 0.776 & 0.751 & 0.706 & 0.659 \\
 & 0.2 & 0.531 & 0.534 & 0.546 & 0.550 & 0.550 \\
 & Step $-$ 0.2 & $+0.368$ & $+0.362$ & $+0.343$ & $+0.312$ & $+0.278$ \\ \addlinespace[2pt]
\bottomrule\end{tabular}\end{table}

\section{First test of the start rule: scaling}
The full text is \texttt{FROZEN\_RULE.md}. Sixty new robots (ids 4300--4359) with the motors and hidden datasheet errors of R21 made ramps of 0.3, 0.7, 1.5 and 3.0~m/s$^2$ to 0.5~m/s, healthy and with three faults. For each robot, fault and start, $a^\ast$ follows from the published peak drive force per weight, nominal losses of 0.109 times the rated drive force per weight, and the share $k$ of drive force left, which is the size of the loss asked about. Accelerations are capped by the floor's grip (0.6). A start is scored by the probability, over $10\times10$ pairs of noise draws, that the weakened robot is slower, ties counted half. This is the chance of ordering one weakened and one healthy start correctly; it is not a detection rate at a fixed false-alarm rate, which the second test measures.
\begin{itemize}
\item \emph{Decisions.} P1, the mean above $a^\ast$ lies above 0.95: shown. P2, the mean below $a^\ast/2$ lies below 0.60: not shown, the upper end of the interval was 0.603. P3, $a/a^\ast$ predicts recognition (probability above 0.9) better than $a$: shown. All three had been predicted to be shown.
\item \emph{Size of the slowdown.} Above $a^\ast$, the weakened start took a median 1.81 times as long as the healthy one; Eq.~(4) of the article with the grip cap predicts 1.53.
\item \emph{Coverage.} The 78 starts above $a^\ast$ come from 31 of the 60 robots, because the fastest ramp was 3~m/s$^2$. With equal weight per robot the mean is 0.972 (0.939 to 0.994). P1 and P2 use 4000 resamples and P3 used 1000; with 4000 its interval is 0.054 to 0.150.
\item \emph{Peak force only (exploratory).} Scaling by peak drive force without the loss term predicts recognition almost as well (AUROC 0.777 against 0.787), so most of the ordering comes from peak force per weight. The loss term places the limit: above the full rule's critical value lie 78 starts, 73 of them recognised with probability above 0.9; above $gk\lambda_\text{pk}$ lie only 8.
\item \emph{Small losses.} For losses of 5--20\% the critical acceleration is close to that of the healthy robot, and few starts reach it (Table~\ref{tab:srule}).
\item \emph{Code fault.} The evaluation script stopped at its last print statement, after all results had been computed. It was run again unchanged with a print-safe rounding function; no number depends on this.
\end{itemize}
\begin{table}[H]\centering\footnotesize\setlength{\tabcolsep}{4pt}
\caption{Start rule on 60 new robots: probability that the weakened robot takes longer to reach speed than the healthy one, by the acceleration of the start over the critical value. 95\% intervals over robots; number of starts in parentheses.}\label{tab:srule}
\begin{tabular}{lrrr}\toprule
Fault & Below $0.5\,a^\ast$ & $0.5$--$1\,a^\ast$ & Above $a^\ast$ \\ \midrule
Large faults, pooled & 0.541 [0.478, 0.603] (285) & 0.683 [0.627, 0.739] (117) & 0.980 [0.958, 0.997] (78) \\
Reduced torque limit & 0.540 [0.470, 0.609] (142) & 0.678 [0.610, 0.742] (58) & 0.977 [0.936, 1.000] (40) \\
Reduced torque per amp & 0.541 [0.467, 0.615] (143) & 0.688 [0.623, 0.753] (59) & 0.983 [0.959, 1.000] (38) \\
Small loss (5--20\%) & 0.477 [0.422, 0.534] (169) & 0.563 [0.506, 0.621] (60) & 0.822 [0.644, 0.955] (11) \\
\bottomrule\end{tabular}\end{table}

\section{Second test of the start rule: a chosen loss}
The full text is \texttt{ras4/FROZEN\_RULE2.md}. It was written after an outside review had pointed out that the first test orders pairs of starts and does not give the error rates of a decision.
\begin{itemize}
\item \emph{Start.} One ramp per robot to 0.5~m/s at $1.5\,a^\ast(0.5)$, at least 0.2~m/s$^2$ and at most $0.9\times0.6\,g$; the set-point is updated at 120~Hz.
\item \emph{Decision.} The reading is the time to 0.45~m/s from the noisy body speed. It is divided by the expected time: 0.45~m/s over the commanded acceleration, or over what datasheet and floor allow if that is less, plus half a reporting interval (\emph{datasheet only}); or the median of ten noisy readings of one earlier healthy start (\emph{stored healthy start}). An alarm is raised above a threshold, the 95th percentile over healthy later days of the testable development robots.
\item \emph{Testable robots.} $a^\ast(0.5)\le0.6\,g$, decided from the datasheet: 166 of 240. For all robots, a miss counts as a miss.
\item \emph{Robots and days.} 180 development robots (the 60 of the first test and 120 more) and 240 test robots with the motor curve, sag, heating and datasheet errors of R21. Each has one healthy start as commissioned, three on later days and six faults, one in each sixth of the range 0.20--0.95 of drive force left, half as lower torque limit and half as lower torque per amp. Later days and faults carry 0--10\% extra mass and losses scaled by 0.8--1.3.
\item \emph{Predictions}, all for the rule with the datasheet only. P1, detection of losses of half or more on testable robots with a lower bound above 90\%: shown (97\% (95\% to 98\%)). P2, false alarms on healthy later days with an upper bound below 10\%: not shown, the upper end was 10.3\%. P3 and P4, more losses found over all robots than by the same 3.8~m/s$^2$ for all and than by an ordinary step: both shown. P5, detection in MuJoCo with a lower bound above 85\%, and P3 there: shown. All five had been predicted to be shown.
\item \emph{Equal false alarms (exploratory).} The locked thresholds gave the rule more false alarms on the test robots (6.9\%) than the step (3.9\%) or the fixed start (3.4\%). With every threshold reset to 5\% on the test robots, the rule found 96\% (93\% to 98\%), 6 points (4 to 11) more than the step and 21 points (15 to 28) more than the fixed start. Without any threshold, the AUROC of healthy against lossy starts was 0.993 for the rule, 0.979 for the step and 0.941 for the fixed start.
\item \emph{Peak force only.} Leaving out the loss term lowered detection from 96.5\% to 94.7\% on testable robots and by 4 points (3 to 6) over all robots.
\item \emph{Aiming at a smaller loss.} A start set for a loss of 30\% ($1.5\,a^\ast(0.7)$) can be harder than a healthy robot can follow, since Section~3.3 of the article assures this only for $k\le2/3$; the cap from the floor's grip lowers it for some robots. The expected time is then less certain, and from the datasheet it found fewer losses of every size.
\item \emph{Grip as a limit.} On robots that the datasheet marks as not testable, 33\% of the losses of half or more were found, against 97\% on the others.
\end{itemize}
\begin{table}[H]\centering\footnotesize\setlength{\tabcolsep}{4pt}
\caption{Chosen-loss test, share of starts with an alarm (\%). Main engine: 240 new robots, 166 of them testable. 95\% intervals over robots. Thresholds were set for 5\% false alarms on development robots.}\label{tab:schosen}
\begin{tabular}{lrrrrr}\toprule
Start & \multicolumn{2}{c}{Loss of half or more} & 30--50\% lost & 15--30\% lost & Healthy \\ & testable & all robots & testable & testable & testable \\ \midrule
\multicolumn{6}{@{}l}{\emph{Datasheet only}} \\
Rule, loss of half & 97 [95, 98] & 76 [71, 81] & 55 [49, 62] & 23 [17, 30] & 7 [4, 10] \\
Rule, loss of 30\% & 87 [83, 91] & 64 [58, 69] & 41 [33, 48] & 17 [12, 22] & 5 [2, 8] \\
Rule, peak force only & 95 [92, 97] & 72 [67, 77] & 50 [43, 57] & 20 [14, 26] & 6 [3, 9] \\
3.8~m/s$^2$ for all & 72 [66, 77] & 50 [45, 56] & 28 [21, 34] & 9 [5, 14] & 3 [1, 6] \\
Ordinary step & 88 [85, 92] & 65 [59, 70] & 38 [31, 45] & 16 [11, 22] & 4 [2, 7] \\
0.2~m/s$^2$ for all & 6 [5, 7] & 6 [5, 7] & 5 [4, 6] & 4 [4, 5] & 5 [4, 5] \\
\addlinespace[2pt]
\multicolumn{6}{@{}l}{\emph{Stored healthy start}} \\
Rule, loss of half & 100 [99, 100] & 85 [81, 89] & 84 [80, 88] & 44 [38, 51] & 6 [4, 9] \\
Rule, loss of 30\% & 99 [98, 100] & 84 [79, 88] & 90 [86, 94] & 63 [57, 70] & 6 [4, 7] \\
Rule, peak force only & 99 [99, 100] & 84 [80, 88] & 90 [86, 94] & 53 [46, 60] & 4 [3, 5] \\
3.8~m/s$^2$ for all & 95 [92, 97] & 71 [66, 76] & 65 [58, 71] & 43 [36, 51] & 5 [3, 6] \\
Ordinary step & 100 [99, 100] & 91 [88, 94] & 94 [91, 97] & 67 [61, 73] & 4 [3, 6] \\
0.2~m/s$^2$ for all & 6 [5, 8] & 6 [5, 7] & 4 [3, 5] & 5 [4, 7] & 5 [4, 6] \\
\addlinespace[2pt]
\bottomrule\end{tabular}\end{table}

\begin{table}[H]\centering\footnotesize\setlength{\tabcolsep}{4pt}
\caption{Chosen-loss test, share of starts with an alarm (\%). MuJoCo, four- and six-wheel robots, own thresholds: 160 new robots, 113 of them testable. 95\% intervals over robots. Thresholds were set for 5\% false alarms on development robots.}\label{tab:schosenmj}
\begin{tabular}{lrrrrr}\toprule
Start & \multicolumn{2}{c}{Loss of half or more} & 30--50\% lost & 15--30\% lost & Healthy \\ & testable & all robots & testable & testable & testable \\ \midrule
\multicolumn{6}{@{}l}{\emph{Datasheet only}} \\
Rule, loss of half & 96 [93, 98] & 81 [76, 86] & 52 [45, 60] & 16 [11, 22] & 3 [1, 5] \\
3.8~m/s$^2$ for all & 77 [71, 83] & 55 [49, 62] & 36 [28, 44] & 16 [10, 22] & 6 [2, 10] \\
Ordinary step & 95 [92, 98] & 72 [66, 78] & 53 [45, 61] & 20 [13, 27] & 5 [2, 8] \\
0.2~m/s$^2$ for all & 6 [4, 7] & 5 [4, 6] & 6 [5, 7] & 6 [5, 7] & 5 [4, 6] \\
\addlinespace[2pt]
\multicolumn{6}{@{}l}{\emph{Stored healthy start}} \\
Rule, loss of half & 98 [96, 100] & 77 [71, 83] & 77 [70, 83] & 37 [29, 46] & 4 [3, 6] \\
3.8~m/s$^2$ for all & 94 [91, 97] & 70 [64, 77] & 63 [55, 71] & 41 [32, 49] & 5 [3, 7] \\
Ordinary step & 100 [99, 100] & 84 [79, 88] & 89 [85, 93] & 56 [48, 65] & 6 [4, 7] \\
0.2~m/s$^2$ for all & 5 [3, 7] & 5 [4, 6] & 5 [4, 6] & 5 [4, 6] & 4 [3, 5] \\
\addlinespace[2pt]
\bottomrule\end{tabular}\end{table}

\begin{table}[H]\centering\footnotesize\setlength{\tabcolsep}{4pt}
\caption{Chosen-loss test at lower reporting rates of the body speed: detection of losses of half or more / false alarms (\%), testable robots. Thresholds set on development robots for each rate.}\label{tab:schosenrate}
\begin{tabular}{llrrrr}\toprule
Expected time & Start & 100~Hz & 20~Hz & 10~Hz & 6.5~Hz \\ \midrule
Datasheet only & Rule & 97 / 7 & 97 / 7 & 94 / 7 & 88 / 7 \\
 & 3.8~m/s$^2$ for all & 72 / 3 & 72 / 3 & 72 / 3 & 72 / 4 \\
 & Ordinary step & 88 / 4 & 89 / 5 & 89 / 5 & 86 / 5 \\
Stored healthy start & Rule & 100 / 6 & 99 / 5 & 95 / 6 & 89 / 6 \\
 & 3.8~m/s$^2$ for all & 95 / 5 & 93 / 5 & 89 / 5 & 83 / 5 \\
 & Ordinary step & 100 / 4 & 99 / 4 & 97 / 4 & 91 / 6 \\
\bottomrule\end{tabular}\end{table}

\section{Known-route test}
The full text is \texttt{FROZEN\_ROUTE2.md}. The test was designed after the first route-choice test (next section) had been scored and had not shown its predicted benefit. Several designs were compared on the data of that test and of its pilot (\texttt{route2\_dev.py}, \texttt{route2\_dev2.py}), so numbers from those studies are not evidence. Robots (ids 4200--4247), layouts (ids 10300--10459) and starts of the test are new.
\begin{itemize}
\item \emph{Layouts.} 80 layouts: 30 ramps of 8--25$^\circ$, 30 steps of 3--15~cm, 10 gaps and 10 rough patches, surfaces at random. The healthy robots ran first on both branches; routes crossed in time on both became known: 1629 of 3840 pairs. The six faults were then run on both branches of every known route (19\,548 runs). With a fault, 75.8\% of the short crossings and 91.0\% of the bypasses were still crossed in time.
\item \emph{Thresholds.} One per method, training seed and failure cost, fitted on the 910 known pairs of the pilot and the first test. ``Always go'' was an admissible threshold.
\item \emph{Decisions.} P1, step minus specifications, and P2, step minus the 0.2~m/s$^2$ start, both below zero: both shown. Predictions: P1 and P2 shown, correct; the start better than telemetry, correct; the step not separated from the 2.0~m/s$^2$ ramp, wrong, the step was better.
\item \emph{Other prices and predictors.} At twice and twenty times the nominal bypass time the difference from specifications was $-0.99$ ($-1.73$ to $-0.38$) and $-2.73$ ($-4.38$ to $-1.27$)~s. Timing with specifications did as well as all readings together ($+0.14$ ($-0.13$ to $+0.42$)~s). As a correction that never sees the patch, the reading kept two fifths of the gain ($-0.87$ ($-1.42$ to $-0.40$)~s).
\item \emph{Obstacle kinds.} The mean difference from specifications was $-3.29$~s on ramps, $-1.23$~s on steps, $-0.97$~s on rough ground and $-0.33$~s on gaps. Against the 0.2~m/s$^2$ start it was $-2.55$, $-0.91$, $0.63$ and $-0.71$~s.
\item \emph{Single layouts.} Leaving out any one layout keeps the difference from specifications between $-2.22$ and $-2.02$~s, and that from the gentle start between $-1.64$ and $-1.43$~s.
\end{itemize}

\begin{table}[H]\centering\footnotesize\setlength{\tabcolsep}{4pt}
\caption{Known routes: mission cost (s) and decisions. Failures cost 5 times the nominal bypass time unless stated. The last three columns are for all conditions: share of missions that take the known route, share of crossable routes used, share of impassable routes attempted (\%).}\label{tab:sk1}
\begin{tabular}{lrrrrrrr}\toprule
Method & All & Faults & Cost 2$\times$ & Cost 20$\times$ & Goes & Used & Attempted \\ \midrule
Spec & 21.2 & 22.4 & 14.2 & 44.6 & 44 & 52 & 14 \\
Full, step & 19.1 & 20.5 & 13.2 & 41.9 & 60 & 73 & 12 \\
Full, 2.0 ramp & 20.3 & 21.6 & 13.6 & 44.0 & 56 & 66 & 17 \\
Full, 0.2 ramp & 20.6 & 21.9 & 13.9 & 44.3 & 54 & 63 & 20 \\
Learned timing, step & 19.0 & 20.3 & 13.3 & 41.8 & 59 & 72 & 10 \\
Patch-free, step & 20.4 & 21.7 & 14.2 & 43.9 & 49 & 59 & 11 \\
Telemetry & 21.5 & 22.7 & 14.1 & 45.4 & 43 & 50 & 14 \\
Telemetry + step & 19.0 & 20.4 & 13.1 & 41.9 & 59 & 72 & 11 \\
Always go & 26.4 & 29.6 & 14.3 & 87.1 & 100 & 100 & 100 \\
Always bypass & 25.9 & 26.9 & 21.4 & 48.3 & 0 & 0 & 0 \\
Perfect knowledge & 13.2 & 14.1 & 11.0 & 24.1 & 79 & 100 & 0 \\
\bottomrule\end{tabular}\end{table}

\begin{table}[H]\centering\footnotesize\setlength{\tabcolsep}{4pt}
\caption{Known routes: difference in mission cost (s), step start minus other methods, when the share of returns with a healthy robot changes. Every method was re-tuned on the development pairs for each share and failure cost. Exploratory.}\label{tab:sshare}
\begin{tabular}{llrrr}\toprule
Failure cost & Healthy (\%) & Specifications & Always go & 0.2~m/s$^2$ start \\ \midrule
2$\times$ & 14 (as tested) & $-0.99$ [$-1.73$, $-0.38$] & $-1.06$ [$-1.85$, $-0.41$] & $-0.66$ [$-1.22$, $-0.21$] \\
 & 50 & $-0.23$ [$-0.43$, $-0.06$] & $-0.23$ [$-0.43$, $-0.06$] & $-0.22$ [$-0.41$, $-0.05$] \\
 & 75 & $-0.02$ [$-0.04$, $+0.01$] & $-0.02$ [$-0.04$, $+0.01$] & $-0.02$ [$-0.05$, $+0.01$] \\
 & 90 & $+0.00$ [$-0.01$, $+0.02$] & $+0.00$ [$-0.01$, $+0.02$] & $+0.00$ [$-0.01$, $+0.02$] \\
 & 95 & $-0.00$ [$-0.00$, $+0.00$] & $-0.00$ [$-0.00$, $+0.00$] & $-0.00$ [$-0.00$, $+0.00$] \\
\addlinespace[2pt]
5$\times$ & 14 (as tested) & $-2.14$ [$-2.92$, $-1.47$] & $-7.34$ [$-11.57$, $-3.85$] & $-1.55$ [$-2.25$, $-0.90$] \\
 & 50 & $-1.76$ [$-2.65$, $-1.01$] & $-3.48$ [$-5.71$, $-1.63$] & $-1.33$ [$-2.15$, $-0.63$] \\
 & 75 & $-1.28$ [$-2.16$, $-0.54$] & $-1.29$ [$-2.19$, $-0.56$] & $-1.10$ [$-1.87$, $-0.45$] \\
 & 90 & $-0.05$ [$-0.10$, $-0.00$] & $-0.05$ [$-0.10$, $-0.00$] & $-0.05$ [$-0.10$, $-0.00$] \\
 & 95 & $-0.01$ [$-0.03$, $+0.02$] & $-0.01$ [$-0.03$, $+0.02$] & $-0.01$ [$-0.03$, $+0.02$] \\
\addlinespace[2pt]
20$\times$ & 14 (as tested) & $-2.73$ [$-4.38$, $-1.27$] & $-45.24$ [$-67.10$, $-26.97$] & $-2.48$ [$-4.31$, $-0.91$] \\
 & 50 & $-3.89$ [$-5.43$, $-2.56$] & $-25.25$ [$-37.49$, $-15.02$] & $-3.82$ [$-5.25$, $-2.61$] \\
 & 75 & $-3.77$ [$-4.86$, $-2.79$] & $-10.99$ [$-16.79$, $-6.20$] & $-3.35$ [$-4.35$, $-2.47$] \\
 & 90 & $-2.27$ [$-3.58$, $-1.20$] & $-3.12$ [$-5.15$, $-1.42$] & $-1.67$ [$-2.74$, $-0.79$] \\
 & 95 & $-1.19$ [$-2.01$, $-0.49$] & $-1.19$ [$-2.01$, $-0.49$] & $-1.13$ [$-1.92$, $-0.46$] \\
\addlinespace[2pt]
\bottomrule\end{tabular}\end{table}

\begin{table}[H]\centering\footnotesize\setlength{\tabcolsep}{4pt}
\caption{Known routes: differences in mission cost (s), 95\% intervals over robots and layouts. Negative favours the first method. P1 and P2 are the primary comparisons.}\label{tab:sk2}
\begin{tabular}{lrrr}\toprule
Comparison & All conditions & Faults only & All, failure cost 2$\times$ \\ \midrule
Full, step $-$ Spec (P1) & $-2.14$ [$-2.92$, $-1.47$] & $-1.88$ [$-2.70$, $-1.15$] & $-0.99$ [$-1.73$, $-0.38$] \\
Full, step $-$ 0.2 ramp (P2) & $-1.55$ [$-2.25$, $-0.90$] & $-1.41$ [$-2.18$, $-0.69$] & $-0.66$ [$-1.22$, $-0.21$] \\
Full, step $-$ 2.0 ramp & $-1.18$ [$-1.78$, $-0.66$] & $-1.08$ [$-1.75$, $-0.49$] & $-0.36$ [$-0.77$, $+0.00$] \\
Full, step $-$ telemetry & $-2.39$ [$-3.18$, $-1.67$] & $-2.17$ [$-3.04$, $-1.39$] & $-0.82$ [$-1.47$, $-0.29$] \\
Full $-$ learned timing, step & $+0.14$ [$-0.13$, $+0.42$] & $+0.15$ [$-0.14$, $+0.46$] & $-0.07$ [$-0.19$, $+0.04$] \\
Full $-$ patch-free, step & $-1.27$ [$-1.88$, $-0.69$] & $-1.19$ [$-1.86$, $-0.56$] & $-0.93$ [$-1.61$, $-0.36$] \\
Learned timing $-$ Spec & $-2.28$ [$-3.10$, $-1.53$] & $-2.03$ [$-2.92$, $-1.23$] & $-0.92$ [$-1.67$, $-0.31$] \\
Patch-free $-$ Spec & $-0.87$ [$-1.42$, $-0.40$] & $-0.69$ [$-1.25$, $-0.20$] & $-0.06$ [$-0.14$, $-0.00$] \\
Telemetry $-$ Spec & $+0.25$ [$-0.08$, $+0.62$] & $+0.29$ [$-0.06$, $+0.69$] & $-0.17$ [$-0.30$, $-0.06$] \\
Telemetry + step $-$ telemetry & $-2.44$ [$-3.22$, $-1.74$] & $-2.22$ [$-3.07$, $-1.46$] & $-0.96$ [$-1.61$, $-0.42$] \\
Full, step $-$ always go & $-7.34$ [$-11.57$, $-3.85$] & $-9.07$ [$-14.06$, $-4.92$] & $-1.06$ [$-1.85$, $-0.41$] \\
Spec $-$ always go & $-5.20$ [$-9.41$, $-1.71$] & $-7.19$ [$-12.25$, $-3.03$] & $-0.07$ [$-0.14$, $-0.01$] \\
\bottomrule\end{tabular}\end{table}

\section{First route-choice test: protocol and results}
The full text is \texttt{FROZEN\_ROUTE.md}; its hashes also cover the models, thresholds and evaluation script.
\begin{itemize}
\item \emph{Pilot.} 24 calibration robots on 20 pilot layouts, seven conditions, used for thresholds, for the outcome measure and for sizing. The planned outcome was the success rate. In the pilot, always taking the bypass succeeded in 78.4\% of missions and perfect knowledge in 81.4\%, so the success rate could not separate any methods. Mission cost was chosen instead, by comparing fixed policies with perfect knowledge only.
\item \emph{Change of the primary comparison before the test.} The first plan compared the step with the 2.0~m/s$^2$ ramp for large ceiling losses. In the pilot this difference was $-0.12$~s with a standard error of 0.43~s, too small to resolve at any affordable size. It was kept as the second primary comparison, and the comparison of the start with specifications alone was placed first.
\item \emph{Predictions written before the test.} The first comparison would be shown, the second would not, and the patch-free correction would not improve on specifications.
\item \emph{Failure rules.} Crashed runs are repeated unchanged, nothing is excluded, and the evaluation runs once.
\end{itemize}
\paragraph{Outcome} Neither primary comparison was shown. The first prediction was wrong, the second and third were right. A fourth prediction, that healthy robots gain about as much as faulted ones, does not apply because no gain was shown; for healthy robots the difference between the full model after the step and specifications was $+3.98$ ($-0.32$ to $+8.47$)~s. Tables~\ref{tab:sroute} and~\ref{tab:sroute2} give all methods. On the 12 near-limit layouts the step led the 2.0~m/s$^2$ ramp ($-1.57$ ($-3.11$ to $-0.31$)~s), a secondary result without correction for multiple comparisons.
\paragraph{Check of the mission start} In three of the 60 simulation shards the branch runs were repeated with a 2.0~m/s$^2$ ramp in place of the step. Of 1411 runs, 7 changed outcome, and the median travel time changed by 0.1~s. The way the robot starts the crossing does not explain the result.
\paragraph{Post-hoc analysis} Written after scoring (\texttt{route\_posthoc.py}). A ramp counts as beyond grip if the tangent of its slope exceeds its friction coefficient; this holds for nine main layouts, of whose short runs 1.4\% were crossed in time. Specifications accepted these ramps in 10.9\% of cases and the full model after the step in 23.1\%. On these layouts the step and the 2.0~m/s$^2$ ramp differed by $-0.08$ ($-2.10$ to $+1.83$)~s. Leaving out any single layout keeps the mean difference from specifications between 1.25 and 2.49~s; the median layout shows none. On the ten near-limit layouts within grip the start lowered the cost by 2.03~s (0.11 to 4.03); this subset was chosen after the fact and is a hypothesis only.

\begin{table}[H]\centering\footnotesize\setlength{\tabcolsep}{4pt}
\caption{Mission cost (s) in the route test. Main layouts unless stated; failures cost 5 times the nominal bypass time unless stated.}\label{tab:sroute}
\begin{tabular}{lrrrrrr}\toprule
Method & All & Healthy & Large ceiling & Cost 2$\times$ & Cost 20$\times$ & Near limits \\ \midrule
Spec & 30.9 & 26.4 & 31.2 & 20.9 & 75.2 & 39.8 \\
Full, step & 32.7 & 30.4 & 33.0 & 20.8 & 87.7 & 40.8 \\
Full, 2.0 ramp & 32.9 & 28.9 & 33.5 & 20.9 & 81.9 & 42.3 \\
Full, 0.2 ramp & 31.6 & 27.2 & 32.1 & 21.0 & 78.3 & 41.5 \\
Full, step to 1.0 & 31.8 & 28.8 & 32.3 & 20.5 & 78.6 & 40.4 \\
Learned timing, step & 32.7 & 30.3 & 33.0 & 20.7 & 85.2 & 40.8 \\
Patch-free, step & 31.7 & 28.3 & 31.9 & 20.9 & 75.8 & 40.8 \\
Identified, step & 30.8 & 26.4 & 31.4 & 20.5 & 76.4 & 37.9 \\
Telemetry & 31.4 & 26.9 & 31.3 & 20.9 & 76.2 & 40.3 \\
Telemetry + step & 32.7 & 30.5 & 32.6 & 20.7 & 86.1 & 40.8 \\
Telemetry + 2.0 ramp & 32.9 & 29.7 & 32.1 & 20.8 & 80.5 & 42.0 \\
Always bypass & 30.9 & 26.6 & 31.5 & 22.1 & 74.9 & 36.5 \\
Always short & 66.1 & 62.7 & 66.6 & 28.1 & 256.3 & 76.3 \\
Perfect knowledge & 25.0 & 20.7 & 25.4 & 17.9 & 60.3 & 30.4 \\
\bottomrule\end{tabular}\end{table}

\begin{table}[H]\centering\footnotesize\setlength{\tabcolsep}{4pt}
\caption{Differences in mission cost (s) in the route test, 95\% intervals over robots and layouts. Negative favours the first method.}\label{tab:sroute2}
\begin{tabular}{lrrr}\toprule
Comparison & Main, all & Main, large ceiling loss & Near limits, all \\ \midrule
Full, step $-$ Spec & $+1.87$ [$-0.53$, $+4.46$] & $+1.78$ [$-0.47$, $+4.33$] & $+1.00$ [$-2.81$, $+6.10$] \\
Full, step $-$ 2.0 ramp & $-0.17$ [$-0.92$, $+0.51$] & $-0.49$ [$-1.59$, $+0.35$] & $-1.57$ [$-3.11$, $-0.31$] \\
Full, step $-$ 0.2 ramp & $+1.16$ [$-0.02$, $+2.61$] & $+0.85$ [$-0.58$, $+2.61$] & $-0.69$ [$-2.89$, $+1.94$] \\
Full, step $-$ step to 1.0 & $+0.92$ [$+0.04$, $+1.96$] & $+0.64$ [$-0.12$, $+1.61$] & $+0.35$ [$-0.54$, $+1.53$] \\
Full $-$ patch-free, step & $+1.07$ [$-0.26$, $+2.62$] & $+1.09$ [$-0.26$, $+2.77$] & $+0.01$ [$-2.06$, $+2.62$] \\
Patch-free $-$ Spec & $+0.80$ [$-0.47$, $+2.26$] & $+0.69$ [$-0.50$, $+2.05$] & $+0.99$ [$-1.09$, $+3.83$] \\
Learned timing $-$ Spec & $+1.83$ [$-0.65$, $+4.42$] & $+1.76$ [$-0.55$, $+4.27$] & $+1.02$ [$-3.01$, $+6.34$] \\
Full $-$ identified, step & $+1.93$ [$-2.53$, $+6.39$] & $+1.59$ [$-2.75$, $+6.05$] & $+2.89$ [$-2.32$, $+9.71$] \\
Full, step $-$ telemetry & $+1.37$ [$-0.37$, $+3.50$] & $+1.70$ [$-0.44$, $+4.31$] & $+0.46$ [$-2.78$, $+4.87$] \\
Telemetry + step $-$ telemetry & $+1.35$ [$-0.31$, $+3.38$] & $+1.27$ [$-0.36$, $+3.33$] & $+0.47$ [$-2.76$, $+4.81$] \\
Full, step $-$ always bypass & $+1.86$ [$-3.95$, $+7.94$] & $+1.52$ [$-4.25$, $+7.52$] & $+4.29$ [$-3.62$, $+14.68$] \\
\bottomrule\end{tabular}\end{table}

\clearpage
\part*{Part B. Record of the earlier tests}
\section{Robots}
Robots are generated from a fixed seed. Each has a family (four-wheel, six-wheel, or \emph{many-wheeled} with six axles of small wheels, called tracked-like in the code), wheel radius $r$, wheelbase, track, mass $m$, ground clearance, and \emph{strength} $s$ = total drive force over weight. Rated wheel torque follows as $\tau = s\, r\, m\, g / n_\text{wheels}$.

\begin{table}[H]
\centering\small
\caption{Robot ranges (log-uniform where marked). Test robots in every frozen test are new and drawn from the wider ``test'' ranges.}
\begin{tabular}{lll}
\toprule
Quantity & Training robots & Test robots \\
\midrule
Wheel radius (m) & 0.05--0.30 (tracked 0.04--0.10), log & 0.04--0.35 (tracked 0.04--0.10), log \\
Mass (kg) & 5--80, log & 4--100, log \\
Strength (force/weight) & 0.1--1.6, log & 0.15--2.0, log \\
Wheelbase (m) & 0.4--1.2 & 0.4--1.2 \\
Track (m) & 0.3--0.9 & 0.3--0.9 \\
Clearance & 0.3--1.2 $\times r$ & 0.3--1.2 $\times r$ \\
\bottomrule
\end{tabular}
\end{table}

Of 44 base robots, those at the extremes of radius, strength and mass, plus 7 random others, are held out; 25 remain for training. The most extreme training robots also serve as the validation set for early stopping. Each frozen acceleration test uses 30 new robots with new ids; the approach-speed tests use 40. Training therefore fits on about 19 robots, with up to 6 for epoch selection.

\textbf{Published specifications} given to every model: $\log s$, $\log r$, $\log$ clearance, $\log m$, $\log$ wheelbase, $\log$ track, and number of wheels. In the torque-speed tests, nominal free rim speed (1.5--3.5~m/s) and stall torque (1.5--3 times rated) are added.

\section{Conditions}
\begin{table}[H]
\centering\small
\caption{The fourteen conditions. Factors are drawn per robot from a fixed seed. ``Ceiling'' faults lower the torque limit only; ``gain'' faults lower torque per amp, so the wheel draws more current for the same torque. The three ``unseen'' faults appear only in the unseen-fault test set and change no torque limit; no model was trained on them.}
\begin{tabular}{llp{8.2cm}}
\toprule
Condition & Type & Definition \\
\midrule
healthy & -- & as specified \\
weak\_all & ceiling & all wheels' torque limit $\times$ 0.3--0.7 \\
weak\_side & ceiling & one side's wheels $\times$ 0.1--0.5 \\
dead\_wheel & dead & one random wheel gives no torque and freewheels against its joint friction \\
dead\_axle & dead & front or rear axle gives no torque \\
worn\_tires & grip & tyre friction set to zero; PhysX averages the two contact values, so effective friction halves \\
payload & load & extra mass of 0.5--1.5 $\times$ robot mass on the chassis \\
gain\_all & gain & all wheels' torque per amp $\times$ 0.3--0.7, current limit unchanged \\
gain\_side & gain & one side $\times$ 0.1--0.5 \\
gain\_wheel & gain & one wheel $\times$ 0.1--0.5 \\
low\_battery & supply & torque-speed tests only: stall torque and free speed $\times$ 0.45--0.75, current limit unchanged \\
drag\_wheel & unseen & one wheel has extra joint friction of 0.3--0.8 $\times$ rated torque (a dragging brake) \\
drag\_all & unseen & every wheel has extra joint friction of 0.15--0.4 $\times$ rated torque (e.g.\ mud in bearings) \\
flat\_tire & unseen & one wheel's radius $\times$ 0.75--0.9, so that corner sags and its rim turns slower \\
\bottomrule
\end{tabular}
\end{table}

\section{Terrain}
Each patch is 3~m long and 3~m wide, entered after 0.6~m of level run-up. Surfaces have one of four friction classes: ice 0.15, wet 0.35, dirt 0.60, rubber 0.90. Colour is tied to the surface class, but the elevation map cannot see it.

\begin{figure}[H]
\centering
\includegraphics[width=\textwidth]{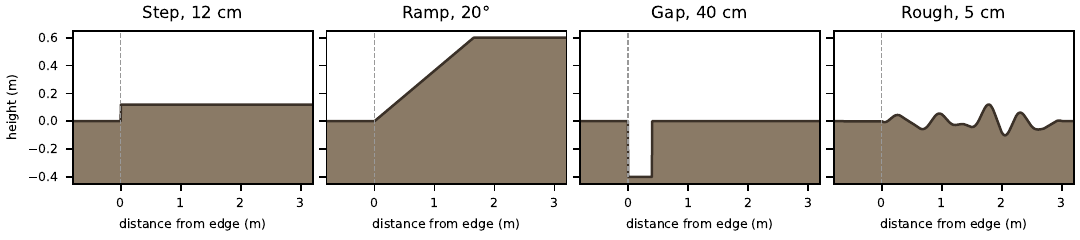}
\caption{Side profiles of four terrain kinds, drawn from the simulator's height functions. The dashed line is the obstacle edge.}
\end{figure}

\begin{itemize}
\item \textbf{Step}: height 1.5--35~cm (log-uniform).
\item \textbf{Ramp}: 3--40$^\circ$.
\item \textbf{Gap}: 5--70~cm wide, 40~cm deep.
\item \textbf{Rough}: sum of six random sine waves, amplitude 0.5--12~cm (log), wavelength 0.25--0.9~m, faded to zero at both ends.
\item \textbf{Vegetation}: visual tufts 10--60~cm tall with \emph{no} collision, so it looks tall to depth but can be driven through.
\item \textbf{Flat}.
\end{itemize}
Each test set has 60 new patches: 2 flat, 22 ramps, 20 steps, 6 gaps, 8 rough and 2 vegetated. The steps-only approach-speed tests use steps only.

\section{Simulation and labels}
\textbf{Physics.} Isaac Sim at 120~Hz. The chassis is a box carrying 80\% of the mass (plus any payload); wheels are rigid spheres carrying the other 20\%. Each wheel has a velocity drive (damping $10^4$), so it pushes up to its torque cap (rated torque times the fault factor) whenever it is behind its target speed.

\textbf{Losses} (all tests from the losses test onward). Per robot, a rolling-resistance coefficient of 0.01--0.05 and motor friction of 2--10\% of rated torque (both log-uniform) are applied as joint friction. Rolling resistance scales with total weight, so payload raises it. Losses are never given to a model.

\textbf{Torque-speed motor curve} (torque-speed tests only). Every 4 physics steps (30~Hz), each wheel's cap is set to $\min(\tau\cdot f,\ \tau_\text{stall}(1-\omega/\omega_\text{free}))$, where $f$ is the fault factor. Low battery scales $\tau_\text{stall}$ and $\omega_\text{free}$ but not the current limit.

\textbf{Unseen faults} (unseen-fault test only). Drag is added to the joint friction, so the motor must supply it and probe current counts it. A flat tyre uses a smaller sphere on that wheel; probe readings scale its rim speed by the smaller radius.

\textbf{Second physics} (second-physics test only).
\begin{itemize}
\item Wheels are cylinders 0.5 $\times$ radius wide (clipped to 2--15~cm), built as 48-sided convex meshes. PhysX's own cylinder shape let some wheels fall through the ground in a smoke test, so it is not used. Wheel inertia in the current reading uses $0.5\,m r^2$ instead of $0.4\,m r^2$.
\item Each wheel's revolute joint sits on a hub, joined to the chassis by a vertical prismatic joint with a spring. Stiffness gives a static sag of 0.2 $\times$ radius under the nominal corner load; travel is $\pm$0.4 $\times$ radius; damping ratio 0.4. Hub mass is 1\% of robot mass, taken from the chassis.
\item Everything else (losses, flat torque caps, conditions, terrain, probes, models) is as in the losses test. All fitting and test labels were simulated again in this physics.
\end{itemize}
Smoke tests on training robots before the rules were written: healthy robots reached 0.9~m/s in a hard start in 0.57~s on average (0.36~s with spheres); pass rate on 12 fitting patches was 0.69 (0.67 with spheres).

\textbf{Label.} The robot drives straight at 0.5~m/s (approach-speed tests: at a commanded speed after a 2~m run-up). It \emph{passes} if all its wheels clear the goal within 20~s without tipping (body up-axis $z<0.2$), drifting more than 1.3~m sideways, or falling below $-1$~m. The goal is past the far edge for steps and gaps, 2~m up the slope for ramps, and past the patch end otherwise.

\textbf{Motor controller} (controller test only). The stiff velocity drive is replaced by a PI wheel-speed loop at 60~Hz. Each tick it reads wheel speed relative to the chassis, computes a torque, and holds it until the next tick, so the torque lags by one period. The proportional gain gives a 5~Hz bandwidth on the robot's mass reflected to each wheel and is scaled by the gain fault; the integral corner is 1~Hz and stops while the torque is at its cap (anti-windup). The torque is applied through a saturated drive (target $\pm10^5$, force limit $|u|$). Losses are on. Smoke tests on training robots: healthy hard starts reached speed in 0.50~s (0.36~s with the stiff servo) at mean current 0.74 of rating (0.90); pass rate on 12 fitting patches fell from 0.66 to 0.52. All fitting and test labels were simulated again with the controller.

\section{Probes and readings}
All probes run on one shared level dirt floor, except in the probe-ground test. There each test robot and condition is probed on ground drawn from a fixed seed: wet (friction 0.35), dirt (0.60) or rubber (0.90), sloped $-5$, $-2.5$, 0, $+2.5$ or $+5^\circ$ (+ is uphill), one tilted slab per robot. Robots start slightly raised and settle for 1~s at zero speed target before each probe. Models are not told surface or slope, except in the probe-context test. There the 25 training robots are also probed on varied ground, 3 draws per robot and condition (a separate seed), and a model sees a random draw per sample and epoch (draw 0 for validation). Context models get the probe's slope (degrees / 5) and its true surface friction as two extra inputs; the slope-only model gets the slope. Test robots get one draw, plus level-dirt probes as reference. In the surface-estimate test the friction input comes instead from a simulated camera classifier: it names the true surface with probability 0.9 or 0.7, else one of the other two at random, with one shared random draw per probe (so the 90\% errors are a subset of the 70\% ones) and separate seeds for training and test robots.
\begin{itemize}
\item \textbf{Hard start}: speed target stepped to 1.0~m/s, recorded for 3~s. The drive saturates at the torque cap, so the robot accelerates as hard as it can.
\item \textbf{Drive-off}: speed target stepped to 0.5~m/s, recorded for 5~s. This also saturates briefly.
\item \textbf{Gentle start at $a$}: speed target raised at $a$ = 0.2, 0.5, 1.0 or 2.0~m/s$^2$ up to 0.5~m/s, recorded for 5~s.
\end{itemize}

\textbf{Readings.} These are what a model sees from a probe.
\begin{itemize}
\item \textbf{Current}, per wheel: wheel torque divided by rated torque and by the gain factor, as a stand-in for motor current. Noise is 10\% relative plus 2\% of rating. It is summarised as 7 numbers: mean, minimum, left, right, front axle, rear axle, and fraction of wheels below 0.1.
\item \textbf{Speed}: time to reach 90\% of target (over probe length), acceleration in $g$, mean and peak wheel slip, sideways drift, and distance travelled. Noise is 2\%.
\item \textbf{Load}: acceleration per unit of current, which falls with extra mass.
\end{itemize}
Gentle and drive-off probes add steady-state current and final drift and distance. The ``\_speed'' variants drop current and keep encoder and body-speed readings only.

\textbf{Driver-like current} (sensor check only). Current is read as a causal 50~ms moving mean of torque over rating, sampled at 50~Hz, as RoboClaw-type drivers report it. Readings before the start are zero, and window means average the 50~Hz readings. Speed and timing readings are unchanged.

\section{Perceived geometry}
Each patch is rendered from three views: camera about 2~m before the edge, 0.8~m high, aimed about 1.5~m past it, with small random offsets. Images are $640\times480$. Depth gets noise with standard deviation $0.002\,z^2$ (stereo-like). Points go to a 5~cm grid over a corridor $\pm0.6$~m wide, taking the median per cell. From the profile along the corridor:
\begin{itemize}
\item \textbf{slope}: 90th percentile of slope over a 30~cm baseline;
\item \textbf{step} and \textbf{drop}: largest rise and fall over 10~cm;
\item \textbf{gap width}: longest run below $-8$~cm, with unseen cells before the last seen cell counted as pit;
\item \textbf{roughness}: 10--90 percentile spread of height across the width, within 2~m of the edge.
\end{itemize}
The acceleration tests always use these perceived numbers. The approach-speed tests used true geometry, and the perceived-geometry check repeated the torque-speed one with them.

\section{Models and training}\label{sec:models}
\textbf{Acceleration tests.} The five geometry numbers pass through a terrain encoder (5$\to$64$\to$64$\to$64, ReLU). Its output is joined with the normalised robot row (specifications plus probe readings) and passed through a head (128$\to$64$\to$1) that outputs a pass logit.
\begin{itemize}
\item Loss: binary cross-entropy.
\item Optimiser: AdamW, learning rate $10^{-3}$, weight decay $10^{-4}$, cosine schedule, 150 epochs, batch 256, gradient clipping at 5. One random view per sample.
\item Early stopping: on held-out validation robots (the training extremes) and 22 held-out patches.
\item Test score: mean over the three views.
\item Seeds: five per method; tables report the mean.
\end{itemize}
Methods differ only in which probe readings are in the robot row: \emph{spec} (none), \emph{gentle\_a}, \emph{drive-off}, or \emph{hard start}.

\textbf{Approach-speed tests.} An MLP (128$\to$128$\to$64$\to$1) takes:
\begin{itemize}
\item specifications;
\item true terrain kind, step height, ramp angle, gap width and friction;
\item $\log$ of the commanded speed (dropped in the \emph{no-speed} variant);
\item hard-start readings (\emph{launch} variants).
\end{itemize}
The predicted minimum speed is the lowest of 0.3, 0.6, 1.2 and 2.0~m/s with pass probability $\ge 0.5$, or ``none''.

\section{Metrics}\label{sec:metrics}
\textbf{Within-robot ranking.} For each robot and patch, take every pair of conditions where one passes and the other fails. Score 1 if the model scores the passing condition higher, 0.5 for a tie, and 0 otherwise; the metric is the mean over all such pairs.

\emph{Example.} Robot A on a 12~cm step passes when healthy but fails with weak\_all and with payload. That gives two pairs.
\begin{itemize}
\item A model scoring healthy 1.2, weak\_all 0.4 and payload 1.5 gets the first pair right and the second wrong, so it scores 0.5 on this case.
\item The spec model gives all three the same score, so it ties both pairs and also scores 0.5. This is chance by construction.
\end{itemize}
A probe can only beat 0.5 by actually reading the condition.

\textbf{Other metrics.}
\begin{itemize}
\item \emph{AUROC}: pooled over all robots, conditions and patches.
\item \emph{False-go}: share of failing lanes with a positive logit.
\item \emph{Minimum-speed accuracy}: share of robot--condition--step units where the predicted minimum speed equals the true one.
\item \emph{Too-slow rate}: share of units where the predicted minimum is below the true one.
\end{itemize}

\textbf{Intervals.} Paired bootstrap, 500 resamples over robots and patches together, 95\% percentile interval. A decision holds only if the whole interval lies on the predicted side of zero.

\section{Protocol and history}
Before each test set existed, we wrote a rule file with its decisions, its predictions and the exact command to evaluate it. We then evaluated once. Result files quote the rule file's sha256. Table~\ref{tab:history} lists every test in order, including development tests not reported in the article.

\begin{table}[H]
\centering\small
\caption{All tests in the order run. ``Used'' marks those that bear on the article. Rule and result files are in \texttt{rules/\allowbreak } and \texttt{earlier\_\allowbreak results/\allowbreak }.}\label{tab:history}
\begin{tabular}{llp{8.4cm}}
\toprule
Rule file (date) & Used & Role \\
\midrule
FROZEN (10-31) & no & capability models (monotonic in strength, radius, clearance) on healthy robots \\
FROZEN\_DAMAGE (10-31) & no & first faults: does an idealised motor self-test help beyond specs and a flat drive? \\
FROZEN\_HILL (11-01) & no & a three-ramp test drive as the condition reading \\
FROZEN\_LAUNCH (11-01) & no & first hard start (launch), against the three-ramp drive; they tied \\
FROZEN\_R5 (11-01) & no & simpler baselines: ordinary driving, and physical limits without a network \\
FROZEN\_R6 (11-01) & yes & gentle-start test: 7 conditions, no losses \\
FROZEN\_R7 (11-01) & yes & gain test: 10 conditions, no losses \\
FROZEN\_R8 (11-01) & yes & losses test: 10 conditions, losses on (main figure and fault table) \\
FROZEN\_CAT (11-02) & yes & comparison with a CAT rebuild \\
PILOT\_RUNUP (11-06) & yes & approach-speed pilot on training robots \\
FROZEN\_RUNUP (11-07) & yes & first approach-speed test: steps, ramps, gaps; no decision held \\
FROZEN\_RUNUP\_STEPS (11-07) & yes & steps-only approach-speed test, written after the first failed \\
FROZEN\_TSPEED (11-20) & yes & approach speed with torque-speed motors and low battery \\
FROZEN\_R13 (11-21) & yes & acceleration test with torque-speed motors and low battery \\
CHECK\_PERCEIVED\_TSPEED (11-21) & yes & robustness check, perceived instead of true geometry, on already-seen labels \\
FROZEN\_R14 (11-21) & yes & unseen faults that change no torque limit (drag, flat tyre); fit on losses-test labels \\
FROZEN\_R15 (11-21) & yes & second physics: cylinder wheels with suspension; all labels redone \\
CHECK\_BASELINES\_* (11-22) & yes & post hoc physics-limit and geometry-threshold baselines on seen test sets \\
FROZEN\_R16 (11-22) & yes & probes on varied, unknown ground; fit on losses-test labels \\
FROZEN\_R17 (11-22) & yes & PI wheel-speed controller at 60~Hz with delay; all labels redone \\
FROZEN\_R18 (11-23) & yes & probe context: varied-ground fitting, told slope and surface; new robots and patches \\
CHECK\_SENSOR (11-23) & yes & driver-like current (50~ms mean, 50~Hz) on already-seen losses-test labels \\
FROZEN\_R19 (11-24) & yes & surface estimate: simulated 90\% / 70\% surface classifier instead of true friction \\
FROZEN\_R20 (11-25) & yes & physical motor (back-EMF gain faults, peak current with heat limit), battery sag, thermal, soft ground; new robots and patches \\
FROZEN\_R21 (11-28) & yes & R20 physics with hidden 10--20\% datasheet errors on every robot and six 5--20\% faults; new robots and patches \\
CHECK\_REALISM A (12-11) & yes & driver-like current and speed (delay, offset, noise, steps) on already-seen R21 labels \\
CHECK\_REALISM B (12-11) & yes & compliant contact (2~mm sink, critical damping); all labels, probes and models rerun \\
CHECK\_SLIP C (12-12) & yes & sliding friction 0.75 of static; all labels, probes and models rerun \\
\bottomrule
\end{tabular}
\end{table}

\textbf{How the claims changed.}
\begin{itemize}
\item \textbf{Steps-only test.} The first approach-speed test showed a speed effect on steps only, so the steps-only test was written next. Its positive result covers steps chosen after seeing data.
\item \textbf{Torque-speed test.} The accuracy gain from the steps-only test did not survive a torque-speed motor curve. A safety gain did, but it vanished with perceived geometry. This supports only the weak claim that approach speed must be a model input.
\item \textbf{Acceleration verdict.} The verdict held in every test: with and without losses, with the motor curve, with unseen faults added, with cylinder wheels and suspension, with a PI controller, with probes on varied ground (at a cost in ranking, which probe context recovered), and with a driver-like current sensor.
\item \textbf{Circularity.} The unseen-fault test was written to answer it. Unseen faults were read (hard start above specifications), but the gap to the gentle start on them was not shown, so the objection is answered only in part.
\item \textbf{Second-physics test.} Two pipeline faults were fixed after the run and before the single evaluation, without reading any test label: the elevation script parsed only 3-digit patch ids (test patches reach 1030), and one test shard crashed with a renderer error and was rerun. Training was then run again from scratch.
\item \textbf{Probe-ground test.} The same patch-id parsing fault recurred, because the fix had not reached the uploaded copy; it was fixed and rerun before training, without reading test labels. The verdict held, but robustness to the probe ground was not shown, so the article advises probing on level, known ground.
\item \textbf{Controller test.} A code review before the rules were written found four faults (rate 60, not 50~Hz; an undelayed proportional term; the gain fault not scaling the loop gain; absolute instead of relative wheel speed). All were fixed before any test data existed. The verdict held with a smaller lead.
\item \textbf{Probe-context test.} Written to answer the probe-ground test. Context recovered the whole loss, against our prediction of part of it, but slope alone was not shown to help, so a real robot would also need a surface estimate.
\item \textbf{Surface-estimate test.} Written because the probe-context test used true friction. A 90\% classifier helped slightly but was not shown to match the true surface, so the article says only that slope recovers most of the loss and a good classifier a little more. A mistyped smoke command started one test-robot probe after the rules were frozen; it crashed before writing output, so no test data were seen.
\item \textbf{Physical-motor test.} Written after an internal review. All six predicted holds held, and failed cooling was not shown, as predicted. The prediction that soft ground would shrink the lead was wrong. The article names failed cooling as a blind spot of any start.
\item \textbf{Datasheet-error and small-fault test.} Written after a further internal review. The lead held on all conditions and large faults, and the drive-off was equivalent; all four decisions on small faults and datasheet errors were not shown, against our predictions. The article states that faults of 5--20\% are below what one start resolves, and that the start does not correct datasheet errors.
\item \textbf{Baselines.} Physics limits on the hard-start reading ranked conditions as well as the learned model, so the measurement, not the network, is credited with the ranking.
\end{itemize}

\section{Full results: acceleration tests}
\begin{figure}[H]\centering\includegraphics[width=0.55\textwidth]{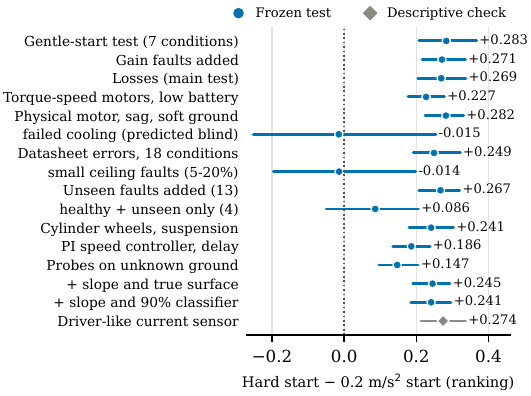}
\caption{Lead of the hard start over a 0.2~m/s$^2$ start in ranking conditions, in every earlier test, with 95\% intervals. Each frozen test used new robots and terrain and was evaluated once.}\label{fig:sforest}\end{figure}
Within-robot ranking on all conditions, means of 5 seeds; difference is hard start minus 0.2~m/s$^2$, with 95\% interval.

\begin{table}[H]
\centering\footnotesize\setlength{\tabcolsep}{2pt}
\caption{Within-robot ranking on all conditions, by test (number of conditions in brackets). Ground: probes on varied ground; Ctrl: PI controller.}
\begin{tabular}{lrrrrrrrr}
\toprule
Method & Gentle (7) & Gain (10) & Losses (10) & T-speed (11) & Unseen (13) & Phys.\ 2 (10) & Ground (10) & Ctrl (10) \\
\midrule
Specifications & 0.501 & 0.500 & 0.500 & 0.500 & 0.500 & 0.500 & 0.500 & 0.500 \\
0.2~m/s$^2$ & 0.606 & 0.614 & 0.610 & 0.620 & 0.588 & 0.674 & 0.614 & 0.634 \\
0.2, speed only & 0.573 & 0.514 & 0.499 & 0.496 & 0.522 & 0.600 & 0.563 & 0.558 \\
0.5~m/s$^2$ & 0.631 & 0.685 & 0.659 & 0.676 & 0.642 & 0.753 & 0.545 & 0.695 \\
1.0~m/s$^2$ & 0.711 & 0.725 & 0.717 & 0.731 & 0.675 & 0.816 & 0.587 & 0.742 \\
2.0~m/s$^2$ & 0.796 & 0.806 & 0.800 & 0.809 & 0.736 & 0.872 & 0.702 & 0.796 \\
Drive-off & 0.887 & 0.890 & 0.883 & 0.866 & 0.840 & 0.918 & 0.752 & 0.807 \\
Hard start & 0.893 & 0.887 & 0.879 & 0.848 & 0.855 & 0.916 & 0.761 & 0.820 \\
\midrule
Hard $-$ 0.2 & $+0.283$ & $+0.271$ & $+0.268$ & $+0.227$ & $+0.267$ & $+0.241$ & $+0.147$ & $+0.186$ \\
\quad low & $+0.207$ & $+0.216$ & $+0.206$ & $+0.177$ & $+0.207$ & $+0.180$ & $+0.096$ & $+0.135$ \\
\quad high & $+0.367$ & $+0.336$ & $+0.332$ & $+0.278$ & $+0.320$ & $+0.303$ & $+0.205$ & $+0.238$ \\
Hard $-$ drive-off & $+0.007$ & $-0.003$ & $-0.004$ & $-0.019$ & $+0.014$ & $-0.003$ & $+0.010$ & $+0.012$ \\
\bottomrule
\end{tabular}
\end{table}

\begin{table}[H]
\centering\small
\caption{Losses test by fault group . Pooled AUROC and false-go on all ten conditions.}
\begin{tabular}{lrrrrr}
\toprule
Method & Ceiling & Gain & All 10 & AUROC & False-go \\
\midrule
Specifications & 0.500 & 0.501 & 0.500 & 0.932 & 0.083 \\
0.2~m/s$^2$ & 0.514 & 0.830 & 0.610 & 0.943 & 0.088 \\
0.2~m/s$^2$, speed only & 0.477 & 0.421 & 0.499 & 0.940 & 0.077 \\
2.0~m/s$^2$ & 0.780 & 0.901 & 0.800 & 0.946 & 0.074 \\
Drive-off & 0.960 & 0.930 & 0.883 & 0.949 & 0.076 \\
Hard start & 0.951 & 0.920 & 0.879 & 0.954 & 0.076 \\
\bottomrule
\end{tabular}
\end{table}

\begin{figure}[H]
\centering
\includegraphics[width=0.6\textwidth]{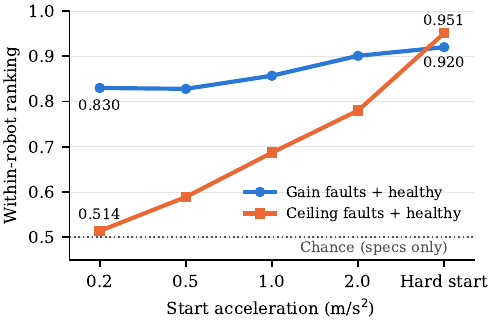}
\caption{Losses test: within-robot ranking against start acceleration in the original scoring.}
\end{figure}

\textbf{Torque-speed test, each condition against healthy} (0.2~m/s$^2$ / 2.0~m/s$^2$ / hard start):
\begin{itemize}
\item weak\_all .414/.795/.957; dead\_wheel .474/.853/.918; dead\_axle .807/.959/.985; weak\_side .525/.839/.936;
\item worn\_tires .389/.830/.908; payload .804/.886/.953;
\item gain\_all .851/.912/.951; gain\_side .857/.917/.946; gain\_wheel .668/.715/.851;
\item low\_battery .361/.523/.691.
\end{itemize}

\textbf{Unseen-fault test.} 30 new robots, 60 new patches, 13 conditions, 23,400 test labels; models fitted on the losses-test labels (ten known conditions). Decisions:
\begin{itemize}
\item hard start $-$ specifications, healthy + unseen: $+0.209$ [$+0.066$, $+0.339$], holds;
\item hard start $-$ 0.2~m/s$^2$, healthy + unseen: $+0.086$ [$-0.050$, $+0.206$], not shown;
\item hard start $-$ 0.2~m/s$^2$, all 13: $+0.267$ [$+0.207$, $+0.320$], holds.
\end{itemize}
On healthy + unseen faults (120 cases): specifications .502, 0.2~m/s$^2$ .626, 2.0~m/s$^2$ .668, hard start .711, drive-off .688. Each unseen fault against healthy (spec / 0.2 / 2.0 / hard / drive-off): drag\_wheel (56 cases) .507/.614/.746/.829/.786; drag\_all (74) .505/.805/.827/.832/.816; flat\_tire (78) .500/.528/.633/.672/.662. Four of five predictions held; the flat tyre changed 78 cases, not fewer than 60.

\textbf{Second-physics test.} 30 new robots, 60 new patches, 10 conditions, 18,000 test labels; fitting labels (28,250 lanes) redone in the new physics. All three decisions held:
\begin{itemize}
\item hard start $-$ 0.2~m/s$^2$, all 10: $+0.241$ [$+0.180$, $+0.303$];
\item hard start $-$ 0.2~m/s$^2$, healthy + ceiling: $+0.330$ [$+0.199$, $+0.459$];
\item 0.2~m/s$^2$ with current $-$ without, healthy + gain: $+0.204$ [$+0.114$, $+0.309$].
\end{itemize}
By group (0.2 / 2.0 / hard start): ceiling .612/.892/.942; gain .839/.889/.943. Pooled AUROC: hard start 0.941, 0.2~m/s$^2$ 0.933, specifications 0.912. Each condition against healthy (0.2 / 2.0 / hard start):
\begin{itemize}
\item weak\_all .640/.939/.972; dead\_wheel .657/.814/.953; dead\_axle .839/.981/.986; weak\_side .513/.875/.950;
\item worn\_tires .516/.886/.958; payload .859/.967/.977;
\item gain\_all .925/.958/.977; gain\_side .846/.855/.979; gain\_wheel .659/.768/.896.
\end{itemize}
Three of four predictions held; 0.2~m/s$^2$ on ceiling faults scored 0.612, above the predicted 0.60.

\textbf{Probe-ground test.} 30 new robots, 60 new patches, 10 conditions, 18,000 test labels; models fitted on level-dirt probes of the losses test. Decisions:
\begin{itemize}
\item hard start $-$ 0.2~m/s$^2$, varied ground: $+0.147$ [$+0.096$, $+0.205$], holds;
\item hard start (varied) $-$ specifications: $+0.262$ [$+0.216$, $+0.301$], holds;
\item hard start, level $-$ varied: $+0.104$ [$+0.070$, $+0.141$], robustness not shown (rule: upper end below 0.10).
\end{itemize}
Level-dirt reference on the same robots: hard start 0.865, 0.2~m/s$^2$ 0.652. By the faulted condition's probe surface (hard start varied / level): wet .874/.953, dirt .797/.916, rubber .695/.928. Each condition against healthy (0.2 / 2.0 / hard varied / hard level):
\begin{itemize}
\item weak\_all .553/.745/.774/.905; weak\_side .507/.749/.769/.899; dead\_wheel .739/.860/.726/.917; dead\_axle .659/.910/.869/.979;
\item worn\_tires .485/.742/.792/.889; payload .694/.727/.941/.979;
\item gain\_all .671/.788/.903/.968; gain\_side .730/.797/.888/.981; gain\_wheel .628/.607/.665/.860.
\end{itemize}
Three of four predictions held; the gentle start lost less than the hard start ($+0.038$, $-0.004$ to $+0.091$).

\textbf{Controller test.} 30 new robots, 60 new patches, 10 conditions, 18,000 test labels; fitting labels (28,250 lanes) redone with the controller; test pass rate 0.226. All three decisions held:
\begin{itemize}
\item hard start $-$ 0.2~m/s$^2$, all 10: $+0.186$ [$+0.135$, $+0.238$];
\item hard start $-$ 0.2~m/s$^2$, healthy + ceiling: $+0.270$ [$+0.128$, $+0.411$];
\item 0.2~m/s$^2$ with current $-$ without, healthy + gain: $+0.157$ [$+0.050$, $+0.257$].
\end{itemize}
By group (0.2 / 2.0 / hard start / drive-off): ceiling .528/.740/.798/.810; gain .679/.742/.764/.764. Pooled AUROC: hard start 0.908, 0.2~m/s$^2$ 0.901, specifications 0.895. Each condition against healthy (0.2 / 2.0 / hard start):
\begin{itemize}
\item weak\_all .509/.711/.811; weak\_side .524/.777/.787; dead\_wheel .677/.881/.836; dead\_axle .707/.924/.916;
\item worn\_tires .539/.929/.890; payload .684/.772/.799;
\item gain\_all .729/.774/.786; gain\_side .742/.800/.867; gain\_wheel .644/.658/.676.
\end{itemize}
Three of four predictions held; the hard start (0.820) and drive-off (0.807) fell more than 0.05 below the losses test.

\textbf{Probe-context test.} 30 new robots, 60 new patches, 10 conditions, 18,000 test labels; pass rate 0.439; fitting labels from the losses test. Within-robot ranking on all 10: specifications 0.501; 0.2~m/s$^2$ 0.584 (with context 0.607, level probes 0.608); hard start told nothing 0.747, varied fit 0.799, plus slope 0.820, plus slope and surface 0.852, level probes 0.850. Decisions:
\begin{itemize}
\item context $-$ told nothing: $+0.105$ [$+0.066$, $+0.147$] (held);
\item level $-$ context: $-0.002$ [$-0.023$, $+0.016$] (recovers most: upper end below 0.05);
\item slope $-$ varied fit: $+0.021$ [$-0.005$, $+0.046$] (not shown).
\end{itemize}
Reported: varied fit $-$ told nothing $+0.052$ [$+0.023$, $+0.085$]; context $-$ slope $+0.032$ [$+0.003$, $+0.070$]; hard start $-$ 0.2~m/s$^2$, both with context, $+0.245$ [$+0.190$, $+0.293$]; level $-$ told nothing $+0.102$ [$+0.059$, $+0.149$]. Worn tyres against healthy: slope only .714, context .914. By the faulted condition's probe surface (told nothing / context / level): wet .881/.922/.917, dirt .855/.932/.955, rubber .794/.919/.953. Three of five predictions held.

\textbf{Sensor check} (descriptive). Losses-test models retrained with driver-like current. Hard start 0.878 against 0.879 raw ($-0.001$ [$-0.007$, $+0.004$]); hard start $-$ 0.2~m/s$^2$ $+0.274$ [$+0.213$, $+0.336$], healthy + ceiling $+0.444$ [$+0.345$, $+0.551$]; at 0.2~m/s$^2$, current $-$ speed only on healthy + gain $+0.411$ [$+0.299$, $+0.513$]. All four expectations were met.

\textbf{Surface-estimate test.} 30 new robots, 60 new patches, 10 conditions, 18,000 test labels; pass rate 0.336; fitting labels from the losses test, training probes from the probe-context test. Within-robot ranking on all 10: specifications 0.501; 0.2~m/s$^2$ with slope and 90\% classifier 0.627; hard start told nothing 0.765, slope 0.852, slope + 70\% classifier 0.851, slope + 90\% classifier 0.868 (fitted on true friction instead: 0.876), slope + true friction 0.884, level probes 0.893. Decisions:
\begin{itemize}
\item 90\% classifier $-$ slope: $+0.016$ [$+0.002$, $+0.030$] (held);
\item true friction $-$ 90\% classifier: $+0.016$ [$+0.000$, $+0.034$] (not shown: upper end above 0.03);
\item hard start $-$ 0.2~m/s$^2$, both with the 90\% classifier: $+0.241$ [$+0.185$, $+0.296$] (held).
\end{itemize}
Reported: 70\% classifier $-$ slope $-0.000$ [$-0.010$, $+0.009$]; 90\% $-$ 70\% $+0.017$ [$+0.007$, $+0.027$]; level $-$ 90\% $+0.025$ [$-0.002$, $+0.052$]; true friction $-$ slope $+0.033$ [$+0.011$, $+0.053$]. Worn tyres against healthy: slope .881, 70\% .900, 90\% .940, true .967. Four of seven predictions held.

\textbf{Simpler baselines.} See Table~\ref{tab:sbase} and the two result files in \texttt{earlier\_\allowbreak results/\allowbreak }: \texttt{RESULT\_\allowbreak BASELINES\_\allowbreak PHYSICS.md} and \texttt{RESULT\_\allowbreak BASELINES\_\allowbreak GEOMETRY.md}.

\textbf{CAT comparison.} See Table~\ref{tab:scat} and \texttt{RESULT\_\allowbreak CAT.md}; the rebuild's design choices are listed in \texttt{rules/\allowbreak FROZEN\_\allowbreak CAT.md}.

\section{Full results: approach speed}
Minimum-speed accuracy / too-slow rate, means of 5 seeds.

\begin{table}[H]
\centering\small
\caption{Approach-speed tests. ``True factors'' is told the fault, an upper reference.}
\begin{tabular}{llrrrr}
\toprule
Test & Method & All & Healthy & Weak all & Third \\
\midrule
First (steps, ramps, gaps) & Specifications & .730/.144 & .699/.081 & .751/.170 & gain .738/.182 \\
 & Hard start & .755/.088 & .735/.096 & .782/.090 & gain .748/.080 \\
 & Hard start, no speed & .717/.128 & .699/.149 & .729/.134 & gain .722/.103 \\
\midrule
Steps only & Specifications & .800/.116 & .812/.018 & .796/.163 & gain .793/.168 \\
 & Hard start & .870/.058 & .861/.052 & .886/.061 & gain .863/.062 \\
 & Hard start, no speed & .593/.271 & .642/.236 & .573/.294 & gain .565/.284 \\
\midrule
Torque-speed, true geometry & Specifications & .722/.154 & .729/.107 & .699/.214 & battery .738/.140 \\
 & Hard start & .718/.117 & .717/.129 & .749/.072 & battery .688/.150 \\
 & Hard start, no speed & .595/.229 & .572/.261 & .588/.198 & battery .624/.228 \\
 & True factors & .733/.130 & .703/.172 & .761/.091 & battery .736/.126 \\
\midrule
Torque-speed, perceived & Specifications & .730/.137 & .730/.092 & .716/.196 & battery .744/.123 \\
 & Hard start & .712/.170 & .708/.175 & .747/.140 & battery .682/.194 \\
 & Hard start, no speed & .593/.253 & .571/.287 & .588/.220 & battery .620/.251 \\
 & True factors & .755/.118 & .742/.147 & .758/.092 & battery .764/.114 \\
\bottomrule
\end{tabular}
\end{table}

\textbf{Decisions.}
\begin{itemize}
\item \textbf{First test}: neither decision held. Hard start minus specifications on weak\_all was $+0.031$ [$-0.006$, $+0.070$]; the speed input added $+0.044$ [$-0.000$, $+0.090$].
\item \textbf{Steps only}: all three held, namely $+0.090$ [$+0.037$, $+0.147$], $+0.266$ [$+0.190$, $+0.355$], and too-slow $-0.102$ [$-0.156$, $-0.048$].
\item \textbf{Torque-speed}:
\begin{itemize}
\item accuracy was not shown on low battery ($-0.050$ [$-0.122$, $+0.013$]) or on weak\_all ($+0.050$ [$-0.013$, $+0.123$]);
\item too-slow on weak\_all plus low battery was $-0.066$ [$-0.124$, $-0.011$];
\item speed input $+0.124$ [$+0.051$, $+0.194$].
\end{itemize}
\item \textbf{Perceived check}:
\begin{itemize}
\item too-slow $+0.007$ [$-0.023$, $+0.047$], so it did not survive;
\item speed input $+0.119$ [$+0.041$, $+0.205$], which survived.
\end{itemize}
\end{itemize}

In the steps-only and torque-speed tests, every model with speed input predicted steps taller than one wheel radius with an accuracy of 0.94--0.99, so the differences between methods came from steps below one radius.

\section{Later checks, first group}\label{sec:revision}
Run after the tests, on the stored scores of the losses test (script \texttt{review\_\allowbreak checks.py}, output \texttt{review\_\allowbreak checks.txt}); descriptive.
\begin{itemize}
\item \textbf{Bootstrap with seeds.} 2,000 resamples over robots, patches and training seeds, plug-in estimates. Hard start minus 0.2~m/s$^2$: all conditions $+0.269$ ($+0.204$ to $+0.337$), ceiling $+0.437$ ($+0.318$ to $+0.556$), gain $+0.090$ ($+0.037$ to $+0.154$); current at 0.2~m/s$^2$ on gain faults $+0.409$ ($+0.285$ to $+0.536$); hard start minus drive-off $-0.004$ ($-0.020$ to $+0.011$). All bootstrap $p<0.001$ except the drive-off.
\item \textbf{Relative acceleration.} Each robot's gentle starts binned by commanded acceleration over the weak-all robot's own hard-start acceleration (median 2.19~m/s$^2$; healthy 4.41). Ceiling-fault ranking: 0.542 below 0.25 (47 robot-probe entries), 0.600 at 0.25--0.5 (26), 0.675 at 0.5--1 (20), 0.912 at or above 1 (27); hard start 0.951. Share of weak-all robots already at their limit: 0.17 at 0.5, 0.30 at 1.0 and 0.43 at 2.0~m/s$^2$.
\item \textbf{Faulted robots only.} Pooled AUROC / false-go / false-stop on the nine fault conditions: specifications 0.933 / 0.086 / 0.232, 0.2~m/s$^2$ 0.944 / 0.090 / 0.200, 2.0~m/s$^2$ 0.947 / 0.074 / 0.230, drive-off 0.949 / 0.073 / 0.214, hard start 0.954 / 0.073 / 0.203. Ceiling faults only: false-go 0.081, 0.112 and 0.076 for specifications, 0.2~m/s$^2$ and the hard start.
\item \textbf{Grip-limited starts.} 14 of 30 test robots have drive force above the probe floor's friction (0.6). Ceiling-fault ranking, hard start against 0.2~m/s$^2$: 0.957 against 0.519 for those robots, 0.945 against 0.508 for the rest.
\item \textbf{Drive-off in every test.} All-condition hard start minus drive-off: R5 $-0.002$ ($-0.017$ to $+0.011$), gentle-start test $+0.007$, gain test $-0.003$, losses $-0.004$, torque-speed $-0.019$ ($-0.039$ to $+0.001$), unseen $+0.014$, second physics $-0.003$, probe ground $+0.010$, PI controller $+0.012$; every interval inside $\pm0.04$.
\end{itemize}

\section{Later checks, second group}\label{sec:revision2}
Run after the tests on the losses test unless stated (script \texttt{review\_\allowbreak checks2.py} with output \texttt{review\_\allowbreak checks2.txt}, and script \texttt{baseline\_\allowbreak sysid.py} with logs \texttt{sysid\_\allowbreak eval\_\allowbreak *}); descriptive. Intervals: 1000 resamples over robots, patches and seeds unless stated. The ``ceiling'' group is healthy, weak all and weak side throughout; dead wheel and dead axle are reported separately. In the code the hard start is called \texttt{launch} and the drive-off \texttt{passive}.
\begin{itemize}
\item \textbf{Traversal label.} Straight drive at 0.5~m/s from 0.6~m before the obstacle; pass when all wheels clear the goal line within 20~s without tipping (body up-axis $<0.2$), drifting more than 1.3~m sideways or falling below $-1$~m. Isaac Sim's default PhysX solver settings at 120~Hz.
\item \textbf{Relative acceleration with intervals.} Ceiling ranking per bin of commanded over measured weak-all acceleration (300 resamples): 0.542 [0.409, 0.666], 0.600 [0.461, 0.742], 0.675 [0.538, 0.770], 0.912 [0.827, 0.970]. Over the true limit $g\min(s f, 0.6)$: 0.555, 0.615, 0.777, 0.935. Weak factor 0.3--0.5: 0.464, 0.496, 0.713, 0.920; 0.5--0.7: 0.580, 0.674, 0.600, 0.894. Same 10 robots, starts at or above the limit minus starts below half of it: $+0.335$ [$+0.147$, $+0.550$].
\item \textbf{Operational metrics with intervals, faulted conditions.} AUROC hard start minus specifications $+0.021$ [$+0.010$, $+0.035$], minus 0.2~m/s$^2$ $+0.010$ [$+0.002$, $+0.020$]. False-go at logit 0: minus specifications $-0.012$ [$-0.033$, $+0.005$], minus 0.2~m/s$^2$ $-0.017$ [$-0.035$, $-0.001$]; ceiling faults $-0.036$ [$-0.068$, $-0.010$] against 0.2~m/s$^2$. At matched false-stop 0.20: specifications 0.104, 0.2~m/s$^2$ 0.090, drive-off 0.080, hard start 0.073; hard start minus specifications $-0.031$ [$-0.065$, $-0.009$].
\item \textbf{Grip split with intervals} (ceiling, hard minus 0.2~m/s$^2$; 500 resamples): grip-limited $+0.438$ [$+0.293$, $+0.600$], torque-limited $+0.437$ [$+0.284$, $+0.616$].
\item \textbf{By terrain} (all conditions, hard minus 0.2~m/s$^2$): ramps $+0.299$ [$+0.219$, $+0.384$], steps $+0.246$ [$+0.172$, $+0.334$], rough $+0.240$ [$+0.142$, $+0.323$], gaps $+0.079$ [$-0.123$, $+0.238$] (13 cases); vegetation and flat patches never changed with condition.
\item \textbf{Training range.} 22 of 30 test robots lie outside the training range of radius, mass or strength: lead $+0.266$ [$+0.192$, $+0.346$]; inside (8) $+0.278$ [$+0.141$, $+0.421$].
\item \textbf{Per condition.} Seed SD of the per-condition entries: at most 0.065 (0.2~m/s$^2$), 0.047 (2.0), 0.023 (hard start), 0.023 (drive-off). Unweighted mean over the nine conditions: 0.695, 0.885, 0.946, 0.956; hard minus 0.2~m/s$^2$ $+0.251$ [$+0.188$, $+0.322$].
\item \textbf{Probe readings.} Healthy hard starts all reached speed; peak slip (against rim speed above 0.05~m/s) median 0.91, above 0.5 in 97\%; lateral drift at most 0.017~m over all conditions. Peak pitch, logged in the physical-motor test (660 hard starts): median 3.4$^\circ$, 95th percentile 5.7$^\circ$, maximum 7.4$^\circ$ (\texttt{r20\_\allowbreak pitch.txt}).
\item \textbf{Relative-to-limit curve on three other test sets} (\texttt{review\_\allowbreak checks4.py}, \texttt{review\_\allowbreak checks4.txt}). Same binning as above (measured weak-all hard-start acceleration as the limit), on the torque-speed (R13), cylinder-wheel (R15) and PI-controller (R17) test sets, each with its own robots and patches; seeds averaged; 500 draws over robots and patches within each set. Bins $<0.25$, 0.25--0.5, 0.5--1, $\ge1$. R13: 0.461, 0.584, 0.504, 0.945 [0.846, 0.997]. R15: 0.537, 0.541, 0.704, 0.900 [0.846, 0.941]. R17: 0.468, 0.589, 0.666, 0.925 [0.791, 0.991]. Pooled (n = 114, 72, 72, 102 robot-probe entries): 0.480 [0.398, 0.552], 0.572, 0.641, 0.914 [0.865, 0.947]. Same robots, at or above the limit minus below half: R13 $+0.414$ (11 robots), R15 $+0.321$ (10), R17 $+0.332$ (15), pooled $+0.351$ [$+0.236$, $+0.464$] (36).
\item \textbf{Frozen and seed-resampled main-test numbers.} The frozen evaluation of the main test (\texttt{eval\_\allowbreak r8.log}) gave $+0.268$ [$+0.206$, $+0.332$] over robots and patches; the seed-resampled value is $+0.269$ [$+0.204$, $+0.337$] (\texttt{review\_\allowbreak checks.txt}). The frozen decision used the former.
\item \textbf{Operational metrics against both references.} False-go at logit 0, hard start minus specifications $-0.012$ [$-0.033$, $+0.005$], minus 0.2~m/s$^2$ $-0.017$ [$-0.035$, $-0.001$]. At matched false-stop 0.20, minus specifications $-0.031$ [$-0.065$, $-0.009$], minus 0.2~m/s$^2$ $-0.017$ [$-0.041$, $+0.000$].
\item \textbf{Timestep} (\texttt{dt\_\allowbreak compare.py}, \texttt{dt\_\allowbreak check.txt}). Test shards 0--5 of the losses test (2,574 lanes) and all its hard-start probes (550) rerun at 240~Hz. Labels agreed in 97.7\% (pass rate 0.349 at 120~Hz, 0.359 at 240~Hz; 43 lanes changed to pass, 17 to fail). Probe readings: time to speed $r=1.000$ (median difference 0.008~s), distance $r=1.000$, mean slip $r=0.986$, per-wheel current $r=0.987$; within-robot order of conditions by time to speed kept in 97.2\% of 2,392 pairs. Peak slip is saturated (above 0.5 in 97.5\% and 99.8\% of starts) and correlates weakly ($r=0.30$).
\item \textbf{Online adaptation} (\texttt{review\_\allowbreak checks3.py}). Per robot and condition, one logit offset fitted (Newton, light prior) to the outcomes on $k$ random patches already driven; ranking on the remaining patches, 20 draws $\times$ 5 seeds. Specifications: 0.500, 0.535, 0.630, 0.686, 0.768, 0.836 for $k=0,1,3,5,10,20$; 0.2~m/s$^2$: 0.610 to 0.837; hard start: 0.879 to 0.857. Failed traversals while gaining that experience, per faulted robot-condition: 0, 0.73, 1.83, 3.21, 6.10, 12.48.
\item \textbf{Route choice.} From 3 random patches, take the highest-scored (2000 draws per robot-condition); failures per 100 choices on faulted conditions: random 64.5, specifications 32.8, 0.2~m/s$^2$ 32.1, drive-off 32.4, hard start 31.9, perfect knowledge 28.5; ceiling faults 65.1, 34.0, 33.4, 33.5, 33.0, 29.7. Most failures come from terrain no robot can cross, so route choice differs little between methods.
\item \textbf{Identified physics.} Drive force per true weight from one start: measured acceleration when torque-limited (acceleration below $0.55g$); otherwise scaled by unused current; for the 0.2~m/s$^2$ start, strength times the ratio of expected healthy current (acceleration term plus prior loss 0.109) to measured current, minus the loss. Dead-wheel share from current; traction capped at 0.6 times the share of live wheels. The four quasi-static limits of the physics baseline, unfitted or with 8 fitted numbers. Ranking / AUROC, fitted, losses / unseen-fault / second-physics sets: hard start .885/.792, .856/.847, .876/.849; 0.2~m/s$^2$ .581/.745, .520/.815, .598/.823. Hard minus 0.2~m/s$^2$ (500 resamples over robots and patches): $+0.304$ [$+0.246$, $+0.367$], $+0.336$ [$+0.276$, $+0.410$], $+0.278$ [$+0.195$, $+0.363$]; healthy plus unseen faults $+0.278$ [$+0.114$, $+0.456$]. Learned minus identified, hard start: $-0.006$ [$-0.033$, $+0.029$], $-0.001$ [$-0.038$, $+0.026$], $+0.039$ [$+0.008$, $+0.081$]. On the losses set the 0.2~m/s$^2$ identification ranked ceiling faults at 0.469 and gain faults at 0.629.
\item \textbf{CAT decisions as frozen.} Decision 1 (healthy AUROC, $\pm0.02$ margin): unclear. Decision 2: the hard start adds to the rebuild. Decision 3: simple model ahead on ranking and AUROC, narrowly.
\item \textbf{Unseen faults as frozen.} Decision 2 of \texttt{FROZEN\_\allowbreak R14} (hard minus 0.2~m/s$^2$, healthy plus unseen): $+0.086$ [$-0.050$, $+0.206$], not shown.
\end{itemize}

\section{Frozen test: physical motor, battery sag and soft ground}\label{sec:r20}
Rule file \texttt{FROZEN\_\allowbreak R20.md} (sha256 \texttt{f4dbc7d3\ldots}), written before any test robot or patch was rendered; code \texttt{label.py {-}{-}r20}, the R20 block of \texttt{common.py}, \texttt{train\_\allowbreak r20.py}, \texttt{evaluate\_\allowbreak r20.py}; log \texttt{RESULT\_\allowbreak R20\_\allowbreak eval.log}. Evaluated once.
\begin{itemize}
\item \textbf{Physics.} Torque-speed curve as in the torque-speed test. A gain fault scales torque per amp and back-EMF together: stall torque $\times g$, free speed $/g$. Peak current 1.5--2.0 times continuous, published with its duration (2--5~s), which sets an $I^2t$ heat budget $H_\text{cap}=(\text{peak}^2-1)\,t_\text{peak}$; heat rises by $i^2-c^2$ per second, and at the budget the current limit falls to continuous until heat halves. Current per wheel is estimated at 30~Hz from chassis demand. Supply $v=v_\text{oc}-\rho\cdot\text{sag}\cdot\bar\imath$, clipped to 0.3--1, with hidden $\rho$ 0.03--0.08, scaling stall torque and free speed. Soft ground on about 30\% of flat, ramp and rough patches (9 of 60 test patches), fixed by patch id: extra joint resistance $cWr$ per wheel, $c=0.06\,(W/50\,\text{N})^{1/3}(0.15\,\text{m}/r)^{1/2}$, clipped to 0.02--0.25, absent from depth and the probe floor.
\item \textbf{Conditions (12).} The ten main ones with physical gain faults; low battery sag ($v_\text{oc}$ 0.6--0.8, sag 2--4); thermal (continuous current $\times$0.5--0.75, heat budget $\times$0.1--0.3).
\item \textbf{Sets.} 30 new robots, 60 new patches, 21,600 test labels (pass rate 0.361); fitting labels 33,900. Specifications add log peak ratio and log peak duration.
\item \textbf{Ranking} (mean $\pm$ seed SD; specifications, 0.2~m/s$^2$ speed only, 0.2, 2.0, drive-off, hard start). All 12: .500, .502, .604, .832, .902, .886. Ceiling: .500, .535, .473, .666, .897, .879. Gain: .500, .507, .747, .840, .891, .892. Battery sag: .504, .428, .428, .596, .748, .688. Thermal: .500, .525, .460, .495, .495, .445. Soft patches: .500, .484, .610, .879, .929, .915. Firm patches: .499, .508, .602, .817, .893, .877. Pooled AUROC on all 12: 0.931 (specifications) to 0.945 (hard start).
\item \textbf{Decisions} (500 paired resamples over robots and patches). D1 all, hard minus 0.2: $+0.282$ [$+0.224$, $+0.331$], held. D2 ceiling: $+0.406$ [$+0.249$, $+0.542$], held. D3 gain, 0.2 with current minus speed only: $+0.241$ [$+0.140$, $+0.326$], held. D4 drive-off minus hard: $+0.015$ [$+0.002$, $+0.030$], equivalent within $\pm0.05$. D5 battery sag: $+0.260$ [$+0.029$, $+0.522$], held. D6 thermal: $-0.015$ [$-0.252$, $+0.254$], not shown, as predicted. D7 soft patches: $+0.305$ [$+0.230$, $+0.361$], held; the prediction that it would be smaller than on firm patches ($+0.275$ [$+0.208$, $+0.332$]) was wrong.
\item \textbf{Checks.} Thermal, hard start minus specifications: $-0.055$ [$-0.279$, $+0.160$]. Battery sag, current at 0.2 minus speed only: $+0.000$ [$-0.195$, $+0.186$]; sag shows only near peak current.
\end{itemize}

\section{Frozen test: datasheet errors and small faults}\label{sec:r21}
Rule file \texttt{FROZEN\_\allowbreak R21.md} (sha256 \texttt{4033d44a\ldots}; \texttt{FROZEN\_\allowbreak R21.sha} also hashes the code), written before any fitting, probe or test lane was simulated; only a 3-robot smoke run on fitting patches was used to check the code. Code \texttt{label.py {-}{-}r21}, the R21 block of \texttt{common.py}, \texttt{train\_\allowbreak r21.py}, \texttt{evaluate\_\allowbreak r21.py}; log \texttt{RESULT\_\allowbreak R21\_\allowbreak eval.log}. Evaluated once.
\begin{itemize}
\item \textbf{Physics.} As in the physical-motor test. Every robot, training and test, has fixed hidden ratios of true to published mass, rated torque and free speed, each $1\pm$(0.10--0.20) with a random sign. The simulation uses the true values; models see only the published ones. Current is logged relative to the true rating.
\item \textbf{Conditions (18).} The 12 of the physical-motor test, plus six small faults with factor 0.80--0.95: ceiling (all, one side), torque per amp (all, one side, one wheel) and payload of 5--20\% of mass.
\item \textbf{Sets.} 30 new robots, 60 new patches, 32,400 test labels (pass rate 0.475); fitting labels 50,850. Methods and model as in the physical-motor test, 5 seeds each.
\item \textbf{Ranking} (mean; specifications, 0.2~m/s$^2$ speed only, 0.2, 2.0, drive-off, hard start). All 18: .498, .504, .632, .823, .877, .880. The 12 large: .499, .492, .614, .821, .876, .875. Large ceiling: .500, .495, .504, .752, .914, .931. Small ceiling: .505, .535, .537, .563, .549, .522. Small gain: .504, .490, .573, .586, .616, .619. All six small: .502, .511, .535, .574, .575, .584. Small faults changed the outcome in 80 of 1,800 robot-patch cases. Healthy pooled AUROC: .929, .933, .938, .938, .937, .938.
\item \textbf{Decisions} (500 paired resamples over robots and patches). D1 all 18, hard minus 0.2: $+0.249$ [$+0.192$, $+0.322$], held. D2 large ceiling: $+0.427$ [$+0.297$, $+0.558$], held. D3 small ceiling: $-0.014$ [$-0.196$, $+0.198$], not shown. D4 healthy, pooled AUROC, hard minus specifications: $+0.010$ [$-0.000$, $+0.021$], not shown. D5 drive-off minus hard: $-0.003$ [$-0.022$, $+0.012$], equivalent. D6 small gain, 0.2 with current minus speed only: $+0.083$ [$-0.024$, $+0.217$], not shown. D7 small faults, hard minus specifications: $+0.082$ [$-0.028$, $+0.201$], not shown. D1, D2 and D5 were predicted right; D3, D4, D6 and D7 were predicted to hold.
\item \textbf{Checks.} The 12 large conditions, hard minus 0.2: $+0.261$ [$+0.192$, $+0.333$] (physical-motor test: $+0.282$). Small faults, hard minus 0.2: $+0.050$ [$-0.059$, $+0.171$]. Healthy pooled AUROC, 0.2 minus specifications: $+0.009$ [$+0.001$, $+0.019$].
\item \textbf{By fault size} (description). Hard minus specifications on healthy plus small faults: $+0.022$ [$-0.132$, $+0.192$] for 5--12.5\% losses and $+0.096$ [$-0.034$, $+0.262$] for 12.5--20\%.
\end{itemize}

\section{Later check: driver and battery telemetry}\label{sec:tel}
Not frozen; run after R21 on its labels and probes, with no new simulation. Code \texttt{make\_\allowbreak tel.py} (writes \texttt{train\_\allowbreak r21\_\allowbreak tel.py}), \texttt{evaluate\_\allowbreak r21\_\allowbreak tel.py}; log \texttt{RESULT\_\allowbreak R21\_\allowbreak tel.log}.
\begin{itemize}
\item \textbf{Telemetry at rest} (2\% relative noise): mean and lowest configured channel current limit (so ceiling faults, as a lowered limit or derating, are visible), resting pack voltage (the low-battery part of sag) and the continuous-current derating of failed cooling. Nothing about torque per amp, payload, grip, dead wheels, soft ground or datasheet error.
\item \textbf{Models} as in R21, 5 seeds: specifications + telemetry, + telemetry + hard start, + telemetry + 0.2~m/s$^2$ start.
\item \textbf{Ranking} (specifications, telemetry, 0.2, telemetry + 0.2, hard, telemetry + hard). All 18: .498, .612, .632, .720, .880, .887. Telemetry-visible conditions (ceiling, battery sag, thermal, with healthy): .498, .803, .483, .810, .826, .846. Others: .499, .469, .668, .688, .898, .899. Telemetry alone ranks below 0.5 on conditions it cannot see because its noise is fixed per robot and condition; it carries no information there.
\item \textbf{Differences} (500 paired resamples). Telemetry-visible: hard minus telemetry $+0.023$ [$-0.037$, $+0.084$]; telemetry + hard minus hard $+0.020$ [$-0.014$, $+0.064$]. Others: hard minus telemetry $+0.428$ [$+0.356$, $+0.495$]; telemetry + hard minus hard $+0.002$ [$-0.006$, $+0.012$]. All 18: telemetry minus specifications $+0.113$ [$+0.074$, $+0.158$]; telemetry + hard minus hard $+0.006$ [$-0.003$, $+0.019$].
\end{itemize}

\section{Later check: hard start against 2.0~m/s$^2$}\label{sec:h20}
Not frozen. \texttt{work/\allowbreak check\_\allowbreak hard\_\allowbreak vs\_\allowbreak 20.py}, output \texttt{earlier\_\allowbreak results/\allowbreak check\_\allowbreak hard\_\allowbreak vs\_\allowbreak 20.txt}; 1000 paired resamples over robots and patches. Hard minus 2.0~m/s$^2$: physical-motor test, all 12 conditions $+0.055$ [$+0.025$, $+0.085$], healthy + ceiling $+0.213$ [$+0.103$, $+0.343$]; datasheet-error test, all 18 $+0.058$ [$+0.028$, $+0.089$], healthy + large ceiling $+0.179$ [$+0.069$, $+0.316$]. Drive-off minus 2.0~m/s$^2$: $+0.070$ [$+0.044$, $+0.102$] and $+0.055$ [$+0.022$, $+0.087$].

\section{Later check: driver-like sensing}\label{sec:sens}
Not frozen; R21 labels were seen before. Rules and expectations written before the data (\texttt{work/\allowbreak realism/\allowbreak CHECK\_\allowbreak REALISM.md}); code \texttt{work/\allowbreak realism/\allowbreak realism.py}, which patches the frozen \texttt{label.py} in memory, and \texttt{work/\allowbreak realism/\allowbreak train\_\allowbreak x.py}, the frozen \texttt{train\_\allowbreak r21.py} with its paths changed; log \texttt{work/\allowbreak realism/\allowbreak RESULT\_\allowbreak SENS.log}. 500 paired resamples over robots and patches.
\begin{itemize}
\item \textbf{Sensor.} On top of a 50~ms moving mean read at 50~Hz, each current reading is delayed, offset by a fixed amount per wheel (the same for every start of that robot), given white noise and rounded to a step. Time to speed is read at a fixed rate with a delay, and the start window closes when the logger sees the robot at speed. Driver level: 40~ms, 3\% of rated, 3\%, 1\% steps, speed at 50~Hz 40~ms late. Harsh level: 100~ms, 10\%, 10\%, 5\% steps, speed at 20~Hz 100~ms late. Training adds its usual noise on top.
\item \textbf{Ranking} (hard, 0.2, 2.0~m/s$^2$), all 18: exact .880, .632, .823; driver .873, .631, .837; harsh .857, .589, .763.
\item \textbf{Differences.} Driver: hard $-$ 0.2 $+0.242$ [$+0.185$, $+0.308$], healthy + large ceiling $+0.420$ [$+0.279$, $+0.551$]; driver $-$ exact hard start $-0.007$ [$-0.017$, $-0.001$]; hard $-$ 2.0 $+0.037$ [$+0.012$, $+0.063$]. Harsh: hard $-$ 0.2 $+0.267$ [$+0.206$, $+0.332$]; hard $-$ 2.0 $+0.094$ [$+0.049$, $+0.136$]; harsh $-$ exact hard start $-0.024$ [$-0.038$, $-0.012$]. All four expectations were met.
\end{itemize}

\section{Later check: softer contacts}\label{sec:soft}
Not frozen; rules and expectations in \texttt{work/\allowbreak realism/\allowbreak CHECK\_\allowbreak REALISM.md}, written before the data; log \texttt{work/\allowbreak realism/\allowbreak RESULT\_\allowbreak SOFT.log}. Every physics material gets a PhysX compliant contact as an acceleration spring, stiffness $9.81/0.002$~s$^{-2}$ (about 2~mm static sink) and damping ratio 1. A smoke run on training robots chose 2~mm: 0.5, 1 and 2~mm kept every robot reaching speed (current correlation 0.993--0.997 with rigid), while 5~mm acted like deep sand for small wheels (36 of 54 reached speed). The probes, all 108 fitting shards and all 69 test shards were rerun with the same robots, patches, faults and seeds as R21, and 20 models (four probes, five seeds) were retrained. 500 paired resamples over robots and patches.
\begin{itemize}
\item \textbf{Ranking} (spec, hard, 0.2, 2.0~m/s$^2$), all 18: soft .500, .901, .622, .823; rigid .498, .880, .632, .823.
\item \textbf{Differences.} Hard $-$ 0.2: $+0.280$ [$+0.216$, $+0.345$], healthy + large ceiling $+0.472$ [$+0.356$, $+0.585$]; hard $-$ 2.0: $+0.078$ [$+0.036$, $+0.128$], large ceiling $+0.147$ [$+0.047$, $+0.279$]; hard $-$ spec: $+0.402$ [$+0.363$, $+0.434$]. All three expectations were met.
\end{itemize}

\section{Later check: grip that falls with sliding}\label{sec:slip}
Not frozen; rules and expectations in \texttt{work/\allowbreak realism/\allowbreak CHECK\_\allowbreak SLIP.md}, written and hashed before the data; log \texttt{work/\allowbreak realism/\allowbreak RESULT\_\allowbreak SLIP.log}. Every physics material's dynamic friction is set to 0.75 of its static friction, so a sliding wheel loses a quarter of its grip; contact stays rigid. A fallback to 0.85 was fixed in advance in case fewer than 90\% of smoke-run robots reached speed; all reached it, so 0.75 was kept. The probes, all 108 fitting shards and all 69 test shards were rerun with the same robots, patches, faults and seeds as R21, and 20 models were retrained. Label pass rate fell from 0.475 to 0.442. 500 paired resamples over robots and patches.
\begin{itemize}
\item \textbf{Ranking} (spec, hard, 0.2, 2.0~m/s$^2$), all 18: slip .502, .873, .632, .842; rigid .498, .880, .632, .823.
\item \textbf{Differences.} Hard $-$ 0.2: $+0.241$ [$+0.192$, $+0.297$], healthy + large ceiling $+0.362$ [$+0.229$, $+0.470$]; hard $-$ 2.0: $+0.031$ [$+0.008$, $+0.055$], large ceiling $+0.078$ [$-0.038$, $+0.221$]; hard $-$ spec: $+0.370$ [$+0.324$, $+0.406$]. All three expectations were met; the lead over 2.0~m/s$^2$ narrowed, as expected, because the hard start slips most.
\end{itemize}

\section{Every frozen decision}\label{sec:decisions}
Tables~\ref{tab:decisions} and~\ref{tab:decisions2} list all 51 decisions of the 16 frozen tests run after development, with the rule as frozen and the outcome. 30 held, 2 were equivalent, 14 were not shown (3 of them predicted not shown), 1 was unclear, the CAT comparison's third decision found the simple model ahead, and R6, R7 and R8 each had one decision with alternative outcomes (rule 2 in each). The five development tests (FROZEN, DAMAGE, HILL, LAUNCH, R5) are described in the history table; their rules are in \texttt{rules/\allowbreak }. Prediction counts marked ``c'' were counted from the result files' itemised lists.
\input{decision_table.tex}
\clearpage

%% file: decision_table.tex
\begin{table}[!ht]
\centering\small
\setlength{\tabcolsep}{2pt}
\caption{Every frozen decision (part 1/2). Within-robot ranking unless stated; each result is first minus second with its paired 95\% bootstrap interval, copied from the result file or log. L: hard start (\texttt{launch}); G: 0.2~m/s$^2$ start (\texttt{gentle\_02}); S: G with speed only; L$_{\mathrm{ns}}$: L without speed input; acc.: min-speed accuracy. Test column: predictions right/total for the whole test, as stated in the result file (c: counted from the result file's list, no total stated; --: not stated). ``pred.'': whether the prediction for that decision was right, as stated in the result file. R6--R8 each have one decision with ordered rules; their logs give intervals only.}
\label{tab:decisions}
\fontsize{7.2}{8.1}\selectfont\begin{tabular}{p{1.35cm}p{0.55cm}p{3.45cm}p{2.35cm}p{3.7cm}p{3.7cm}}
\toprule
Test & \# & Comparison & Rule & Result & Outcome \\
\midrule
R6 (--) & 1--2 & L $-$ G, all 7 conditions & 1 gentle enough: not $>0$; 2 hard start needed: $>0$ & $+0.283$ [$+0.207$, $+0.367$] & Rule 2, hard start needed (verdict from FROZEN\_R7.md) \\
\midrule
R7 (--) & 1--3 & L $-$ G and G $-$ S, healthy + gain faults & 1: L$-$G not $>0$; 2: both $>0$; 3: L$-$G $>0$ only & L$-$G $+0.170$ [$+0.110$, $+0.234$]; G$-$S $+0.288$ [$+0.184$, $+0.397$] & Rule 2 by the logged intervals (no verdict stated) \\
\midrule
R8 (--) & 1--3 & L $-$ G, all 10 and healthy + ceiling & 1: all 10 not $>0$; 2: $>0$ on both; 3: all 10 only & all 10 $+0.268$ [$+0.206$, $+0.332$]; ceiling $+0.433$ [$+0.336$, $+0.548$] & Rule 2 by the logged intervals (no verdict stated); rule 2 predicted \\
\midrule
CAT (4/6\,c) & 1 & cat\_spec $-$ spec, pooled AUROC, healthy & $<0$ simple wins; inside $\pm0.02$ matches; $>0$ heavy ahead; else unclear & $-0.040$ [$-0.106$, $+0.016$] & Unclear; pred.\ (heavy ahead) wrong \\
 & 2 & cat\_launch $-$ cat\_spec, all 10 & $>0$ & $+0.364$ [$+0.318$, $+0.409$] & Held (adds); pred.\ right \\
 & 3 & L $-$ cat\_launch, all 10, AUROC; ranking & labels of 1; ranking $>0$, $<0$ or includes 0 & AUROC $+0.047$ [$+0.002$, $+0.105$]; ranking $+0.021$ [$+0.001$, $+0.039$] & Simple ahead on both, narrowly; pred.\ (close on ranking) right \\
\midrule
RUNUP (0/4) & 1 & L $-$ spec, acc., weak\_all & $>0$ & $+0.031$ [$-0.006$, $+0.070$] & Not shown; pred.\ wrong \\
 & 2 & L $-$ L$_{\mathrm{ns}}$, acc., healthy + weak\_all & $>0$ & $+0.044$ [$-0.000$, $+0.090$] & Not shown; pred.\ wrong \\
\midrule
RUNUP\_ STEPS (3/4) & 1 & L $-$ spec, acc., weak\_all & $>0$ & $+0.090$ [$+0.037$, $+0.147$] & Held; pred.\ (not held) wrong \\
 & 2 & L $-$ L$_{\mathrm{ns}}$, acc., healthy + weak\_all & $>0$ & $+0.266$ [$+0.190$, $+0.355$] & Held; pred.\ right \\
 & 3 & L $-$ spec, too-slow rate, weak\_all & $<0$ & $-0.102$ [$-0.156$, $-0.048$] & Held; pred.\ right \\
\midrule
TSPEED (2/5\,c, 1 undefined) & 1 & L $-$ spec, acc., low\_battery & $>0$ & $-0.050$ [$-0.122$, $+0.013$] & Not shown; pred.\ wrong \\
 & 2 & L $-$ spec, acc., weak\_all & $>0$ & $+0.050$ [$-0.013$, $+0.123$] & Not shown; pred.\ wrong \\
 & 3 & L $-$ spec, too-slow, weak\_all + low\_battery & $<0$ & $-0.066$ [$-0.124$, $-0.011$] & Held; pred.\ right \\
 & 4 & L $-$ L$_{\mathrm{ns}}$, acc., all 3 conditions & $>0$ & $+0.124$ [$+0.051$, $+0.194$] & Held; pred.\ right \\
\bottomrule
\end{tabular}
\end{table}

\begin{table}[!ht]
\centering\small
\setlength{\tabcolsep}{2pt}
\caption{Every frozen decision (part 2/2). Notation as in Table~\ref{tab:decisions}. R20's verdicts and prediction judgements are from Section~\ref{sec:r20}; its log gives intervals only.}
\label{tab:decisions2}
\fontsize{7.2}{8.1}\selectfont\begin{tabular}{p{1.35cm}p{0.55cm}p{3.45cm}p{2.35cm}p{3.7cm}p{3.7cm}}
\toprule
Test & \# & Comparison & Rule & Result & Outcome \\
\midrule
R13 (3/4\,c) & 1 & L $-$ G, all 11 & $>0$ & $+0.227$ [$+0.177$, $+0.278$] & Held; ``all four hold'' wrong (D3) \\
 & 2 & L $-$ G, healthy + ceiling & $>0$ & $+0.435$ [$+0.326$, $+0.535$] & Held; as D1 \\
 & 3 & L $-$ spec, healthy + low\_battery & $>0$ & $+0.188$ [$-0.025$, $+0.392$] & Not shown; pred.\ wrong \\
 & 4 & L $-$ G, healthy + low\_battery & $>0$ & $+0.330$ [$+0.071$, $+0.583$] & Held; as D1 \\
\midrule
R14 (4/5) & 1 & L $-$ spec, healthy + unseen & $>0$ ($\ge30$ cases) & $+0.209$ [$+0.066$, $+0.339$] & Held; pred.\ right \\
 & 2 & L $-$ G, healthy + unseen & $>0$ ($\ge30$ cases) & $+0.086$ [$-0.050$, $+0.206$] & Not shown; pred.\ (not shown) right \\
 & 3 & L $-$ G, all 13 & $>0$ & $+0.267$ [$+0.207$, $+0.320$] & Held; pred.\ right \\
\midrule
R15 (3/4) & 1 & L $-$ G, all 10 & $>0$ & $+0.241$ [$+0.180$, $+0.303$] & Held; pred.\ right \\
 & 2 & L $-$ G, healthy + ceiling & $>0$ & $+0.330$ [$+0.199$, $+0.459$] & Held; pred.\ right \\
 & 3 & G $-$ S, healthy + gain & $>0$ & $+0.204$ [$+0.114$, $+0.309$] & Held; pred.\ right \\
\midrule
R16 (3/4) & 1 & L $-$ G, varied ground, all 10 & $>0$ & $+0.147$ [$+0.096$, $+0.205$] & Held; pred.\ right \\
 & 2 & L (varied) $-$ spec, all 10 & $>0$ & $+0.262$ [$+0.216$, $+0.301$] & Held; pred.\ right \\
 & 3 & L level $-$ L varied, all 10 & robust if upper end $<0.10$ & $+0.104$ [$+0.070$, $+0.141$] & Not shown; pred.\ (not shown) right \\
\midrule
R17 (3/4) & 1 & L $-$ G, all 10 & $>0$ & $+0.186$ [$+0.135$, $+0.238$] & Held; pred.\ right \\
 & 2 & L $-$ G, healthy + ceiling & $>0$ & $+0.270$ [$+0.128$, $+0.411$] & Held; pred.\ right \\
 & 3 & G $-$ S, healthy + gain & $>0$ & $+0.157$ [$+0.050$, $+0.257$] & Held; pred.\ right \\
\midrule
R18 (3/5\,c) & 1 & L ctx $-$ L, all 10 & $>0$ & $+0.105$ [$+0.066$, $+0.147$] & Held; pred.\ right \\
 & 2 & L level $-$ L ctx, all 10 & upper end $<0.05$ & $-0.002$ [$-0.023$, $+0.016$] & Held (recovers whole loss); pred.\ (not shown) wrong \\
 & 3 & L slope $-$ L varied fit, all 10 & $>0$ & $+0.021$ [$-0.005$, $+0.046$] & Not shown; pred.\ wrong \\
\midrule
R19 (4/7) & 1 & L cls90 $-$ L slope, all 10 & $>0$ & $+0.016$ [$+0.002$, $+0.030$] & Held; pred.\ (not shown) wrong \\
 & 2 & L ctx $-$ L cls90, all 10 & upper end $<0.03$ & $+0.016$ [$+0.000$, $+0.034$] & Not shown; pred.\ wrong \\
 & 3 & L cls90 $-$ G cls90, all 10 & $>0$ & $+0.241$ [$+0.185$, $+0.296$] & Held; pred.\ right \\
\midrule
R20 (--) & D1 & L $-$ G, all 12 & $>0$ & $+0.282$ [$+0.224$, $+0.331$] & Held; pred.\ right \\
 & D2 & L $-$ G, healthy + ceiling & $>0$ & $+0.406$ [$+0.249$, $+0.542$] & Held; pred.\ right \\
 & D3 & G $-$ S, healthy + gain & $>0$ & $+0.241$ [$+0.140$, $+0.326$] & Held; pred.\ right \\
 & D4 & drive-off $-$ L, all 12 & inside $\pm0.05$ & $+0.015$ [$+0.002$, $+0.030$] & Equivalent; pred.\ right \\
 & D5 & L $-$ G, healthy + battery sag & $>0$ & $+0.260$ [$+0.029$, $+0.522$] & Held; pred.\ right \\
 & D6 & L $-$ G, healthy + thermal & $>0$ & $-0.015$ [$-0.252$, $+0.254$] & Not shown; pred.\ (not shown) right \\
 & D7 & L $-$ G, all 12, soft patches & $>0$ & $+0.305$ [$+0.230$, $+0.361$] & Held; pred.\ right, but ``smaller than firm'' wrong \\
\midrule
R21 (3/7) & D1 & L $-$ G, all 18 & $>0$ & $+0.249$ [$+0.192$, $+0.322$] & Held; pred.\ right \\
 & D2 & L $-$ G, healthy + large ceiling & $>0$ & $+0.427$ [$+0.297$, $+0.558$] & Held; pred.\ right \\
 & D3 & L $-$ G, healthy + small ceiling & $>0$ & $-0.014$ [$-0.196$, $+0.198$] & Not shown; pred.\ wrong \\
 & D4 & L $-$ spec, pooled AUROC, healthy & $>0$ & $+0.010$ [$-0.000$, $+0.021$] & Not shown; pred.\ wrong \\
 & D5 & drive-off $-$ L, all 18 & inside $\pm0.05$ & $-0.003$ [$-0.022$, $+0.012$] & Equivalent; pred.\ right \\
 & D6 & G $-$ S, healthy + small gain & $>0$ & $+0.083$ [$-0.024$, $+0.217$] & Not shown; pred.\ wrong \\
 & D7 & L $-$ spec, healthy + 6 small faults & $>0$ & $+0.082$ [$-0.028$, $+0.201$] & Not shown; pred.\ wrong \\
\bottomrule
\end{tabular}
\end{table}